%% file: main.tex
\RequirePackage{fix-cm}
\documentclass{article} 
\usepackage{iclr2027_conference,times}

\input{math_commands.tex}

\usepackage{hyperref}
\usepackage{titletoc}
\usepackage{microtype}
\usepackage{graphicx}
\usepackage{subcaption}
\usepackage{booktabs} 
\usepackage{wrapfig}
\usepackage{float}
\usepackage{placeins}
\usepackage{needspace}
\usepackage{bm}
\usepackage{tabularx}
\usepackage{multirow}
\usepackage{threeparttable}
\usepackage{booktabs}
\usepackage{graphicx}
\makeatletter
\@ifundefined{Bbbk}{}{}
\makeatother

\usepackage{amsmath,amssymb}
\usepackage{makecell}
\usepackage{caption}
\usepackage{xcolor}
\usepackage{hyperref}
\usepackage{xspace}
\usepackage{tabularx}
\usepackage{amsmath}
\usepackage{amssymb}
\usepackage{mathtools}
\usepackage{amsthm}
\usepackage{enumitem}

\usepackage[capitalize,noabbrev]{cleveref}

\theoremstyle{plain}

\theoremstyle{definition}

\theoremstyle{remark}

\newcommand{\clsnumfont}{\scriptsize}

\usepackage{titletoc} 
\newcolumntype{C}{>{\centering\arraybackslash}X}
\newcolumntype{R}{>{\raggedleft\arraybackslash}X}
\newcolumntype{S}{>{\raggedleft\arraybackslash\hsize=.5\hsize}X}

\newcommand{\eat}[1]{}

\newcommand{\valstd}[2]{$#1 {\scriptstyle \,\pm\, #2}$}
\newcommand{\valstdb}[2]{$\mathbf{#1} {\scriptstyle \,\pm\, #2}$}
\newcommand{\valstdu}[2]{$\underline{#1} {\scriptstyle \,\pm\, #2}$}

\newcommand{\boldres}[1]{{\textbf{\textcolor{red}{#1}}}}
\newcommand{\secondres}[1]{{\underline{\textcolor{blue}{#1}}}}
\newcommand{\beststd}[2]{{\color{red}\valstdb{#1}{#2}}}
\newcommand{\secondstd}[2]{{\color{blue}\valstdu{#1}{#2}}}
\newcommand{\bestval}[1]{\boldres{#1}}
\newcommand{\secondval}[1]{\secondres{#1}}

\title{Heterogeneous Pattern Representation and Interaction for General Irregular Multivariate Time Series Analysis}

\author{%
  \makebox[\dimexpr\textwidth-2\tabcolsep\relax][c]{%
    \begin{tabular}[t]{@{}c@{}}
      \normalfont\normalsize\bfseries
      Ziyu Zhou\textsuperscript{1}\enspace
      Yuchen Fang\textsuperscript{2}\enspace
      Yanyun Wang\textsuperscript{3}\enspace
      Weilin Ruan\textsuperscript{3}\enspace
      Tian Zhou\textsuperscript{4}\enspace
      James Kwok\textsuperscript{1*}\\[0.35ex]
      \normalfont\fontsize{8.5}{10.5}\selectfont
      \textsuperscript{1}\,The Hong Kong University of Science and Technology\quad
      \textsuperscript{3}\,The Chinese University of Hong Kong\\
      \normalfont\fontsize{8.5}{10.5}\selectfont
      \textsuperscript{2}\,University of Electronic Science and Technology of China\quad
      \textsuperscript{4}\,Ant Group\\[0.9ex]
      \normalfont\small\ttfamily
      \textsuperscript{*}Corresponding author\quad
      zzhou651@connect.ust.hk\quad
      jamesk@cse.ust.hk
    \end{tabular}%
  }%
}

\hypersetup{
  pdftitle={Heterogeneous Pattern Representation and Interaction for General Irregular Multivariate Time Series Analysis},
  pdfauthor={Ziyu Zhou, Yuchen Fang, Yanyun Wang, Weilin Ruan, Tian Zhou, James Kwok},
}

\iclrfinalcopy

\begin{document}

\maketitle
\fancyhead{}
\renewcommand{\headrulewidth}{0pt}

\begin{abstract}
\vspace{-2mm}
Time series pattern machines (TSPMs) have been extensively studied for their ability to capture universal patterns and support diverse downstream tasks. However, existing TSPMs primarily target regularly sampled time series. In real-world scenarios, missing observations and differing sampling schedules often give rise to irregular multivariate time series (IMTS), characterized by uneven sampling intervals and asynchronous observations across variates. Developing TSPMs for IMTS is therefore more challenging because it requires
capturing heterogeneous patterns, including temporal variations arising from
intra-series irregularity and cross-variate dependencies arising from
inter-series asynchrony.
This calls for complementary representations of these patterns and
effective interactions among them. To address these challenges, we propose \textbf{HeteroNet}, a TSPM designed for IMTS through \textbf{hetero}geneous pattern representation and interaction. It combines (1) Observation Encoding, which preserves the temporal context of individual observations, with (2) Sparse Pattern Tokenization, which explicitly represents recent states, changes over elapsed intervals, and variate histories. Then, (3) Pattern Interaction models dependencies among these heterogeneous patterns within and across asynchronous variates.
Finally, (4) Kernel Fusion integrates the resulting representations with temporal kernel summaries of all observations. Extensive experiments across five IMTS analysis tasks show that HeteroNet achieves state-of-the-art performance, outperforming both general-purpose and task-specific baselines.
\end{abstract}

\section{Introduction}
\label{sec:introduction}
\vspace{-3mm}

General time series analysis aims to support diverse time series downstream tasks, including forecasting, classification, and anomaly detection~\citep{TimesNet,tnc24moderntcn,xie2026anchormoe}, with applications spanning climate science, finance, and transportation~\citep{TimesNet-PM2.5,TSFool,mr-diff,rast,wavets}.
Toward this goal, time series pattern machines (TSPMs) have attracted increasing attention for their ability to address these tasks within a unified architecture, reducing task-specific architectural redesign~\citep{onefitsall,liu2025mllm4ts,zhang2026fusad}.
Their central idea is to capture general temporal patterns and organize the underlying structures into representations that can be adapted to different downstream analysis tasks~\citep{TimesNet,wang2025timemixer++}.

However, existing TSPMs are primarily designed for regularly sampled multivariate time series, where observations are evenly spaced in time and synchronized across variates.
In real-world sensing systems, sensor failures, transmission errors, and sampling strategies designed to reduce acquisition costs often give rise to irregular multivariate time series (IMTS)~\citep{MuSiCNet,TimeCHEAT,liu2026beyond,kafnet,APN}.
These series exhibit uneven sampling intervals within individual variates and asynchronous observations across variates.

\begin{wrapfigure}{r}{0.5\textwidth}
    \vspace{-5mm}
    \centering
    \includegraphics[width=\linewidth, trim=15 18 15 15, clip]{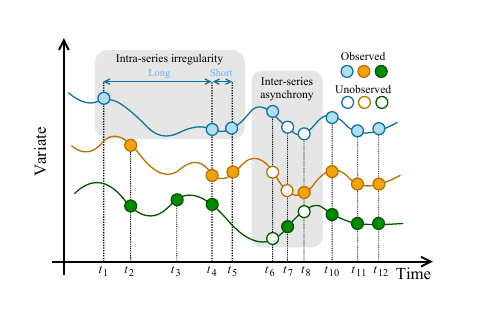}
    \vspace{-6mm}
    \caption{Illustration of IMTS. Long and short intervals between consecutive
    observations within a variate illustrate intra-series irregularity.
    At a given timestamp, some variates are observed while others are not,
    illustrating inter-series asynchrony.}
    \vspace{-3mm}
    \label{fig:concept}
\end{wrapfigure}

Although recent studies have addressed individual IMTS analysis tasks,
such as classification~\citep{MuSiCNet,TimeCHEAT,mtm},
forecasting~\citep{HyperIMTS,Hi-Patch}, and
generation~\citep{diff-mn}, developing TSPMs for general IMTS analysis
remains underexplored.
The key challenge is to jointly capture temporal and cross-variate
patterns arising from two defining characteristics of IMTS (as illustrated in
Fig.~\ref{fig:concept}): \emph{intra-series irregularity} and
\emph{inter-series asynchrony}~\citep{kafnet,APN}.
Within each variate, value changes over different intervals can indicate different rates of variation (long or short), making elapsed time essential
for interpreting temporal behavior.
Across variates, observations collected at different times and frequencies must still be related to uncover dependencies, without assuming temporal alignment.

To address these challenges, we propose \textbf{HeteroNet},
a time series pattern machine for general IMTS analysis through
heterogeneous pattern representation and interaction.
To model temporal variations arising from intra-series irregularity, \textbf{Observation Encoding} first embeds each value with its timestamp, elapsed interval, and variate identity, providing temporal context for individual observations.
\textbf{Sparse Pattern Tokenization} then constructs observation, transition, and variate tokens to explicitly represent recent states, value changes together with their durations, and historical context for every variate within a compact sequence.
To learn cross-variate dependencies arising from inter-series asynchrony, \textbf{Pattern Interaction} applies self-attention to these heterogeneous tokens, relating patterns within and across variates without requiring synchronized observations.
The contextualized tokens are aggregated into sequence and variate representations.
Finally, \textbf{Kernel Fusion} combines these representations with temporal kernel summaries from all observations, incorporating complementary local value and sampling information from the raw input. Generality refers to one backbone architecture, with a separate model trained per task in the main benchmarks. Appendix~\ref{app:additional_controls} additionally tests sharing backbone parameters through joint training. Experiments on 15 datasets across classification, interpolation, extrapolation, temporal point process, and generation
show that HeteroNet achieves state-of-the-art performance against 40 general-purpose
and task-specific baselines.

Our contributions are summarized as follows:

\vspace{-2mm}
\begin{itemize}[leftmargin=*]
    \item We introduce HeteroNet, a TSPM for general IMTS analysis that
    models temporal variations under irregular sampling and dependencies
    across asynchronously observed variates through heterogeneous pattern
    representation and interaction.

    \item HeteroNet captures a compact representation of observation, transition, and variate patterns through pattern interaction and kernel fusion. This unified backbone combines observed states, explicit temporal changes, and historical context.

    \item Experiments on 15 datasets spanning five IMTS analysis tasks show that HeteroNet marks a new state-of-the-art, outperforming both general-purpose and task-specific baselines.
\end{itemize}

\vspace{-3mm}

\section{Background and Problem Definitions}
\label{sec:problem-formulation}
\begin{figure}[t]
    \centering
    \includegraphics[width=\linewidth, trim=5 15 5 15, clip]{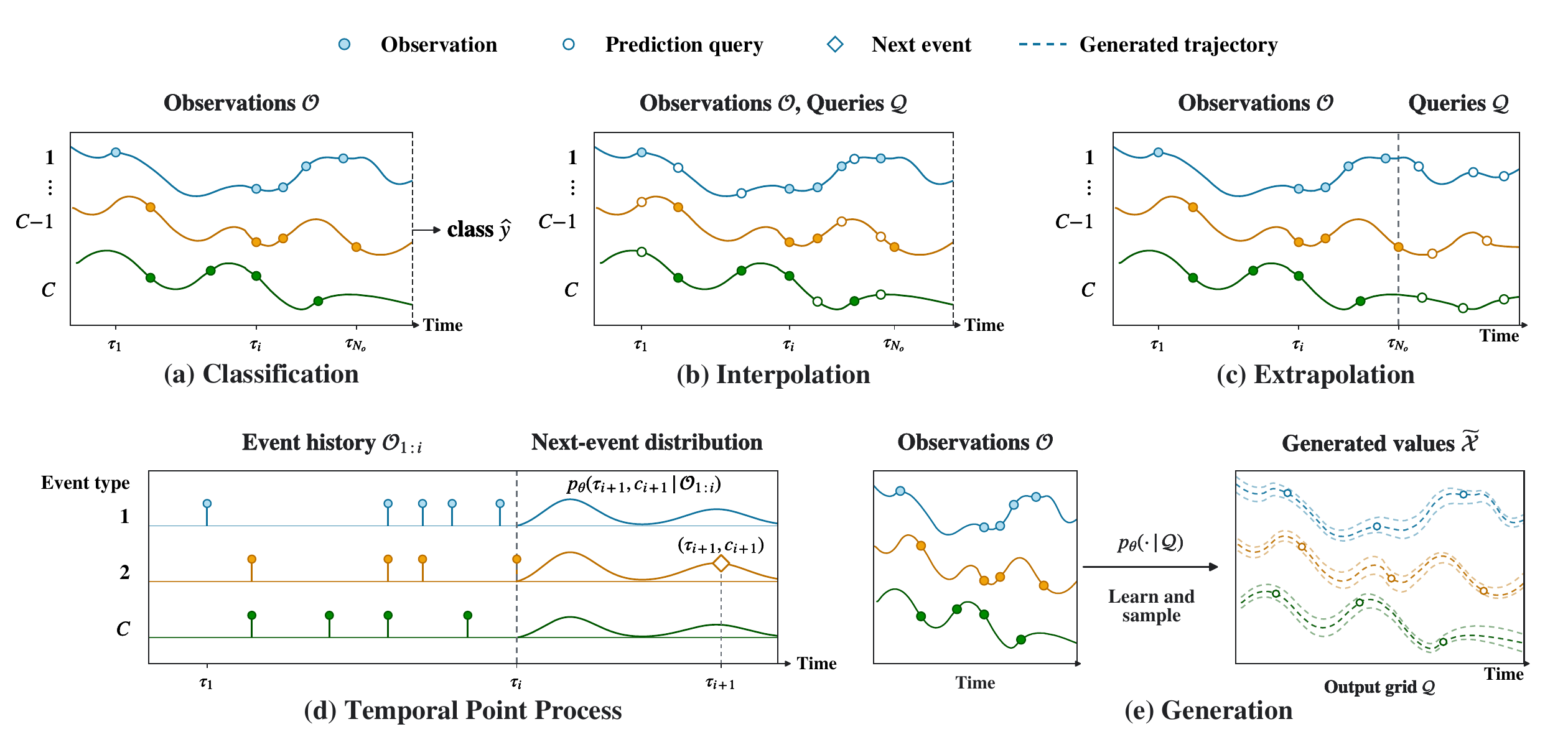}
    \vspace{-5mm}
    \caption{Five downstream tasks for IMTS analysis: (a) classification,
    (b) interpolation, (c) extrapolation, (d) temporal point process modeling,
    and (e) generation.}
    \label{fig:tasks}
    \vspace{-4mm}
\end{figure}

\vspace{-3mm}
Previous evaluations of general IMTS methods have focused mainly on
classification, interpolation, and extrapolation~\citep{istsplm,TimeCHEAT}.
To assess a broader range of capabilities, we also consider temporal point
process modeling and generation.
Temporal point process modeling describes the time and type of the next event, with applications in healthcare and online systems~\citep{xue2024easytpp}. Generation learns from irregularly observed training series to synthesize new multivariate trajectories, supporting simulation and data augmentation~\citep{diff-mn}. These five tasks jointly assess sequence-level discrimination, value prediction, event dynamics, and generative modeling. Fig.~\ref{fig:tasks} illustrates the tasks.

In this paper, we represent an irregular multivariate time series (IMTS) as
$\mathcal{O}=\{(x_i,\tau_i,c_i)\}_{i=1}^{N_o}$, where $N_o$ is the
number of observations, $x_i\in\mathbb{R}$ is an observed value,
$\tau_i$ is its timestamp, and $c_i\in\{1,\ldots,C\}$ identifies one
of the $C$ variates. A query $(t,c)$ specifies a time $t$ and variate $c$,
and $\mathcal{Q}=\{(t_j,c_j)\}_{j=1}^{|\mathcal{Q}|}$ denotes a set of
such queries. Specifically, the five tasks are defined as follows:

\noindent\textbf{Classification.}
Given observations $\mathcal{O}$, the task is to predict a discrete
class label $\widehat{y}$ for the entire series:
$\mathcal{F}_{\mathrm{cls}}(\mathcal{O})\longrightarrow\widehat{y}$,
where $\mathcal{F}_{\mathrm{cls}}$ denotes the classification model
to be learned.

\noindent\textbf{Interpolation.}
Given observations $\mathcal{O}$ and queries $\mathcal{Q}$ within the
observed time window, the task is to estimate the corresponding
unobserved values:
$\mathcal{F}_{\mathrm{int}}(\mathcal{O},\mathcal{Q})
\longrightarrow\widehat{\mathcal{X}}$,
where $\mathcal{F}_{\mathrm{int}}$ denotes the value prediction model
and $\widehat{\mathcal{X}}=\{\widehat{x}_j\}_{j=1}^{|\mathcal{Q}|}$
contains its predictions at the queried times and variates.

\noindent\textbf{Extrapolation.}
Given observations $\mathcal{O}$ and queries $\mathcal{Q}$ after the
last observed timestamp, the task is to predict future values using the mapping
$\mathcal{F}_{\mathrm{ext}}(\mathcal{O},\mathcal{Q})
\longrightarrow\widehat{\mathcal{X}}$,
with $t_j>\max_i\tau_i$ for every query.

\noindent\textbf{Temporal Point Process.}
For marked event sequences, $c_i$ denotes the event type and $x_i=1$.
Let $\mathcal{O}_{1:i}$ denote the first $i$ events ordered by time.
Given this history, the task is to learn the conditional distribution
$p_\theta(\tau_{i+1},c_{i+1}\mid\mathcal{O}_{1:i})$
of the next event's timestamp and type, where $\theta$ denotes learned
model parameters. In next-event evaluation, both the timestamp and event type are
predicted from the observed history, with type probabilities
estimated over sampled next-event times.

\noindent\textbf{Generation.}
Given a training collection of IMTS
$\mathcal{D}_{\mathrm{train}}=\{\mathcal{O}^{(n)}\}_{n=1}^{N}$,
the task is to learn a generative model and sample new sequences on
a prescribed output grid $\mathcal{Q}$:
$\widetilde{\mathcal{X}}\sim p_\theta(\,\cdot\mid\mathcal{Q})$.
Here, $\mathcal{Q}$ specifies output times and variates, and
$\widetilde{\mathcal{X}}=\{\widetilde{x}_j\}_{j=1}^{|\mathcal{Q}|}$
contains the generated values. 
 
A review of existing TSPMs and IMTS analysis can be found in Appendix~\ref{app:relatedworks}.

\vspace{-2mm}

\section{Methodology}
\label{sec:methodology}
\vspace{-3mm}

\begin{figure}[t]
    \centering
    \includegraphics[width=\linewidth, trim= 70 13 80 10, clip]{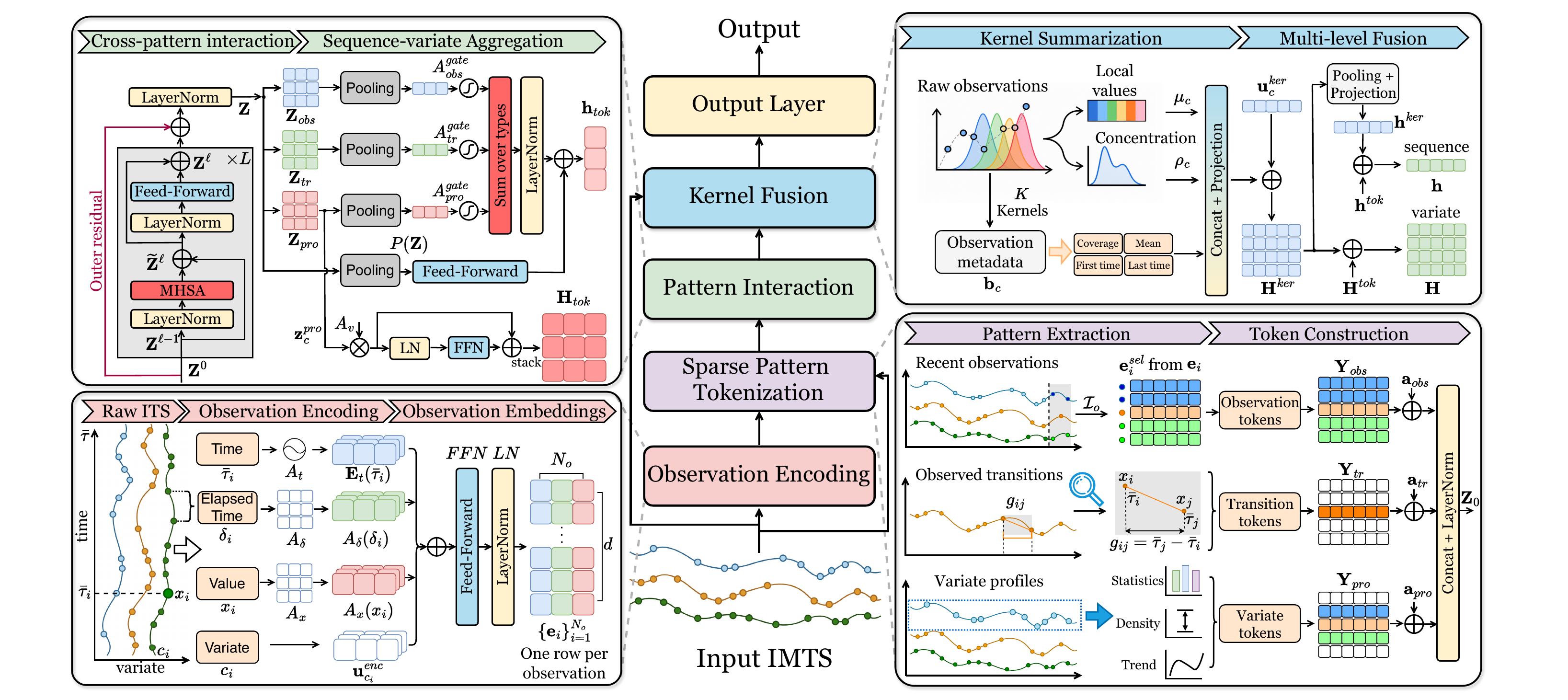}
    \vspace{-5mm}
    \caption{Overview of HeteroNet. Observation Encoding embeds each observation with its temporal and variate context.
    Sparse Pattern Tokenization constructs observation, transition, and profile tokens to represent recent states, temporal changes, and variate histories. Pattern Interaction models dependencies among these tokens and produces sequence-level and variate-level representations.
    Kernel Fusion combines these representations with temporal kernel summaries computed from all observations. A task-specific output layer maps the fused representations to downstream outputs.}
    \label{fig:model}
    \vspace{-4mm}
\end{figure}

Fig.~\ref{fig:model} provides an overview of HeteroNet. First, \textbf{Observation Encoding} (Sec.~\ref{sec:event-primitive-encoding})
encodes the temporal context of individual observations under irregular sampling. \textbf{Sparse Pattern Tokenization} (Sec.~\ref{sec:irregular-pattern-tokenization}) then constructs complementary tokens representing recent states, changes over elapsed intervals, and variate histories. \textbf{Pattern Interaction} (Sec.~\ref{sec:cross-pattern-interaction})
models dependencies among these tokens within and across asynchronously
observed variates. The resulting tokens are aggregated into sequence-level and variate-level representations. \textbf{Kernel Fusion} (Sec.~\ref{sec:continuous-kernel-complement}) combines these representations with temporal kernel summaries computed from all observations in a parallel branch. Finally, task-specific heads map the learned representations to
task outputs.
\vspace{-2mm}

\subsection{Observation Encoding}
\label{sec:event-primitive-encoding}
\vspace{-2mm}
In IMTS, similar observed values can occur at different temporal
positions or follow substantially different sampling gaps.
To preserve these intra-series distinctions and model these temporal variations, we encode
each value together with its timestamp, elapsed interval, and variate identity.
Let $\tau_{\min}$ and $\tau_{\max}$ be the earliest and latest timestamps
in $\mathcal{O}$.
We first normalize time as
$\bar{\tau}_i=(\tau_i-\tau_{\min})/(\tau_{\max}-\tau_{\min})$, where $i$ indexes individual observations in $\mathcal{O}$.
Let $\delta_i$ be the normalized time since the preceding observation
of the same variate, with zero for its first observation.
The temporal embedding $\mathbf{E}_t$ and the corresponding observation representation $\mathbf{e}_i\in\mathbb{R}^d$ are:
\begin{equation}
\begin{aligned}
    \mathbf{E}_t(\bar{\tau}_i)
    &=A_t\!\left(
    \operatorname{Concat}\!\left(
    \bar{\tau}_i,\sin(\boldsymbol{\omega}\bar{\tau}_i),
    \cos(\boldsymbol{\omega}\bar{\tau}_i)\right)\right),\\
    \mathbf{e}_i
    &=\operatorname{LN}\!\left(\operatorname{FFN}\!\left(
    A_x(x_i)+\mathbf{E}_t(\bar{\tau}_i)
    +A_{\delta}(\delta_i)+\mathbf{u}^{\mathrm{enc}}_{c_i}
    \right)\right).
\end{aligned}
\label{eq:event-primitive}
\end{equation}
Here, $\boldsymbol{\omega}$ contains fixed frequencies,
and $\operatorname{Concat}(\cdot)$ denotes feature concatenation.
$A_t,A_x,A_\delta$ are learnable projections into $\mathbb{R}^d$, where $d$ denotes representation dimension.
$\mathbf{u}^{\mathrm{enc}}_c$ is a learnable variate embedding,
$\operatorname{FFN}(\cdot)$ is a learnable feed-forward network, and
$\operatorname{LN}(\cdot)$ denotes layer normalization.
The output $\mathbf{e}_i$ provides a temporally informed foundation for learning patterns from irregular observations.

\subsection{Sparse Pattern Tokenization}
\label{sec:irregular-pattern-tokenization}
\vspace{-2mm}
Observation Encoding provides temporal context for individual observations,
while changes between observations and overall variate behavior remain
implicit.
Moreover, retaining only recent observations can omit sparsely observed
variates.
To explicitly capture temporal changes while preserving historical context,
we construct three complementary token types representing recent states,
changes over elapsed intervals, and variate histories.

\noindent\textbf{Observation tokens.}
To preserve recent states, we select up to $B_o$ observations with the
largest timestamps across all variates.
Their original 
observation 
indices
form $\mathcal{I}_o$, identifying
the encoder
outputs to retain.
The selected embeddings $\{\mathbf{e}_i:i\in\mathcal{I}_o\}$ form the rows of
$\mathbf{Y}_{\mathrm{obs}}\in\mathbb{R}^{|\mathcal{I}_o|\times d}$.

\noindent\textbf{Transition tokens.}
To associate value changes with their durations, we consider observed
$(i,j)$ 
pairs 
from the same variate at adjacent original time-ordered input positions,
with $j$ following $i$.
We retain 
in the pair index set $\mathcal{I}_g$
up to $B_g$ pairs with the largest normalized intervals
$g_{ij}=\bar{\tau}_j-\bar{\tau}_i$.
A learnable projection encodes each pair's duration, endpoint times endpoint values, and value difference $x_j-x_i$, directly from raw observation values and normalized timestamps. Adding a learnable variate embedding produces
$\mathbf{Y}_{\mathrm{tr}}\in\mathbb{R}^{|\mathcal{I}_g|\times d}$,
explicitly representing how much values change over each selected interval.

\noindent\textbf{Variate tokens.}
To retain historical context beyond selected observations and transitions,
we construct one profile from the full observed history of each variate.
\emph{Statistics} comprise the mean, standard deviation, minimum, and maximum of the observed values $x$ of each variate.
\emph{Density} captures the observation count and the mean and
maximum time intervals between observations at adjacent input positions within each variate.
\emph{Trend} records endpoint values, their difference, and change per unit
elapsed time. A learnable projection of these concatenated features, followed by addition
of a variate embedding, produces
$\mathbf{Y}_{\mathrm{pro}}\in\mathbb{R}^{C\times d}$.


Let $\mathcal{R}=\{\mathrm{obs},\mathrm{tr},\mathrm{pro}\}$ denote the
observation, transition, and variate token types.
For each type $r$, $\mathbf{Y}_r\in\mathbb{R}^{N_r\times d}$
contains its tokens as rows, where
$N_{\mathrm{obs}}=|\mathcal{I}_o|$,
$N_{\mathrm{tr}}=|\mathcal{I}_g|$, and
$N_{\mathrm{pro}}=C$.
We add a type embedding $\mathbf{a}_r$ to each row of $\mathbf{Y}_r$
to distinguish the roles of states, transitions, and histories:
\begin{equation}
\mathbf{Z}^{0}=\operatorname{LN}\!\left(
\operatorname{Concat}\left(
\{\mathbf{Y}_r+\mathbf{a}_r\}_{r\in\mathcal{R}}\right)\right)
\in\mathbb{R}^{M\times d}.
\label{eq:initial-pattern-set}
\end{equation}
Here, $\operatorname{Concat(\cdot)}$ stacks rows in observation, transition,
and variate order, and
$M=|\mathcal{I}_o|+|\mathcal{I}_g|+C\leq B_o+B_g+C$
is the number of valid tokens.
The resulting $\mathbf{Z}^{0}$ organizes recent states, interval-level
changes, and variate histories into a common representation space.
Their complementary roles provide a compact basis for learning
temporal and cross-variate dependencies through pattern interaction.

\subsection{Pattern Interaction}
\label{sec:cross-pattern-interaction}
\vspace{-2mm}
In IMTS, related behavior can occur at different times across variates, making cross-variate dependencies difficult to model.
We jointly contextualize the three token types through self-attention,
allowing recent states, changes, and histories to inform one another
within and across variates without synchronizing observations.
Starting from $\mathbf{Z}^{0}$, we apply $L$ attention-based encoder layers.
Layer $\ell=1,\ldots,L$ updates its input $\mathbf{Z}^{\ell-1}$ as:
\begin{equation}
\begin{aligned}
    \widetilde{\mathbf{Z}}^\ell
    =\mathbf{Z}^{\ell-1}
    +\operatorname{MHSA}_{\ell}\!\left(
    \operatorname{LN}(\mathbf{Z}^{\ell-1})\right),\quad
    \mathbf{Z}^{\ell}
    =\widetilde{\mathbf{Z}}^\ell
    +F_{\ell}\!\left(\operatorname{LN}(\widetilde{\mathbf{Z}}^\ell)\right).
\end{aligned}
\label{eq:pattern-interaction}
\end{equation}
Here, $\operatorname{MHSA}_\ell(\cdot
)$ denotes multi-head self-attention,
$F_\ell(\cdot)$ is a feed-forward network applied to each row, and
$\mathbf{Z}^\ell$ is the output of the $\ell$-th layer.
An outer residual gives the contextualized pattern tokens
$\mathbf{Z}=\operatorname{LN}(\mathbf{Z}^{0}+\mathbf{Z}^{L})
\in\mathbb{R}^{M\times d}$. Thus, $\mathbf{Z}$ encodes dependencies among observed states,
temporal transitions, and variate histories within and across
asynchronously observed variates.
To retain both global context specific to each variate,
we aggregate $\mathbf{Z}$ into sequence and variate representations.

\noindent\textbf{Sequence representation.}
We combine type-specific summaries with a pooled summary over all tokens.
Let $\mathbf{Z}_r$ be the submatrix containing the rows of $\mathbf{Z}$ belonging to type $r$.
The type summary $\mathbf{p}_r \in \mathbb{R}^d$ and sequence representation
$\mathbf{h}^{\mathrm{tok}} \in \mathbb{R}^d$ are:
\begin{equation}
\begin{aligned}
\mathbf{p}_r
&=\operatorname{LN}\!\left(
\operatorname{GELU}(A_r(P(\mathbf{Z}_r)))\right),\\
\mathbf{h}^{\mathrm{tok}}
&=\operatorname{FFN}(P(\mathbf{Z}))
+\operatorname{LN}\!\left(
\sum_{r\in\mathcal{R}}\mathbf{p}_r\odot
\operatorname{Sigmoid}(A_r^{\mathrm{gate}}(\mathbf{p}_r))\right),
\end{aligned}
\label{eq:global-pattern-aggregation}
\end{equation}
where
$P(\mathbf{U})=\operatorname{Concat}(\operatorname{Mean}(\mathbf{U}),
\operatorname{Max}(\mathbf{U}))$,
with $\operatorname{Mean}(\mathbf{U})$ and
$\operatorname{Max}(\mathbf{U})$ denoting the column-wise mean
and maximum vectors, respectively.
$A_r$ and $A_r^{\mathrm{gate}}$ are learnable summary and gating projections. $\odot$ denotes elementwise multiplication. The gates weight each type's contribution by feature, while the first term captures their combined information.

\noindent\textbf{Variate representations.}
The contextualized variate token $\mathbf{z}^{\mathrm{pro}}_c$, the row of
$\mathbf{Z}_{\mathrm{pro}}$ for variate $c$, combines its profile with
information from other patterns. We refine it as:
\begin{equation}
\mathbf{h}^{\mathrm{tok}}_c
=A_v(\mathbf{z}^{\mathrm{pro}}_c)
+\operatorname{FFN}\!\left(\operatorname{LN}
\left(A_v(\mathbf{z}^{\mathrm{pro}}_c)\right)\right).
\label{eq:variate-pattern-aggregation}
\end{equation}
The learnable projection $A_v$ and $\operatorname{FFN}(\cdot)$ are shared
across variates.
Stacking these representations as rows gives
$\mathbf{H}^{\mathrm{tok}}\in\mathbb{R}^{C\times d}$.
Together, $\mathbf{h}^{\mathrm{tok}}$ and $\mathbf{H}^{\mathrm{tok}}$
summarize temporal and cross-variate patterns at the sequence and
variate levels, preserving dependencies learned under inter-series
asynchrony.

\subsection{Kernel Fusion}
\label{sec:continuous-kernel-complement}
\vspace{-2mm}
Pattern Interaction produces sequence and variate representations
that capture dependencies among heterogeneous patterns. To complement these compact representations with local value and
sampling information throughout the input window, Kernel Fusion
computes temporal kernel summaries from all observations
and integrates them with the token representations at the sequence
and variate levels.

We use $K$ fixed centers $\xi_k$ uniformly spaced on $[0,1]$ and learnable
bandwidths $\sigma_k>0$.
Kernel $k$ assigns normalized time $t$ the weight
$\omega_k(t)=\exp(-(t-\xi_k)^2/(2\sigma_k^2))$.
For variate $c$ with $n_c>0$ observations, we compute:
\begin{equation}
\mu_{ck}
=\frac{\sum_{i:c_i=c}\omega_k(\bar{\tau}_i)x_i}
       {\sum_{i:c_i=c}\omega_k(\bar{\tau}_i)},
\qquad
\rho_{ck}
=\frac{1}{n_c}\sum_{i:c_i=c}\omega_k(\bar{\tau}_i).
\label{eq:continuous-kernel-summary}
\end{equation}
The weighted mean $\mu_{ck}$ summarizes values near $\xi_k$,
while the average kernel weight $\rho_{ck}$ describes the concentration
of observation times around it.
Let $\boldsymbol{\mu}_c=(\mu_{c1},\ldots,\mu_{cK})$ and
$\boldsymbol{\rho}_c=(\rho_{c1},\ldots,\rho_{cK})$ collect these summaries.
Let $L_{\mathrm{in}}$ denote the padded input length before tokenization.
Metadata $\mathbf{b}_c$ contains the normalized
observation count $n_c/L_{\mathrm{in}}$, the mean observed value,
and the first and last normalized observation times of variate $c$. The kernel representations are:
\begin{equation}
    \mathbf{h}^{\mathrm{ker}}_c
    =\operatorname{FFN}\!\left(
    \operatorname{Concat}(\boldsymbol{\mu}_c,\boldsymbol{\rho}_c,\mathbf{b}_c)
    \right)+\mathbf{u}^{\mathrm{ker}}_c,\quad 
    \mathbf{h}^{\mathrm{ker}}
    =\operatorname{FFN}(P(\mathbf{H}^{\mathrm{ker}})).
\label{eq:kernel-representation}
\end{equation}
$\mathbf{u}^{\mathrm{ker}}_c$ is a separate learnable variate embedding.
$\mathbf{H}^{\mathrm{ker}}\in\mathbb{R}^{C\times d}$ stacks
$\mathbf{h}^{\mathrm{ker}}_c$ as rows, and
$\mathbf{h}^{\mathrm{ker}}\in\mathbb{R}^d$ summarizes the sequence.
We add the two branches at matching levels:
\begin{equation}
\mathbf{H}=\mathbf{H}^{\mathrm{tok}}+\mathbf{H}^{\mathrm{ker}},\quad
\mathbf{h}=\mathbf{h}^{\mathrm{tok}}+\mathbf{h}^{\mathrm{ker}}.
\label{eq:multi-level-fusion}
\end{equation}
$\mathbf{H}\in\mathbb{R}^{C\times d}$ and
$\mathbf{h}\in\mathbb{R}^d$ provide variate and sequence representations,
respectively, combining temporal and cross-variate dependencies with
local value and sampling information from the input.

To support different IMTS tasks, task-specific heads use
$\mathbf{Z}$, $\mathbf{H}$, and $\mathbf{h}$ as required,
with a separate model trained for each task.
Output-head architectures are provided
in Appendix~\ref{app:outputhead}.

\section{Experiments}
\label{sec:experiments}
\vspace{-3mm}

We evaluate HeteroNet as a general IMTS pattern machine across five
mainstream tasks: classification, interpolation, extrapolation,
temporal point process modeling, and generation.
We follow established evaluation protocols for classification,
interpolation, and extrapolation~\citep{istsplm},
temporal point process modeling~\citep{xue2024easytpp},
and generation~\citep{diff-mn}, covering 15 datasets and 40 baselines
in total.
Detailed descriptions of the datasets, baselines, evaluation metrics,
and implementation settings are provided in
Appendices~\ref{app:datasets}, \ref{app:Baselines},
\ref{app:Metrics}, and~\ref{app:implementation}, respectively.

\subsection{Main Results}
\label{sec:main_results}
\vspace{-2mm}

\begin{wrapfigure}{r}{0.43\textwidth}
    \vspace{-9mm}
    \centering
    \includegraphics[width=\linewidth, trim= 10 12 6 15, clip]{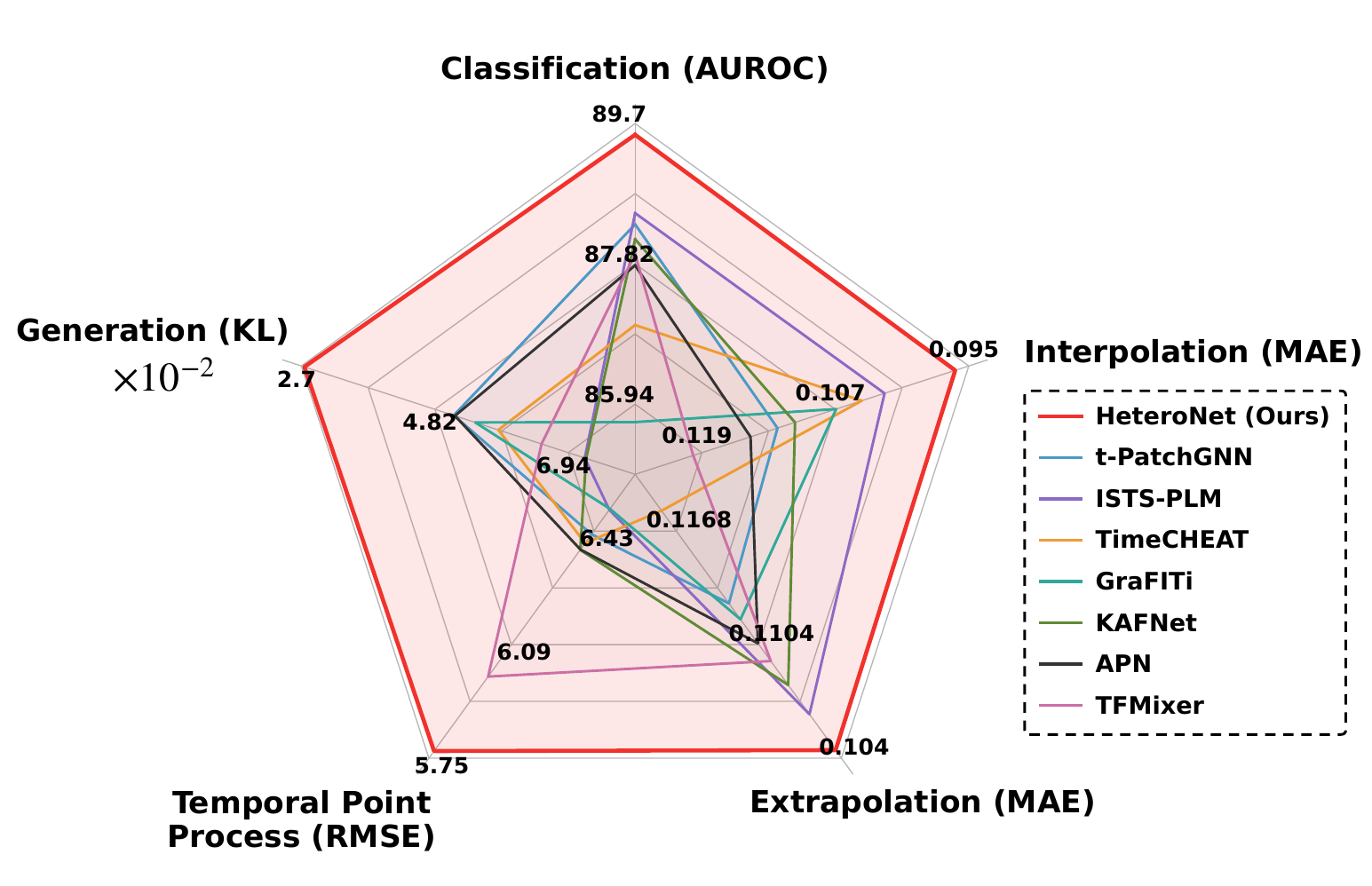}
    \vspace{-7mm}
    \caption{Overall performance comparison.}
    \label{fig:radar}
    \vspace{-5mm}
\end{wrapfigure}

Fig.~\ref{fig:radar} compares performance across the five tasks,
using one representative metric per task averaged over the
corresponding datasets.
HeteroNet achieves the best average performance on all five tasks
among the compared models~\citep{tPatchGNN,istsplm,TimeCHEAT,GraFITi,kafnet,APN,tfmixer}.
The main text presents comparisons with the strongest baselines
for each task. 
Additional results in Appendix~\ref{app:full_results} show that
HeteroNet maintains strong performance across the five tasks
against an expanded set of general-purpose and task-specific baselines.

\subsubsection{Classification}
\label{sec:exp_classification}
\vspace{-2mm}
\noindent\textbf{Setups.}
Classification supports applications such as clinical assessment,
human activity recognition, and fault diagnosis~\citep{RainDrop,Warpformer}.
Following~\citep{istsplm}, we evaluate HeteroNet on three datasets spanning clinical and activity
recognition settings: PhysioNet 2012 (P12)~\citep{physionet}, PhysioNet 2019 (P19)~\citep{P19}, and PAM~\citep{PAM}.
Following established evaluation protocols~\citep{istsplm,TimeCHEAT}, we report AUROC and AUPRC
on P12 and P19, and accuracy, precision, recall, and F1 score on PAM.

\begin{table}[!ht]
  \centering
  \scriptsize
  \def\clsnumfont{\scriptsize}
  \setlength{\tabcolsep}{1pt}
  \renewcommand{\arraystretch}{0.95}
  \setlength{\abovecaptionskip}{2pt}
  \setlength{\belowcaptionskip}{3pt}

  \def\clsmethodwidth{0.14\linewidth}
  \def\clsmetricwidth{%
    \dimexpr
    (\linewidth-\clsmethodwidth-16\tabcolsep-3\arrayrulewidth)/8
    \relax
  }

    \caption{Results on classification (mean $\pm$ std; higher is better).
    Best and second-best values are highlighted in
    \textcolor{red}{\textbf{red}} and
    \textcolor{blue}{\underline{blue}}.}
  \label{tab:main_classification}

  \begin{tabular}{@{}
    w{c}{\clsmethodwidth}|
    *{2}{>{\clsnumfont}w{c}{\clsmetricwidth}}|
    *{2}{>{\clsnumfont}w{c}{\clsmetricwidth}}|
    *{4}{>{\clsnumfont}w{c}{\clsmetricwidth}}
    @{}}
       \toprule
    \multirow{2}{*}{Method}
    & \multicolumn{2}{c|}{P12}
    & \multicolumn{2}{c|}{P19}
    & \multicolumn{4}{c}{PAM} \\
    \cmidrule(lr){2-3}
    \cmidrule(lr){4-5}
    \cmidrule(lr){6-9}
    & AUROC & AUPRC
    & AUROC & AUPRC
    & Accuracy & Precision & Recall & F1 \\
   
    \midrule
    t-PatchGNN
    & \valstd{86.1}{1.1} & \secondstd{56.4}{0.9}
    & \secondstd{90.6}{1.3} & \valstd{57.3}{2.9}
    & \valstd{96.1}{0.4} & \valstd{96.4}{0.7}
    & \secondstd{96.9}{0.3} & \valstd{96.4}{1.3} \\
    ISTS-PLM
    & \beststd{87.6}{1.4} & \beststd{57.6}{3.3}
    & \valstd{89.4}{2.2} & \valstd{56.9}{5.0}
    & \valstd{96.3}{0.5} & \valstd{96.9}{1.0}
    & \valstd{96.8}{0.4} & \valstd{96.8}{0.7} \\
    TimeCHEAT
    & \valstd{84.5}{0.7} & \valstd{48.2}{1.9}
    & \valstd{89.5}{1.9} & \valstd{56.1}{4.6}
    & \secondstd{96.5}{0.6} & \secondstd{97.1}{0.5}
    & \secondstd{96.9}{0.6} & \secondstd{97.0}{0.5} \\
    KAFNet
    & \valstd{86.2}{0.4} & \valstd{52.1}{0.8}
    & \valstd{90.1}{0.3} & \secondstd{59.3}{0.6}
    & \valstd{95.5}{0.6} & \secondstd{97.1}{0.6}
    & \valstd{96.1}{0.4} & \valstd{95.5}{0.8} \\
    APN
    & \valstd{85.7}{0.5} & \valstd{53.3}{0.9}
    & \valstd{89.9}{0.2} & \valstd{58.9}{0.7}
    & \valstd{95.6}{0.5} & \valstd{96.8}{0.5}
    & \valstd{95.9}{0.4} & \valstd{95.3}{0.4} \\
    TFMixer
    & \valstd{86.3}{0.6} & \valstd{54.3}{0.7}
    & \valstd{89.6}{0.5} & \valstd{58.7}{0.8}
    & \valstd{95.8}{0.3} & \valstd{96.8}{0.6}
    & \valstd{96.1}{0.5} & \valstd{95.5}{0.5} \\
    \midrule
    \textbf{HeteroNet}
    & \secondstd{87.3}{0.3} & \valstd{54.1}{1.1}
    & \beststd{91.8}{0.5} & \beststd{62.2}{0.5}
    & \beststd{97.0}{0.1} & \beststd{97.8}{0.1}
    & \beststd{97.3}{0.1} & \beststd{97.5}{0.1} \\
    \bottomrule
  \end{tabular}
  \vspace{-2mm}
\end{table}

\noindent\textbf{Results.}
Tab.~\ref{tab:main_classification} shows the clearest classification
gains on P19 and PAM, while the P12 result depends on the metric.
This pattern is consistent with representing recent states, changes
over elapsed intervals, and variate histories together, although
their utility varies across classification targets.
Additional results in Appendix~\ref{app:classification_results}
show that HeteroNet generally outperforms other baselines.

\subsubsection{Interpolation}
\label{sec:exp_interpolation}
\vspace{-2mm}
\noindent\textbf{Setups.}
Interpolation supports applications such as recovering missing clinical
measurements and reconstructing incomplete sensor records~\citep{TimeCHEAT}.
Following~\citep{istsplm}, we evaluate HeteroNet on four datasets: PhysioNet \citep{physionet}, MIMIC \citep{mimic}, Human Activity \citep{humanactivity}, and USHCN \citep{USHCN}.
The task predicts unobserved values within the observed time window.
We report mean squared error (MSE) and mean absolute error (MAE) following existing works~\citep{istsplm,TimeCHEAT}.

\begin{table}[!ht]
  \centering
  \scriptsize
  \def\clsnumfont{\scriptsize}
  \setlength{\tabcolsep}{0.7pt}
  \renewcommand{\arraystretch}{0.95}
  \setlength{\abovecaptionskip}{2pt}
  \setlength{\belowcaptionskip}{3pt}

  \def\clsmethodwidth{0.12\linewidth}
  \def\clsmetricwidth{%
    \dimexpr
    (\linewidth-\clsmethodwidth-16\tabcolsep-4\arrayrulewidth)/8
    \relax
  }

    \caption{Results on interpolation measured by MSE and MAE (mean $\pm$ std, lower is better). Best and second-best values are highlighted in
    \textcolor{red}{\textbf{red}} and
    \textcolor{blue}{\underline{blue}}, respectively.}
 
  \label{tab:main_interpolation}

  \begin{tabular}{@{}
    w{c}{\clsmethodwidth}|
    *{2}{>{\clsnumfont}w{c}{\clsmetricwidth}}|
    *{2}{>{\clsnumfont}w{c}{\clsmetricwidth}}|
    *{2}{>{\clsnumfont}w{c}{\clsmetricwidth}}|
    *{2}{>{\clsnumfont}w{c}{\clsmetricwidth}}
    @{}}
    \toprule
    \multirow{2}{*}{Method}
    & \multicolumn{2}{c|}{PhysioNet}
    & \multicolumn{2}{c|}{MIMIC}
    & \multicolumn{2}{c|}{Human Activity}
    & \multicolumn{2}{c}{USHCN} \\
    \cmidrule(lr){2-3}
    \cmidrule(lr){4-5}
    \cmidrule(lr){6-7}
    \cmidrule(lr){8-9}
    & MSE$\times10^{-3}$ & MAE$\times10^{-2}$
    & MSE$\times10^{-2}$ & MAE$\times10^{-2}$
    & MSE$\times10^{-3}$ & MAE$\times10^{-2}$
    & MSE$\times10^{-1}$ & MAE$\times10^{-1}$ \\
    \midrule
    t-PatchGNN
    & \valstd{4.75}{0.03}
    & \valstd{3.59}{0.03}
    & \valstd{1.55}{0.08}
    & \valstd{6.25}{0.21}
    & \valstd{1.95}{0.12}
    & \valstd{2.54}{0.14}
    & \valstd{5.63}{0.04}
    & \valstd{3.25}{0.03} \\
    ISTS-PLM
    & \secondstd{4.55}{0.08}
    & \secondstd{3.37}{0.02}
    & \valstd{1.47}{0.01}
    & \valstd{5.94}{0.01}
    & \secondstd{1.93}{0.01}
    & \secondstd{2.52}{0.01}
    & \secondstd{5.45}{0.08}
    & \secondstd{2.92}{0.06} \\
    TimeCHEAT
    & \valstd{5.18}{0.08}
    & \valstd{3.55}{0.06}
    & \secondstd{1.42}{0.08}
    & \secondstd{5.91}{0.05}
    & \valstd{2.12}{0.11}
    & \valstd{2.89}{0.04}
    & \valstd{5.46}{0.07}
    & \valstd{2.95}{0.06} \\
    KAFNet
    & \valstd{6.52}{0.03}
    & \valstd{4.26}{0.05}
    & \valstd{1.58}{0.08}
    & \valstd{6.12}{0.11}
    & \valstd{2.93}{0.03}
    & \valstd{3.37}{0.08}
    & \valstd{7.68}{0.06}
    & \valstd{3.05}{0.04} \\
    APN
    & \valstd{6.12}{0.04}
    & \valstd{4.04}{0.08}
    & \valstd{1.66}{0.05}
    & \valstd{6.02}{0.03}
    & \secondstd{1.93}{0.05}
    & \valstd{2.89}{0.06}
    & \valstd{7.78}{0.03}
    & \valstd{3.29}{0.02} \\
    TFMixer
    & \valstd{5.53}{0.04}
    & \valstd{4.04}{0.06}
    & \valstd{1.88}{0.07}
    & \valstd{5.92}{0.06}
    & \valstd{2.24}{0.05}
    & \valstd{3.05}{0.02}
    & \valstd{7.06}{0.08}
    & \valstd{3.49}{0.05} \\
    \midrule
    \textbf{HeteroNet}
    & \beststd{4.31}{0.03}
    & \beststd{3.13}{0.03}
    & \beststd{1.12}{0.04}
    & \beststd{5.38}{0.11}
    & \beststd{1.76}{0.01}
    & \beststd{2.28}{0.02}
    & \beststd{5.06}{0.01}
    & \beststd{2.77}{0.01} \\
    \bottomrule
  \end{tabular}
  \vspace{-2mm}
\end{table}

\noindent\textbf{Results.}
Tab.~\ref{tab:main_interpolation} shows consistent gains in
reconstructing values within the observed time window.
The selected temporal patterns and summaries of all observations
provide complementary context for within-window queries.
Additional results in Appendix~\ref{app:interpolation_results}
show that HeteroNet retains the lowest MSE and MAE on all
four datasets against all the baselines.

\subsubsection{Extrapolation}
\label{sec:exp_extrapolation}
\vspace{-2mm}
\noindent\textbf{Setups.}
Extrapolation supports applications such as forecasting clinical
measurements, human motion, and climate variables from irregularly
sampled histories~\citep{tPatchGNN,istsplm,ASeer}.
Following~\citep{istsplm}, we evaluate HeteroNet on PhysioNet \citep{physionet}, MIMIC \citep{mimic}, Human Activity \citep{humanactivity}, and USHCN \citep{USHCN},
placing all prediction queries beyond the observed time window.

\begin{table}[!ht]
  \centering
  \scriptsize
  \def\clsnumfont{\scriptsize}
  \setlength{\tabcolsep}{0.7pt}
  \renewcommand{\arraystretch}{0.95}
  \setlength{\abovecaptionskip}{2pt}
  \setlength{\belowcaptionskip}{3pt}

  \def\clsmethodwidth{0.12\linewidth}
  \def\clsmetricwidth{%
    \dimexpr
    (\linewidth-\clsmethodwidth-16\tabcolsep-4\arrayrulewidth)/8
    \relax
  }

  \caption{Results on extrapolation measured by MSE and MAE (mean $\pm$ std, lower is better). Best and second-best values are highlighted in
    \textcolor{red}{\textbf{red}} and
    \textcolor{blue}{\underline{blue}}, respectively.}
  \label{tab:main_extrapolation}

  \begin{tabular}{@{}
    w{c}{\clsmethodwidth}|
    *{2}{>{\clsnumfont}w{c}{\clsmetricwidth}}|
    *{2}{>{\clsnumfont}w{c}{\clsmetricwidth}}|
    *{2}{>{\clsnumfont}w{c}{\clsmetricwidth}}|
    *{2}{>{\clsnumfont}w{c}{\clsmetricwidth}}
    @{}}
    \toprule
    \multirow{2}{*}{Method}
    & \multicolumn{2}{c|}{PhysioNet}
    & \multicolumn{2}{c|}{MIMIC}
    & \multicolumn{2}{c|}{Human Activity}
    & \multicolumn{2}{c}{USHCN} \\
    \cmidrule(lr){2-3}
    \cmidrule(lr){4-5}
    \cmidrule(lr){6-7}
    \cmidrule(lr){8-9}
    & MSE$\times10^{-3}$ & MAE$\times10^{-2}$
    & MSE$\times10^{-2}$ & MAE$\times10^{-2}$
    & MSE$\times10^{-3}$ & MAE$\times10^{-2}$
    & MSE$\times10^{-1}$ & MAE$\times10^{-1}$ \\
    \midrule
    t-PatchGNN
    & \valstd{4.98}{0.08}
    & \valstd{3.72}{0.03}
    & \valstd{1.69}{0.03}
    & \valstd{7.22}{0.09}
    & \valstd{2.66}{0.03}
    & \valstd{3.15}{0.02}
    & \secondstd{5.00}{0.04}
    & \valstd{3.10}{0.04} \\
    ISTS-PLM
    & \secondstd{4.92}{0.05}
    & \valstd{3.65}{0.04}
    & \secondstd{1.64}{0.02}
    & \valstd{7.02}{0.14}
    & \valstd{2.58}{0.03}
    & \valstd{3.12}{0.04}
    & \valstd{5.06}{0.03}
    & \secondstd{2.88}{0.02} \\
    TimeCHEAT
    & \valstd{5.07}{0.02}
    & \valstd{3.90}{0.01}
    & \valstd{1.70}{0.02}
    & \valstd{7.43}{0.06}
    & \valstd{4.05}{0.06}
    & \valstd{4.65}{0.03}
    & \beststd{4.45}{0.03}
    & \valstd{3.12}{0.05} \\
    KAFNet
    & \valstd{5.90}{0.02}
    & \secondstd{3.54}{0.01}
    & \beststd{1.59}{0.02}
    & \beststd{6.84}{0.06}
    & \secondstd{2.55}{0.05}
    & \secondstd{3.07}{0.05}
    & \valstd{5.02}{0.04}
    & \valstd{2.98}{0.02} \\
    APN
    & \valstd{5.04}{0.02}
    & \valstd{3.63}{0.04}
    & \valstd{1.85}{0.02}
    & \valstd{7.01}{0.04}
    & \valstd{2.63}{0.06}
    & \valstd{3.15}{0.04}
    & \valstd{5.13}{0.03}
    & \valstd{3.04}{0.04} \\
    TFMixer
    & \valstd{5.01}{0.03}
    & \valstd{3.62}{0.05}
    & \valstd{1.88}{0.04}
    & \valstd{7.03}{0.06}
    & \valstd{2.60}{0.04}
    & \valstd{3.14}{0.02}
    & \valstd{5.11}{0.01}
    & \valstd{3.00}{0.06} \\
    \midrule
    \textbf{HeteroNet}
    & \beststd{4.72}{0.02}
    & \beststd{3.46}{0.02}
    & \valstd{1.68}{0.06}
    & \secondstd{6.98}{0.08}
    & \beststd{2.53}{0.01}
    & \beststd{3.04}{0.01}
    & \valstd{5.04}{0.01}
    & \beststd{2.83}{0.02} \\
    \bottomrule
  \end{tabular}
  \vspace{-2mm}
\end{table}

\noindent\textbf{Results.}
Tab.~\ref{tab:main_extrapolation} shows that HeteroNet's advantage is
more consistent on PhysioNet and Human Activity than on MIMIC and USHCN.
Because queries lie beyond the observed window, this task probes how
well the learned historical representations support future prediction.
Results in Appendix~\ref{app:extrapolation_results} show HeteroNet largely outperforms other baselines against the expanded baseline set.

\subsubsection{Temporal Point Process}
\label{sec:exp_tpp}
\vspace{-2mm}
\noindent\textbf{Setups.}
Temporal point process (TPP) modeling supports applications such as
predicting online interactions and transportation events~\citep{zhou2026itpp}.
Following~\citep{xue2024easytpp}, we evaluate HeteroNet on four datasets: Amazon~\citep{amazon}, Retweet~\citep{retweet}, Taxi~\citep{taxi}, and Taobao~\citep{taobao}. TPP is evaluated by root mean squared error (RMSE) for next-event time prediction
and error rate (Err) for next-event type prediction.

\begin{table}[!ht]
\centering
\scriptsize
\def\clsnumfont{\scriptsize}
\setlength{\tabcolsep}{0.4pt}
\thinmuskip=1mu
\renewcommand{\arraystretch}{0.95}
\setlength{\abovecaptionskip}{2pt}
\setlength{\belowcaptionskip}{3pt}
\def\clsmethodwidth{0.11\linewidth}
\def\clsmetricwidth{%
\dimexpr
(\linewidth-\clsmethodwidth-16\tabcolsep-4\arrayrulewidth)/8
\relax
}
  \caption{Results on TPP measured by RMSE and Err (mean $\pm$ std, lower is better). Best and second-best values are highlighted in
    \textcolor{red}{\textbf{red}} and
    \textcolor{blue}{\underline{blue}}, respectively.
``--'' indicates unavailable event-type results for
FullyNN~\citep{fullynn}.
}
\label{tab:main_tpp}
\begin{tabular}{@{}
w{c}{\clsmethodwidth}|
*{2}{>{\clsnumfont}w{c}{\clsmetricwidth}}|
*{2}{>{\clsnumfont}w{c}{\clsmetricwidth}}|
*{2}{>{\clsnumfont}w{c}{\clsmetricwidth}}|
*{2}{>{\clsnumfont}w{c}{\clsmetricwidth}}
@{}}
\toprule
\multirow{2}{*}{Method}
& \multicolumn{2}{c|}{Amazon}
& \multicolumn{2}{c|}{Retweet}
& \multicolumn{2}{c|}{Taxi}
& \multicolumn{2}{c}{Taobao} \\
\cmidrule(lr){2-3}
\cmidrule(lr){4-5}
\cmidrule(lr){6-7}
\cmidrule(lr){8-9}
& RMSE & Err(\%)
& RMSE & Err(\%)
& RMSE & Err(\%)
& RMSE & Err(\%) \\
\midrule
NHP
& \valstd{0.621}{0.005}
& \valstd{67.1}{0.60}
& \secondstd{21.90}{0.184}
& \secondstd{40.0}{0.20}
& \secondstd{0.369}{0.003}
& \beststd{8.50}{0.05}
& \secondstd{0.531}{0.005}
& \valstd{54.2}{0.60} \\

THP
& \valstd{0.621}{0.003}
& \valstd{66.1}{0.70}
& \valstd{22.01}{0.188}
& \valstd{41.5}{0.30}
& \valstd{0.370}{0.003}
& \valstd{8.68}{0.06}
& \secondstd{0.531}{0.003}
& \secondstd{53.6}{0.40} \\

AttNHP
& \valstd{0.621}{0.005}
& \beststd{65.3}{0.60}
& \valstd{22.19}{0.180}
& \valstd{40.1}{0.30}
& \valstd{0.371}{0.003}
& \valstd{8.71}{0.04}
& \beststd{0.529}{0.005}
& \valstd{53.7}{0.10} \\

ODETPP
& \valstd{0.620}{0.006}
& \secondstd{65.8}{0.80}
& \valstd{22.48}{0.175}
& \valstd{43.2}{0.40}
& \valstd{0.371}{0.003}
& \valstd{10.54}{0.08}
& \valstd{0.533}{0.005}
& \valstd{55.4}{0.70} \\

FullyNN
& \secondstd{0.615}{0.005}
& --
& \valstd{21.92}{0.159}
& --
& \valstd{0.373}{0.003}
& --
& \beststd{0.529}{0.005}
& -- \\

IFTPP
& \valstd{0.618}{0.005}
& \valstd{67.5}{0.70}
& \valstd{22.18}{0.204}
& \beststd{39.7}{0.30}
& \valstd{0.377}{0.003}
& \secondstd{8.56}{0.60}
& \secondstd{0.531}{0.005}
& \valstd{55.4}{0.40} \\
\midrule
\textbf{HeteroNet}
& \beststd{0.514}{0.004}
& \valstd{66.7}{0.26}
& \beststd{21.65}{0.11}
& \valstd{40.6}{0.20}
& \beststd{0.368}{0.002}
& \valstd{10.6}{0.39}
& \valstd{0.552}{0.008}
& \beststd{41.9}{0.33} \\
\bottomrule
\end{tabular}
\vspace{-5mm}
\end{table}

\noindent\textbf{Results.}
Tab.~\ref{tab:main_tpp} shows stronger results for event-time prediction and next-event-type prediction.
Observation and transition tokens encode recent events and elapsed intervals, while interactions across event types provide information for predicting both the next event's time and type. Additional results in Appendix~\ref{app:tpp_results}
show that HeteroNet retains the lowest event-time RMSE on Amazon, Retweet and Taxi, and the lowest event-type error on Taobao.

\subsubsection{Generation}
\label{sec:exp_generation}
\vspace{-2mm}
\noindent\textbf{Setups.}
Generation supports applications such as synthesizing
time series for data augmentation and simulation~\citep{diff-mn,tardiff,shen2026latent}.
Following~\citep{diff-mn}, we evaluate HeteroNet on Sines~\citep{TimeGAN,GT-GAN}, Stocks~\citep{TimeGAN,GT-GAN}, Energy~\citep{energy_UCI}, and MuJoCo~\citep{mujoco}
against six dedicated generation baselines shown in the main table.
We report discriminative score (DS), marginal distribution difference
(MDD), and Kullback--Leibler divergence (KL), averaging each metric
over missing rates of 30\%, 50\%, and 70\% and sequence lengths
of 12, 24, and 36.

\vspace{-2mm}

\begin{table}[!ht]
  \centering
  \scriptsize
  \def\clsnumfont{\scriptsize}
  \setlength{\tabcolsep}{1pt}
  \renewcommand{\arraystretch}{0.95}
  \setlength{\abovecaptionskip}{2pt}
  \setlength{\belowcaptionskip}{3pt}

  \def\clsmethodwidth{0.18\linewidth}
  \def\clsmetricwidth{%
    \dimexpr
    (\linewidth-\clsmethodwidth-24\tabcolsep-4\arrayrulewidth)/12
    \relax
  }

    \caption{Results on generation, averaged over all missing rates and
    sequence lengths (point estimates; lower is better).
    DS, MDD, and KL are reported in units of $10^{-2}$, $10^{-1}$,
    and $10^{-2}$, respectively.
    Best and second-best values are highlighted in
    \textcolor{red}{\textbf{red}} and
    \textcolor{blue}{\underline{blue}}.}
  \label{tab:main_generation}

  \begin{tabular}{@{}
    w{c}{\clsmethodwidth}|
    *{3}{>{\clsnumfont}w{c}{\clsmetricwidth}}|
    *{3}{>{\clsnumfont}w{c}{\clsmetricwidth}}|
    *{3}{>{\clsnumfont}w{c}{\clsmetricwidth}}|
    *{3}{>{\clsnumfont}w{c}{\clsmetricwidth}}
    @{}}
    \toprule
    \multirow{2}{*}{Method}
    & \multicolumn{3}{c|}{Sines}
    & \multicolumn{3}{c|}{Stocks}
    & \multicolumn{3}{c|}{Energy}
    & \multicolumn{3}{c}{MuJoCo} \\
    \cmidrule(lr){2-4}
    \cmidrule(lr){5-7}
    \cmidrule(lr){8-10}
    \cmidrule(lr){11-13}
    & DS & MDD & KL
    & DS & MDD & KL
    & DS & MDD & KL
    & DS & MDD & KL \\
    \midrule
    KoVAE
    & 18.0 & 57.0 & 480.4
    & 20.8 & 6.7 & 91.4
    & 49.2 & 3.6 & 7.1
    & 39.8 & 4.7 & 25.1 \\
    GT-GAN
    & 35.3 & 27.3 & 13.8
    & 31.3 & 6.1 & 20.2
    & 49.9 & 5.2 & 5.5
    & 49.1 & 6.0 & 3.2 \\
    Diffusion-NCDE
    & 31.7 & 16.5 & 6.5
    & 46.9 & 5.2 & 27.7
    & 48.2 & 3.9 & 7.9
    & 41.8 & 3.9 & 4.0 \\
    ProFITi
    & 35.2 & 12.6 & 13.0
    & 47.9 & 3.9 & 11.2
    & 49.8 & 3.5 & 3.4
    & 49.7 & 3.6 & 1.8 \\
    HeTVAE
    & 49.7 & 35.2 & 263.4
    & 41.9 & 8.0 & 136.6
    & 49.9 & 10.1 & 91.4
    & 49.9 & 10.5 & 115.2 \\
    Diff-MN
    & \secondval{13.8} & \secondval{11.2} & \secondval{2.3}
    & \bestval{12.8} & \secondval{2.8} & \secondval{8.3}
    & \secondval{46.9} & \secondval{2.7} & \secondval{1.9}
    & \secondval{35.4} & \secondval{3.2} & \secondval{1.6} \\
    \midrule
    \textbf{HeteroNet}
    & \bestval{7.9} & \bestval{5.6} & \bestval{1.5}
    & \secondval{14.2} & \bestval{1.9} & \bestval{7.6}
    & \bestval{34.3} & \bestval{1.9} & \bestval{1.4}
    & \bestval{26.0} & \bestval{2.4} & \bestval{0.5} \\
    \bottomrule
  \end{tabular}
  \vspace{-3mm}
\end{table}

\noindent\textbf{Results.}
The aggregate results in Tab.~\ref{tab:main_generation} show favorable
agreement on MDD and KL across the four datasets.
Since generation uses a separately trained latent diffusion model,
these scores characterize the complete generation pipeline.
Additional results in Appendix~\ref{app:generation_visualization}
show that HeteroNet's generated samples overlap with real samples
in t-SNE projections and capture prominent features of the
reference marginal value distributions. Results in
Appendix~\ref{app:generation_results} show that HeteroNet leads most
comparisons across the evaluated sequence lengths and training
missing rates.

\subsection{Model Analysis}
\vspace{-2mm}

\label{sec:modelanalysis}

\begin{figure}[t]
    \centering
    \includegraphics[width=\linewidth, trim= 2 2 2 2, clip]{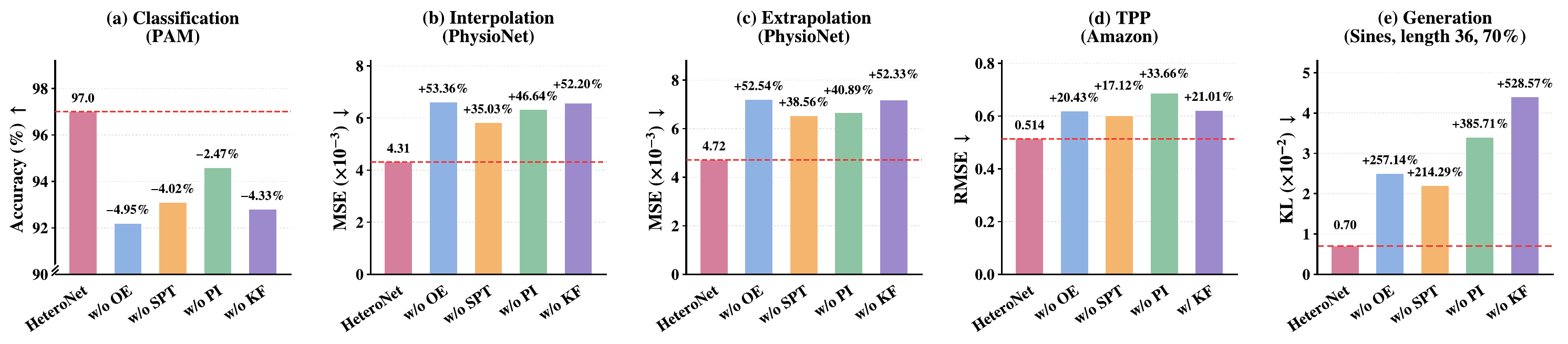}
    \vspace{-7mm}
   \caption{Ablation study of HeteroNet across five tasks. For TPP, w/ KF adds Kernel Fusion before the prediction head. For the other tasks, w/o KF removes this module.}
    \label{fig:ablation} 
    \vspace{-4mm}
\end{figure}

\noindent\textbf{Ablation Study.} 
We ablate HeteroNet's components to assess their contributions (Fig.~\ref{fig:ablation}). Removing Observation Encoding (w/o OE) or Sparse Pattern Tokenization (w/o SPT) degrades performance. In w/o SPT, attention receives all observation embeddings and the variate readout pools contextualized observations instead of reading profile tokens; this ablation changes both tokenization and readout. Removing Pattern Interaction (w/o PI) limits information exchange, weakening cross-variate dependency modeling, while omitting Kernel Fusion (w/o KF) discards crucial local value and sampling summaries. 
For TPP, the prediction head directly uses the sequence representation
from Pattern Interaction. Adding Kernel Fusion (w/ KF) increases
event-time RMSE. Additional results in Appendix~\ref{app:hyperparam} show that moderate model capacity, a compact transition-token budget, and
an intermediate number of temporal kernels yield strong
classification performance. Additional results in Appendix~\ref{app:backbone_head_controls}
show that HeteroNet outperforms the tested replacement encoders under identical output heads and training objectives.

\begin{figure}[!ht]
    \centering
    \includegraphics[width=\linewidth, trim= 5 5 5 5, clip]{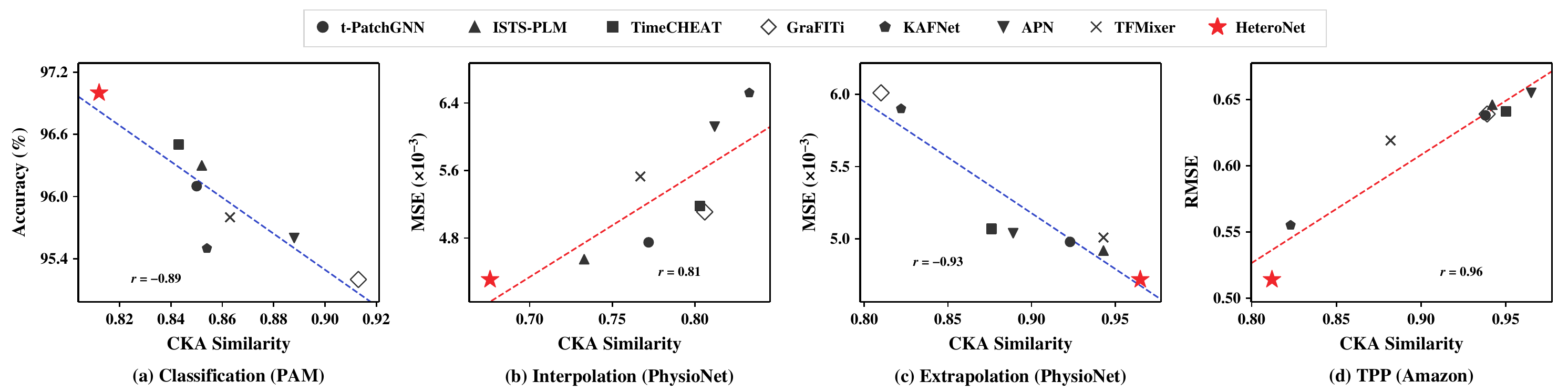}
    \vspace{-6mm}
    \caption{Relationship between the representation similarity and performance across four tasks.}
    \label{fig:cka}
    \vspace{-5mm}
\end{figure}

\noindent\textbf{CKA Similarity Analysis.} We examine the relationship between first-to-last-layer representation
similarity and task performance using centered kernel alignment
(CKA)~\citep{cka} (Fig.~\ref{fig:cka}).
Across the compared models, stronger performance tends to coincide with lower first-to-last-layer CKA in classification, interpolation, and TPP, but with higher CKA in extrapolation. For classification, greater representational change is consistent with emphasizing class-relevant patterns despite irregular sampling. Interpolation requires integrating asynchronous observations to infer missing values, while Kernel Fusion still supplies local value cues. TPP instead uses the representation from Pattern Interaction, without Kernel Fusion, to predict the next event's time and type. In extrapolation, HeteroNet's higher CKA is consistent with preserving observed states and temporal changes that help anchor predictions beyond the input window. The useful degree of representation change thus depends on what each task needs to predict.

\noindent\textbf{Heterogeneous Pattern Interaction.}

\begin{wrapfigure}{r}{0.62\textwidth}
    \vspace{-7mm}
    \centering
    \includegraphics[width=\linewidth, trim=15 13 15 10, clip]
        {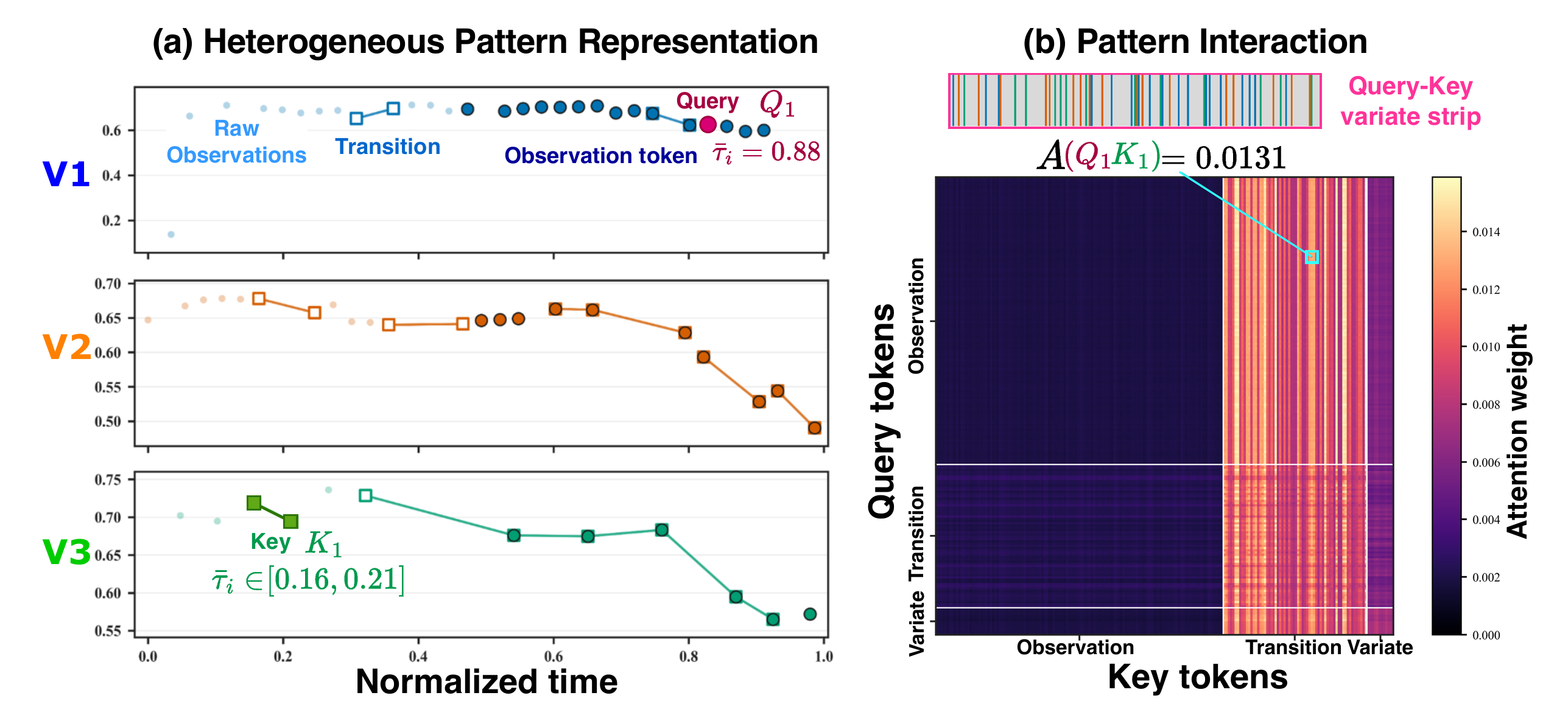}
        \vspace{-5mm}
    \caption{Visualization of pattern representation and interaction.
    \textbf{(a)} Observation and Transition tokens extracted from raw observations.
    \textbf{(b)} 4-layer attention heatmap. Boundary strips indicate token
    variate identities matching the colors in (a), highlighting the
    inter-variate pattern interaction.}
    \label{fig:hertropattern}
    \vspace{-4mm}
\end{wrapfigure}
Fig.~\ref{fig:hertropattern} visualizes the patterns and their interactions on a sample from Human Activity~\citep{humanactivity}.
 The Sparse Pattern Tokenization module selects recent observations and transitions with the
largest elapsed intervals from the asynchronous input.
 In this example, the observation token $Q_1$ of variate $V_1$ assigns relatively high attention to the transition token $K_1$
of variate $V_3$. This illustrates how Pattern Interaction relates different token
types across asynchronously observed variates. Additional results in Appendix~\ref{app:kernel_visualization}
show that the full-input kernel summaries represent local value
patterns and variations in observation concentration across the
input window, complementing the selected sparse tokens. Results in Appendix~\ref{app:efficiency} show that
HeteroNet achieves outstanding computational efficiency among the compared methods.

\vspace{-2mm}
\section{Conclusion and Future Work}
\vspace{-3mm}
\textbf{HeteroNet} models irregular temporal variations and asynchronous cross-variate dependencies through heterogeneous pattern representation and interaction, complemented by kernel summaries. Experiments on 15 datasets across five tasks demonstrate its effectiveness against 40 general-purpose and task-specific baselines. Appendix~\ref{appendix:limitations} discusses limitations. Future work will explore adaptive pattern selection and shared pretraining across datasets and tasks.


\clearpage

\section*{AI Use Statement}
\vspace{-3mm}
LLMs are used to assist with grammar checking and language refinement.

\bibliography{iclr2027_conference}
\bibliographystyle{iclr2027_conference}

\onecolumn
\clearpage
\addtocontents{toc}{\protect\setcounter{tocdepth}{2}}
\appendix

\begin{center}
    \Large{\Huge Appendix (Supplementary Material)}\\
\end{center}
\vskip 3mm
\startcontents[sections]\vbox{\sc\Large Table of Contents}
\vspace{2mm}
\hrule height .8pt
\vspace{-2mm}
\printcontents[sections]{l}{1}{\setcounter{tocdepth}{2}}
\vspace{2mm}
\hrule height .8pt

\clearpage

\section{Related Works}
\label{app:relatedworks}
 
\subsection{Time Series Pattern Machines}
 
Time series pattern machines aim to support diverse analysis tasks
within a common architecture.
These tasks include forecasting~\citep{Autoformer,TimesNet,SDformer},
classification~\citep{xie2026anchormoe},
imputation~\citep{CSDI}, and
anomaly detection~\citep{shen2021time}. For general time series analysis, TimesNet~\citep{TimesNet} models
intraperiod and interperiod variations through two-dimensional
representations, ModernTCN~\citep{tnc24moderntcn} develops a convolutional
backbone with a large effective receptive field, and
MSD-Mixer~\citep{mtm} learns multi-scale decomposition using MLPs.
TimeMixer++~\citep{wang2025timemixer++} combines patterns across scales
and resolutions, while FusAD~\citep{zhang2026fusad} integrates
time-frequency fusion with adaptive denoising.
Pretrained language and multimodal models provide another route to
general analysis by transferring representations across
modalities~\citep{onefitsall,liu2025mllm4ts}.
However, these architectures primarily organize patterns on regular
time grids, leaving uneven sampling and cross-variate asynchrony
insufficiently addressed, which motivates HeteroNet's explicit
representation and interaction of heterogeneous patterns in IMTS.

\subsection{Irregular Time Series Analysis}
 
Existing IMTS methods address missing observations and uneven intervals
through recurrent models with learned decay~\citep{Che2018} and
continuous-time dynamics~\citep{Latent-ODE,Neural-CDE}.
Attention-based approaches incorporate temporal information and
representations at multiple scales~\citep{mTAND,Warpformer}, while
graph-based methods model temporal and cross-variate
dependencies~\citep{RainDrop,GraFITi,tPatchGNN,HyperIMTS}.
Toward general IMTS analysis, ISTS-PLM~\citep{istsplm} adapts pretrained
language models for temporal and variate representation learning,
while TimeCHEAT~\citep{TimeCHEAT} combines local channel dependence
with global channel independence, supporting classification,
interpolation, and extrapolation.
Complementary directions include temporal point process modeling
for event timing and types, benchmarked by EasyTPP~\citep{xue2024easytpp},
and generation from irregular observations, for which
Diff-MN~\citep{diff-mn} combines diffusion with mixture-of-experts
neural controlled differential equations.
Despite these advances, explicitly relating observed states,
temporal transitions, and variate histories within a common backbone
for both predictive and generative IMTS tasks remains underexplored,
which HeteroNet addresses through heterogeneous pattern representation
and interaction.

\section{Output-head}
\label{app:outputhead}

\begin{figure}[!ht]
    \centering
    \includegraphics[width=\textwidth]{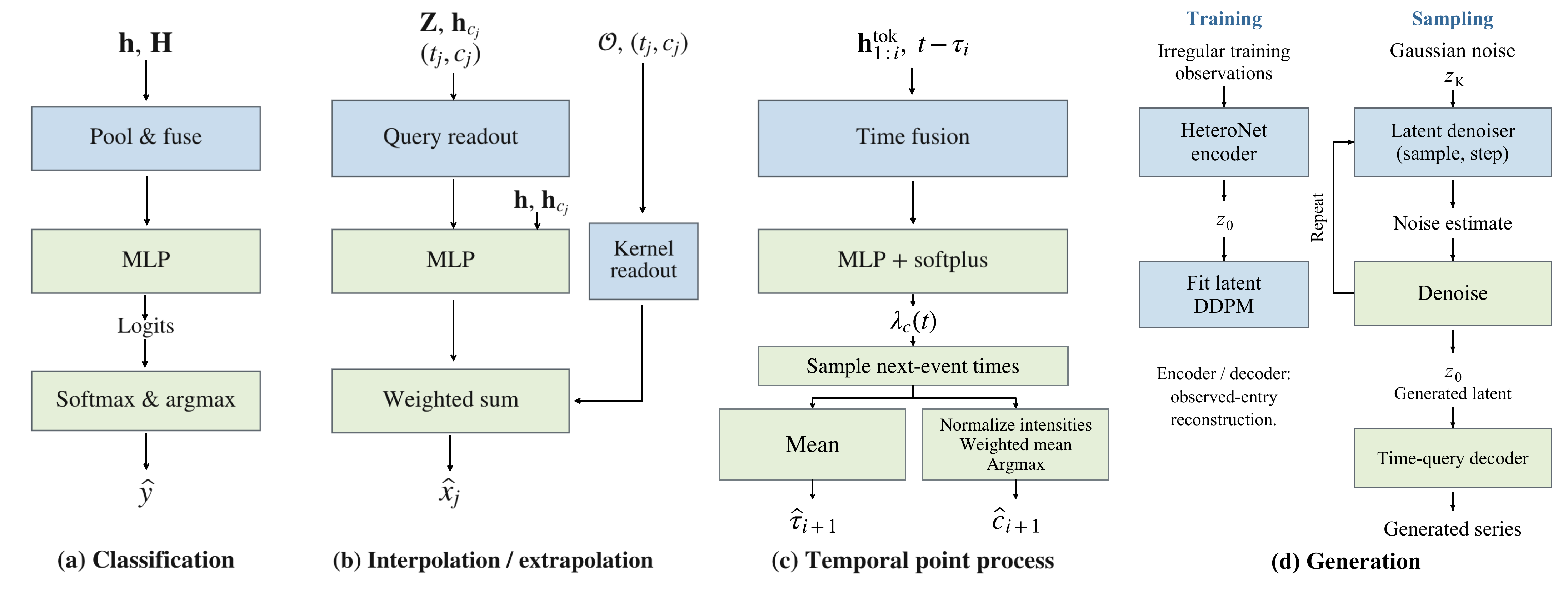}
    \vspace{-3mm}
    \caption{Task-specific output heads of HeteroNet.
    (a) Classification pools $\mathbf{H}$ and fuses the pooled features
    with $\mathbf{h}$ to predict $\widehat{y}$.
    (b) Interpolation and extrapolation predict $\widehat{x}_j$ for each
    query $(t_j,c_j)$ within or after the observed window, respectively.
    (c) TPP predicts the next timestamp $\widehat{\tau}_{i+1}$ and
    event type $\widehat{c}_{i+1}$ from history-conditioned intensities,
    with type probabilities estimated over sampled next-event times.
    (d) Generation fits a diffusion model to HeteroNet's training latents.
    Starting from Gaussian noise, the trained model samples a new latent
    and a time-query decoder produces the generated sequence.}
    \label{fig:output-heads}
\end{figure}

Fig.~\ref{fig:output-heads} illustrates how the task-specific heads convert the learned representations into task outputs. Following Sec.~\ref{sec:methodology}, $\mathbf{Z}$ denotes the contextualized pattern tokens, while $\mathbf{H}$ and $\mathbf{h}$ are the final variate-level and sequence-level representations. We write $\mathbf{h}_c$ for the representation of variate $c$ in the $c$-th row of $\mathbf{H}$. Each task in the main benchmarks is trained separately.

\noindent\textbf{Classification.}
We follow the implementations~\citep{Warpformer,istsplm}. Mean and max pooling over the variate representations $\mathbf{H}$ produce a fixed-length summary. We concatenate this summary with $\mathbf{h}$, project it through an MLP, and add the result to $\mathbf{h}$. A classification MLP maps the fused features to class logits. Softmax yields class probabilities, and argmax gives the predicted label $\widehat{y}$.

\noindent\textbf{Interpolation and extrapolation.}
We follow the implementations~\citep{tPatchGNN,istsplm,TimeCHEAT}. These tasks share a value prediction head. For query $(t_j,c_j)\in\mathcal{Q}$, the head combines the target-time embedding with $\mathbf{h}_{c_j}$ to attend to $\mathbf{Z}$, accounting for temporal distance and variate identity. Query times use the same normalization as the observed timestamps. An MLP combines the retrieved context with $\mathbf{h}$, $\mathbf{h}_{c_j}$, and the target-time embedding to produce a scalar prediction. A learnable weighted sum combines this prediction with a local kernel estimate from observations of variate $c_j$, yielding $\widehat{x}_j$. Collecting the predictions gives $\widehat{\mathcal{X}}=\{\widehat{x}_j\}_{j=1}^{|\mathcal{Q}|}$. Interpolation queries lie within the observed window; extrapolation queries satisfy $t_j>\max_i\tau_i$.

\noindent\textbf{Temporal point process modeling.}
We follow the implementation~\citep{xue2024easytpp}. Let $\mathbf{h}^{\mathrm{tok}}_{1:i}$ denote the sequence-level
representation produced by Pattern Interaction from the causal
history window ending at event $i$. The intensity head combines
this representation with an embedding of the elapsed time
$t-\tau_i$. An MLP followed by softplus produces a positive intensity $\lambda_c(t)$ for each event type, with dependence on $\mathcal{O}_{1:i}$ left implicit. Together, these intensities specify the conditional distribution $p_\theta(\tau_{i+1},c_{i+1}\mid\mathcal{O}_{1:i})$. The predicted timestamp $\widehat{\tau}_{i+1}$ is obtained by averaging sampled waiting times and adding $\tau_i$. The predicted type is the argmax of the weighted average of normalized
type intensities evaluated at the sampled next-event times. Training minimizes the negative log-likelihood of the event sequence.

\noindent\textbf{Generation.}
We use a latent diffusion head for time-series generation.
During training, HeteroNet encodes each irregular series
$\mathcal{O}^{(n)}$ into a latent vector
$\mathbf{z}_0^{(n)}=E_\phi(\mathcal{O}^{(n)})$.
The encoder pools the variate representations $\mathbf{H}$, fuses them
with the sequence representation $\mathbf{h}$, and projects the result
to the latent space. A time-query decoder
$D_\omega(\mathbf{z},\mathcal{Q})$ maps a latent vector and output-time
embeddings to multivariate values. The encoder and decoder are first
trained using reconstruction loss at observed training entries only.
We then freeze them and train a diffusion model on the encoded training
latents. The latent denoiser receives the noisy latent and diffusion-step
embedding. At sampling time, reverse diffusion starts from Gaussian
noise, produces a new latent vector, and decodes it onto $\mathcal{Q}$.
No evaluation-sequence observations or observation masks are supplied
to this sampling procedure.

\section{Experimental Details}

\vspace{-2mm}

\subsection{Dataset}
\label{app:datasets}
\vspace{-2mm}
For classification, we use PhysioNet 2012 (P12) \citep{physionet}, PhysioNet 2019 (P19) \citep{P19},
and PAM \citep{PAM} for mortality prediction, sepsis detection, and human activity
recognition, respectively. After preprocessing, they contain 11,988,
38,803, and 5,333 sequences with 36, 34, and 17 dynamic variates,
respectively. Their missing rates are 88.4\%, 94.9\%, and 60\%.
The training, validation, and test splits follow an 80\%/10\%/10\% ratio.

For interpolation and extrapolation, we use PhysioNet \citep{physionet} and MIMIC \citep{mimic} from
healthcare, Human Activity \citep{humanactivity} from motion sensing, and USHCN \citep{USHCN} from climate
monitoring. They contain 41, 96, 12, and 5 variates, with missing rates
of 85.7\%, 96.7\%, 75\%, and 95\%, respectively, and use
60\%/20\%/20\% training/validation/test splits. The two tasks query
values within and after the observed window, respectively.

For temporal point process modeling, we use Amazon \citep{amazon}, Retweet \citep{retweet}, Taxi \citep{taxi},
and Taobao \citep{taobao} from the EasyTPP benchmark \citep{xue2024easytpp}. These datasets describe product
reviews, retweet cascades, taxi trips, and online shopping interactions,
with 16, 3, 10, and 17 event types, respectively. Each sequence records
event timestamps and types. We adopt the provided data splits and
evaluate the prediction of the next event's time and type.

For generation, we use Sines~\citep{TimeGAN}, Stocks~\citep{TimeGAN},
Energy~\citep{energy_UCI}, and MuJoCo~\citep{mujoco}, containing
5, 6, 28, and 14 variates, respectively. We follow the
irregular-to-regular generation benchmark of Diff-MN~\citep{diff-mn},
using sequence lengths $\{12,24,36\}$ and observation-dropping rates
$\{30\%,50\%,70\%\}$. The dropping rate specifies the incompleteness
of the observations used to learn the generator. Generated sequences
are sampled on the full regular grid and evaluated against the benchmark
reference collection. They are not paired completions of partially
observed evaluation sequences.


\subsection{Baselines}
\label{app:Baselines}
\vspace{-2mm}
We compare HeteroNet with 40 baselines across five tasks.
The shared comparison includes t-PatchGNN \citep{tPatchGNN}, ISTS-PLM \citep{istsplm}, TimeCHEAT \citep{TimeCHEAT}, GraFITi \citep{GraFITi},
KAFNet \citep{kafnet}, APN \citep{APN}, and TFMixer \citep{tfmixer} across all five tasks, together with Trans-mean (the vanilla Transformer \citep{Transformer} with mean imputation for missing values) ,
GRU-D \citep{Che2018}, SeFT \citep{seft}, mTAND \citep{mTAND}, Raindrop \citep{RainDrop}, Warpformer \citep{Warpformer}, and Latent-ODE \citep{Latent-ODE} across
classification, interpolation, and extrapolation, following \citep{istsplm}.
Additional comparisons include Transformer \citep{Transformer}, MTGNN \citep{MTGNN}, DGM$^2$-O \citep{wu2021dynamic} , IP-Net \citep{shukla2019interpolation},
FPT \citep{onefitsall}, Time-LLM \citep{timellm}, and ViTST \citep{li2023time} for classification, and Neural Flow \citep{Neural-Flows} and CRU \citep{CRU}
for interpolation and extrapolation.
For temporal point process modeling, we additionally compare with task-specific baselines: MHP \citep{bacry2017tick},
RMTPP \citep{RMTPP}, NHP \citep{NHP}, SAHP \citep{SAHP}, THP \citep{THP}, AttNHP \citep{attnhp}, ODETPP \citep{odetpp}, FullyNN \citep{fullynn}, and IFTPP \citep{IFTPP}, following \citep{xue2024easytpp}.
For generation, the additional task-specific baselines are KoVAE \citep{KoVAE}, GT-GAN \citep{GT-GAN},
TimeGAN-NCDE \citep{TimeGAN}, TimeVAE-NCDE \citep{desai2021timevae}, Diffusion-NCDE \citep{huang2025timedp}, ProFITi \citep{PROFITI}, HeTVAE \citep{htvae}
, and Diff-MN \citep{diff-mn}.
For methods and settings covered by the published comparisons, baseline results are taken from ISTS-PLM~\citep{istsplm} for classification, interpolation, and extrapolation, EasyTPP~\citep{xue2024easytpp} for the dedicated TPP baselines, and Diff-MN~\citep{diff-mn} for the dedicated generation baselines. Additional general-purpose baseline results are obtained from our own reproductions. TPP entries not reported in EasyTPP~\citep{xue2024easytpp} are marked as ``--''; its event-type error means and standard deviations are expressed in percentage points here.

\subsection{Evaluation Metrics}
\label{app:Metrics}

\vspace{-2mm}

Higher values are better for classification metrics; lower values are
better for the remaining metrics.

\noindent\textbf{Classification.}
For $N$ test samples and $K_{\mathrm{cls}}$ classes, let $y_i$ and
$\widehat y_i$ denote true and predicted labels. PAM uses accuracy
and macro-averaged precision, recall, and F1:
\begin{equation}
\begin{aligned}
\operatorname{Accuracy}
&=\frac{1}{N}\sum_{i=1}^{N}\mathbb{I}[\widehat y_i=y_i],
&
\operatorname{Precision}
&=\frac{1}{K_{\mathrm{cls}}}\sum_{k=1}^{K_{\mathrm{cls}}}
\frac{\mathrm{TP}_k}{\mathrm{TP}_k+\mathrm{FP}_k},\\
\operatorname{Recall}
&=\frac{1}{K_{\mathrm{cls}}}\sum_{k=1}^{K_{\mathrm{cls}}}
\frac{\mathrm{TP}_k}{\mathrm{TP}_k+\mathrm{FN}_k},
&
\operatorname{F1}
&=\frac{1}{K_{\mathrm{cls}}}\sum_{k=1}^{K_{\mathrm{cls}}}
\frac{2\mathrm{TP}_k}{2\mathrm{TP}_k+\mathrm{FP}_k+\mathrm{FN}_k}.
\end{aligned}
\label{eq:app-class-macro}
\end{equation}
Here, $\mathrm{TP}_k$, $\mathrm{FP}_k$, and $\mathrm{FN}_k$ are the
classwise true-positive, false-positive, and false-negative counts.
Zero-denominator terms are set to zero.
P12 and P19 use AUROC and AUPRC, with AUPRC computed as average precision:
\begin{align}
\operatorname{AUROC}&=\int_0^1\operatorname{TPR}(u)\,\mathrm{d}u,
\label{eq:app-auroc}\\
\operatorname{AUPRC}&=\sum_{q=1}^{J}(R_q-R_{q-1})P_q,
\qquad R_0=0.
\label{eq:app-auprc}
\end{align}
Here, $\operatorname{TPR}(u)$ is the true-positive rate at false-positive
rate $u$, and $P_q,R_q$ are precision and recall at decreasing score
thresholds. Classification scores are reported as percentages.

\noindent\textbf{Interpolation and extrapolation.}
Let $N_c$ be the number of valid test targets for variate $c$ and
$\mathcal C_+=\{c:N_c>0\}$. Following the IMTS evaluation protocol,
MSE and MAE average valid errors within each variate and then across variates:
\begin{equation}
\begin{aligned}
\operatorname{MSE}
&=\frac{1}{|\mathcal C_+|}\sum_{c\in\mathcal C_+}
\frac{1}{N_c}\sum_{j=1}^{N_c}(\widehat x_{jc}-x_{jc})^2,\\
\operatorname{MAE}
&=\frac{1}{|\mathcal C_+|}\sum_{c\in\mathcal C_+}
\frac{1}{N_c}\sum_{j=1}^{N_c}|\widehat x_{jc}-x_{jc}|,
\end{aligned}
\label{eq:app-value-errors}
\end{equation}
where $x_{jc}$ and $\widehat x_{jc}$ are true and predicted target values.

\noindent\textbf{Temporal point process modeling.}
Following EasyTPP~\citep{xue2024easytpp}, we evaluate $N_e$ valid next-event predictions using
time RMSE and type error rate:
\begin{equation}
\begin{aligned}
\operatorname{RMSE}
=\sqrt{\frac{1}{N_e}\sum_{i=1}^{N_e}
(\widehat\tau_i-\tau_i)^2}, \quad
\operatorname{Err}(\%)&=\frac{100}{N_e}\sum_{i=1}^{N_e}
\mathbb{I}[\widehat c_i\ne c_i],
\end{aligned}
\label{eq:app-event-errors}
\end{equation}
where $(\tau_i,c_i)$ and $(\widehat\tau_i,\widehat c_i)$ denote true
and predicted event times and types. Let $\mathbb{I}[\cdot]$ denote the
indicator function. Type predictions are obtained by taking the argmax of the weighted average of normalized type intensities over sampled next-event times.

\noindent\textbf{Generation.}
Following Diff-MN~\citep{diff-mn}, we report discriminative score (DS), marginal
distribution difference (MDD), and Kullback--Leibler divergence (KL):
\begin{align}
\operatorname{DS}&=\left|a_{\mathrm{disc}}-\frac{1}{2}\right|,
\label{eq:app-ds}\\
\operatorname{MDD}&=\frac{1}{TCB}
\sum_{t=1}^{T}\sum_{c=1}^{C}\sum_{b=1}^{B}
|f_{tcb}-\widetilde f_{tcb}|,
\label{eq:app-mdd}\\
\operatorname{KL}&=\sum_{b=1}^{B_{\mathrm{KL}}}
p_b\log\frac{p_b}{q_b}.
\label{eq:app-kl}
\end{align}
Here, $a_{\mathrm{disc}}$ is a real-versus-generated discriminator's
accuracy on a balanced held-out set.
MDD compares real and generated histogram densities $f_{tcb}$ and
$\widetilde f_{tcb}$ using $B=20$ shared bins at each of $T$ time
positions and $C$ variates.
For KL, $p_b,q_b$ are normalized histograms of pooled real and generated
values using $B_{\mathrm{KL}}=50$ shared bins, with $10^{-9}$ added to
generated densities before normalization.


\subsection{Implementation Details}
\label{app:implementation}

We implement HeteroNet in PyTorch on a single NVIDIA H100 GPU with 80\,GB memory. Task protocols follow ISTS-PLM~\citep{istsplm}
for classification, interpolation, and extrapolation, EasyTPP~\citep{xue2024easytpp} for TPP, and Diff-MN~\citep{diff-mn} for generation. Batch sizes are 32 for classification/interpolation/extrapolation and 128 for TPP/generation. We use
Adam~\citep{kingma2017adam} for classification and TPP, and
AdamW~\citep{ADAMW} otherwise. Learning rates are $4\times10^{-4}$
for P12 classification, $10^{-3}$ for generation, and
$5\times10^{-4}$ otherwise. For the main benchmarks, HeteroNet's means and standard deviations use three runs, except for the P12 classification result in Tab.~\ref{tab:main_classification}, which uses five runs with random seeds 1--5. The independent P12 baseline in Tab.~\ref{tab:rev-r6} is a separate rerun using seeds 1--3, rather than a subset of those five original runs. Additional tables state their own reporting conventions.

The IMTS loaders pack observations by variate and zero-pad them.
$L_{\mathrm{in}}$ denotes the padded input length before tokenization. Profile density is the observed count divided by this length.
Masks exclude unavailable entries from value statistics and valid
timestamp extrema. Unobserved variates retain zero-count profile
tokens, while unavailable event/transition tokens are masked.
Empty masked-max pools return zero; degenerate time ranges use a
unit denominator, and mean, slope, and kernel denominators use
$10^{-8}$ stabilization. Backbone time features describe relative
within-window timing; regression uses supplied query timestamps.

The main benchmark models are trained separately using class-weighted cross-entropy,
masked MSE (Huber loss on USHCN), or TPP negative log-likelihood.
For TPP, the last at most $W$ events of $\mathcal{O}_{1:i}$ are
selected before time normalization, token selection, and profile
computation. Padded events are masked, and no full-sequence features
are cached. The TPP benchmarks contain event times and categorical types,
without numerical measurement amplitudes. Each event is encoded
as a unit-valued observation in its type channel. For observed
types, the kernel-weighted value averages $\mu_{ck}$ in
Eq.~\ref{eq:continuous-kernel-summary} therefore reduce to one
before numerical stabilization, although $\rho_{ck}$ can still
summarize event timing. The TPP output layer directly maps the
sequence-level representation from Pattern Interaction to
conditional intensities, without Kernel Fusion, following the
history-to-intensity formulation of neural TPP
models~\citep{NHP,THP}. Its intensity head and likelihood retain dataset time units. Target events enter the likelihood but not history encoding.

For generation, observed-entry reconstruction MSE trains the encoder
and time-query decoder. Both are then frozen, and a latent
DDPM~\citep{ddpm} learns standardized training latents using
noise-prediction MSE. Sampling starts from Gaussian noise;
generated latents are inverse-standardized and decoded on a regular
normalized grid, without evaluation observations or marginal
calibration.

\section{Model Analysis}
\vspace{-2mm}

\subsection{Qualitative Evaluation for Generation}
\label{app:generation_visualization}

\begin{figure*}[!ht]
    \centering
    \includegraphics[width=\textwidth]{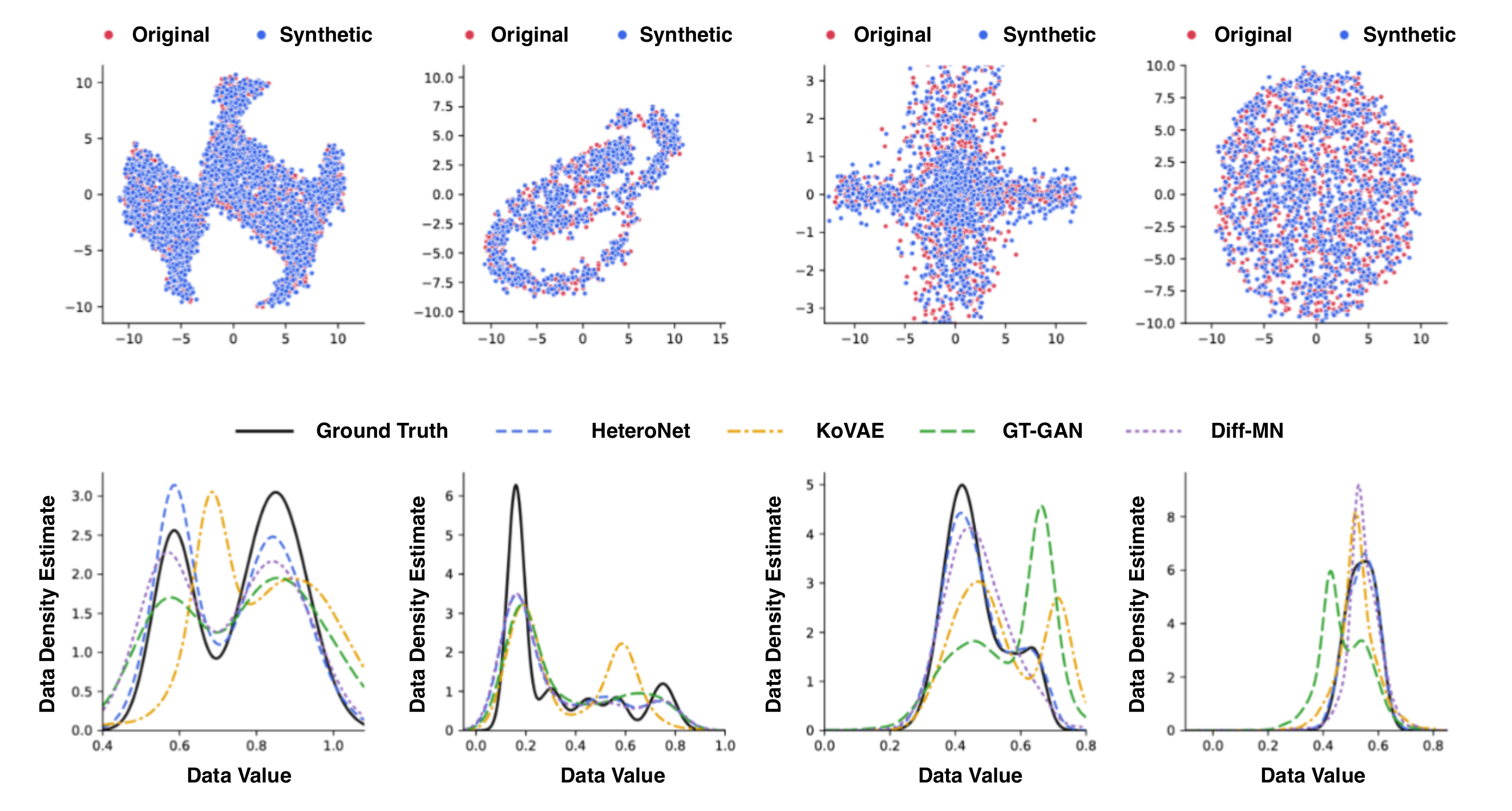}
    \vspace{-5mm}
    \caption{Qualitative comparison of real and generated time series.
    \textbf{Top:} Two-dimensional t-SNE embeddings of real sequences
    and samples generated by HeteroNet.
    \textbf{Bottom:} Marginal value densities of real data and samples
    from HeteroNet and representative generative
    baselines~\citep{KoVAE,GT-GAN,diff-mn}.}
    \label{fig:generation_vis}
\end{figure*}

Following~\citep{diff-mn}, Fig.~\ref{fig:generation_vis} compares
real and generated sequences through two-dimensional t-SNE
embeddings and marginal probability density functions.
From left to right, we evaluate on Sines, Stocks, Energy, and MuJoCo, with a missing rate of 70\%.
HeteroNet's generated samples overlap with the real samples
in the displayed projections, while its density curves show
agreement with prominent features of the reference distributions.
These visualizations complement the quantitative evaluation by
illustrating projected sequence distributions and marginal value
distributions across datasets.

\subsection{Hyperparameter Sensitivity}
\label{app:hyperparam}
\vspace{-2mm}

\begin{figure*}[t]
    \centering
    \includegraphics[width=\textwidth]{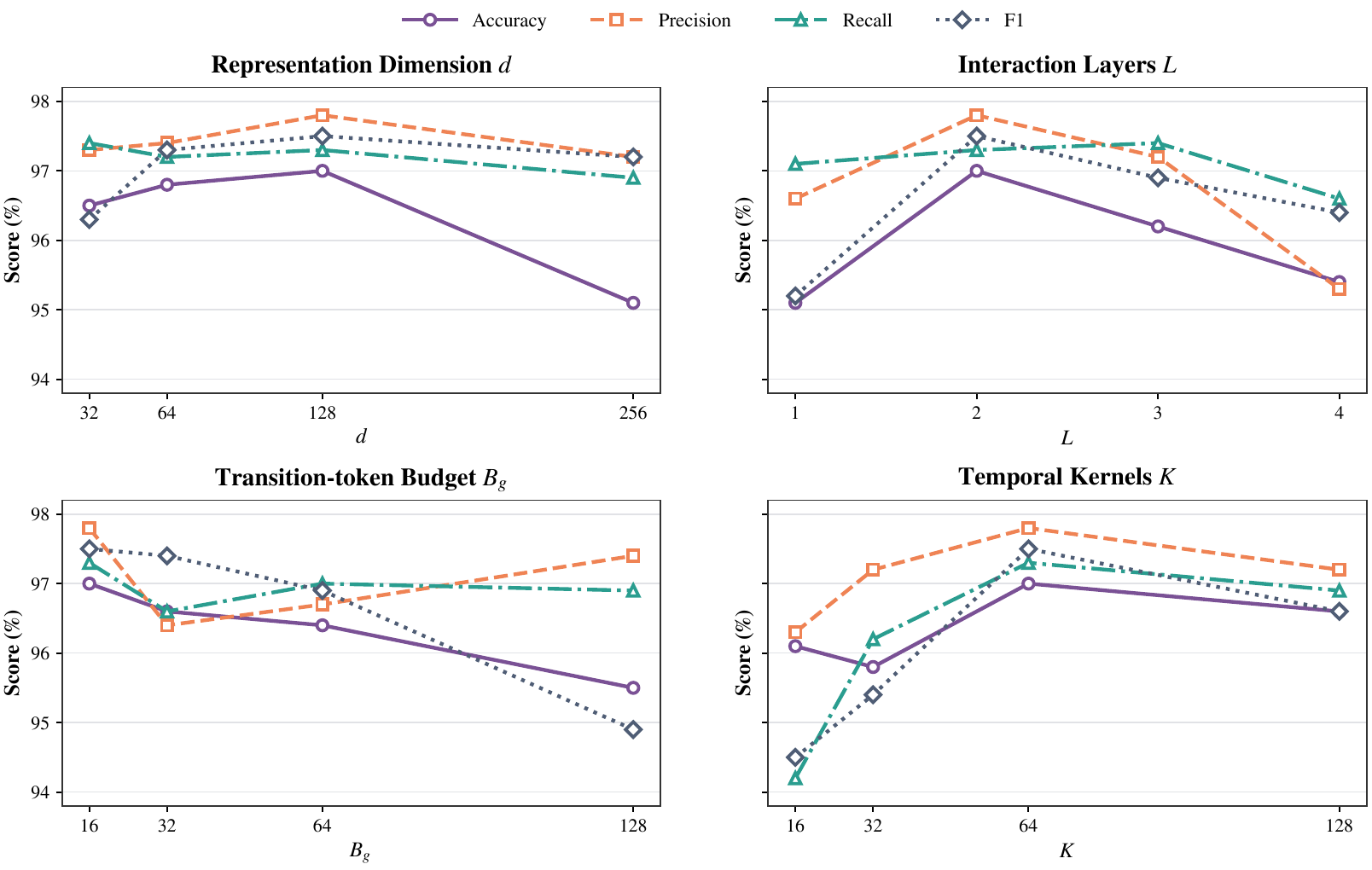}
    \vspace{-2mm}
    \caption{Hyperparameter sensitivity of HeteroNet on PAM.
    We vary the representation dimension $d$, the number of Pattern
    Interaction layers $L$, the transition-token budget $B_g$, and
    the number of temporal kernels $K$, while keeping the remaining
    settings fixed. All metrics are reported in percentage points,
    and higher values are better.}
    \label{fig:hyperparameter-sensitivity}
\end{figure*}

Fig.~\ref{fig:hyperparameter-sensitivity} shows that HeteroNet
performs best with moderate model capacity. Increasing $d$ up to 128
improves Accuracy, Precision, and F1, whereas $d=256$ causes a clear
Accuracy drop. These results favor a moderate representation dimension among
the settings evaluated on PAM. Two interaction layers provide the strongest overall balance among the tested settings, whereas four layers reduce every metric.
The preferred interaction depth may differ across tasks and datasets.

The tokenization and kernel results also favor intermediate
configurations on PAM.
A transition budget of $B_g=16$ provides strong overall performance,
while increasing it to 128 reduces F1.
Increasing $K$ from 16 to 64 improves Recall and F1, followed by
a decline at $K=128$.
These results guide the choice of token budget and kernel resolution
for this dataset.

\subsection{Controlled Backbone and Head Ablations}
\label{app:backbone_head_controls}

We conduct controlled comparisons to distinguish the contributions of
HeteroNet's backbone, output heads, and training objectives
(Tab.~\ref{tab:backbone_head_controls}).
Encoder replacements use identical output-head architectures and
training objectives, with data splits, preprocessing, training budgets,
and evaluation protocols held fixed.
Additional controls isolate the token and kernel branches, remove
individual token types, and disable the prediction head's direct kernel
estimate.
This estimate is specific to interpolation and extrapolation and is
distinct from the backbone's Kernel Fusion branch.
In w/o SPT, Pattern Interaction receives all Observation Encoding outputs without token selection or transition/profile tokens. Each variate representation pools its contextualized observation tokens instead of reading the profile token in Eq.~\ref{eq:variate-pattern-aggregation}. Thus, w/o SPT changes both tokenization and the variate readout. Individual token removals in panel C use the same variate-pooling readout as their full-backbone control. Additional common-readout comparisons appear in Appendix~\ref{app:additional_controls}.
Generation is evaluated on Energy with sequence length 36 and a training
missing rate of 50\%. We also compare MSE and Huber training losses on USHCN.
All entries report point estimates.

\begin{table}[!ht]
  \centering
  \footnotesize
  \setlength{\tabcolsep}{3pt}
  \renewcommand{\arraystretch}{0.95}
  \setlength{\abovecaptionskip}{2pt}
  \setlength{\belowcaptionskip}{4pt}
  \def\ctrlpending{\textcolor{gray}{\textit{TBD}}}
  \def\ctrlna{\textemdash}
  \def\ctrlstd#1#2{\ensuremath{#1\,{\scriptstyle\pm\,#2}}}

    \caption{Controlled ablations of HeteroNet.
    (A) Component removal.
    (B) Encoder replacement with identical heads and objectives.
    (C) Representation and prediction-head controls.
    (D) Training-loss comparison on USHCN.
    Lower is better for all metrics. \textemdash{} indicates that the direct kernel estimate is not used
by the generation head.}
  \label{tab:backbone_head_controls}

  \begin{tabularx}{\linewidth}{@{}
    >{\centering\arraybackslash}p{0.43\linewidth}|
    *{3}{>{\centering\arraybackslash}X}@{}}
    \toprule
    \textbf{Variant}
    & \makecell{\textbf{Interpolation}\\PhysioNet\\MSE ($\times10^{-3}$)}
    & \makecell{\textbf{Extrapolation}\\PhysioNet\\MSE ($\times10^{-3}$)}
    & \makecell{\textbf{Generation}\\Energy (36, 50\%)\\KL ($\times10^{-2}$)} \\
    \midrule
    \multicolumn{4}{c}{\textbf{A. Existing results}} \\
    \midrule
    HeteroNet
      & 4.31 & 4.72 & 1.50 \\
    w/o Observation Encoding
      & 6.61 & 7.20 & 1.92 \\
    w/o Sparse Pattern Tokenization
      & 5.82 & 6.54 & 2.03 \\
    w/o Pattern Interaction
      & 6.32 & 6.65 & 2.12 \\
    w/o Kernel Fusion
      & 6.56 & 7.19 & 2.46  \\
    \midrule
    \multicolumn{4}{c}{\textbf{B. Encoder replacement with identical heads and objectives}} \\
    \midrule
    Mean-pooling MLP
      & 4.59 & 6.23 & 1.65 \\
    Observation Transformer
      & 4.73 & 7.77 & 2.02 \\
    KAFNet encoder
      & 5.55 & 7.12 & 1.71 \\
    TimeCHEAT encoder
      & 5.73 & 6.63 & 1.69 \\
    \midrule
    \multicolumn{4}{c}{\textbf{C. Representation and head}} \\
    \midrule
    Token branch only, head kernel off
      & 4.78 & 5.03 & 1.91 \\
    Kernel branch only, head kernel off
      & 4.82 & 5.12 & 1.99 \\
    Full backbone, head kernel off
  & 5.21 & 5.08 & \ctrlna \\
    Full backbone, shared variate readout
      & 4.43 & 4.89 & 1.68 \\
    w/o Observation tokens
      & 4.45 & 4.87 & 1.63 \\
    w/o Transition tokens
      & 4.48 & 4.88 & 1.69  \\
    w/o Variate-profile tokens
      &  4.44 & 4.89 & 1.67  \\
  \end{tabularx}

  \vspace{4pt}
  \begin{tabularx}{\linewidth}{@{}
    >{\centering\arraybackslash}p{0.32\linewidth}|
    >{\centering\arraybackslash}p{0.15\linewidth}|
    *{2}{>{\centering\arraybackslash}X}@{}}
    \toprule
    \multicolumn{4}{c}{\textbf{D. USHCN loss control with identical prediction heads}} \\
    \midrule
    \textbf{Backbone} & \textbf{Training loss}
    & \makecell{\textbf{Interpolation}\\MSE ($\times10^{-1}$)}
    & \makecell{\textbf{Extrapolation}\\MSE ($\times10^{-1}$)} \\
    \midrule
    HeteroNet (reported) & Huber
      & 5.06 & 5.04 \\
    Observation Transformer & MSE
      & 5.22 & 5.23 \\
    HeteroNet & MSE
      & 5.07 & 5.04 \\
    Observation Transformer & Huber
      & 5.26 & 5.28 \\
    \bottomrule
  \end{tabularx}
\end{table}
 
With identical heads and training objectives, HeteroNet reduces
interpolation MSE, extrapolation MSE, and generation KL by
\textbf{6.1\%}, \textbf{24.2\%}, and \textbf{9.1\%}, respectively,
relative to the strongest alternative encoder in each setting,
supporting the contribution of its heterogeneous pattern representations.
Disabling the prediction head's direct kernel estimate increases
interpolation MSE and extrapolation MSE, showing that this head component also contributes to accuracy.
Without this estimate, combining the token and kernel branches does
not consistently outperform either branch alone, while individual
token removals under the shared readout produce smaller,
task-dependent changes.
On USHCN, HeteroNet outperforms the Observation Transformer under both
training objectives. Replacing Huber with MSE changes its interpolation
MSE slightly and leaves extrapolation MSE unchanged. These comparisons indicate that its advantage over the alternative encoders cannot be explained solely by the output-head architecture or the use of Huber loss.

\subsection{Complementary Kernel Summaries}
\label{app:kernel_visualization}

\begin{figure}[!ht]
    \centering
    \includegraphics[width=\textwidth, trim=15 10 40 10, clip]{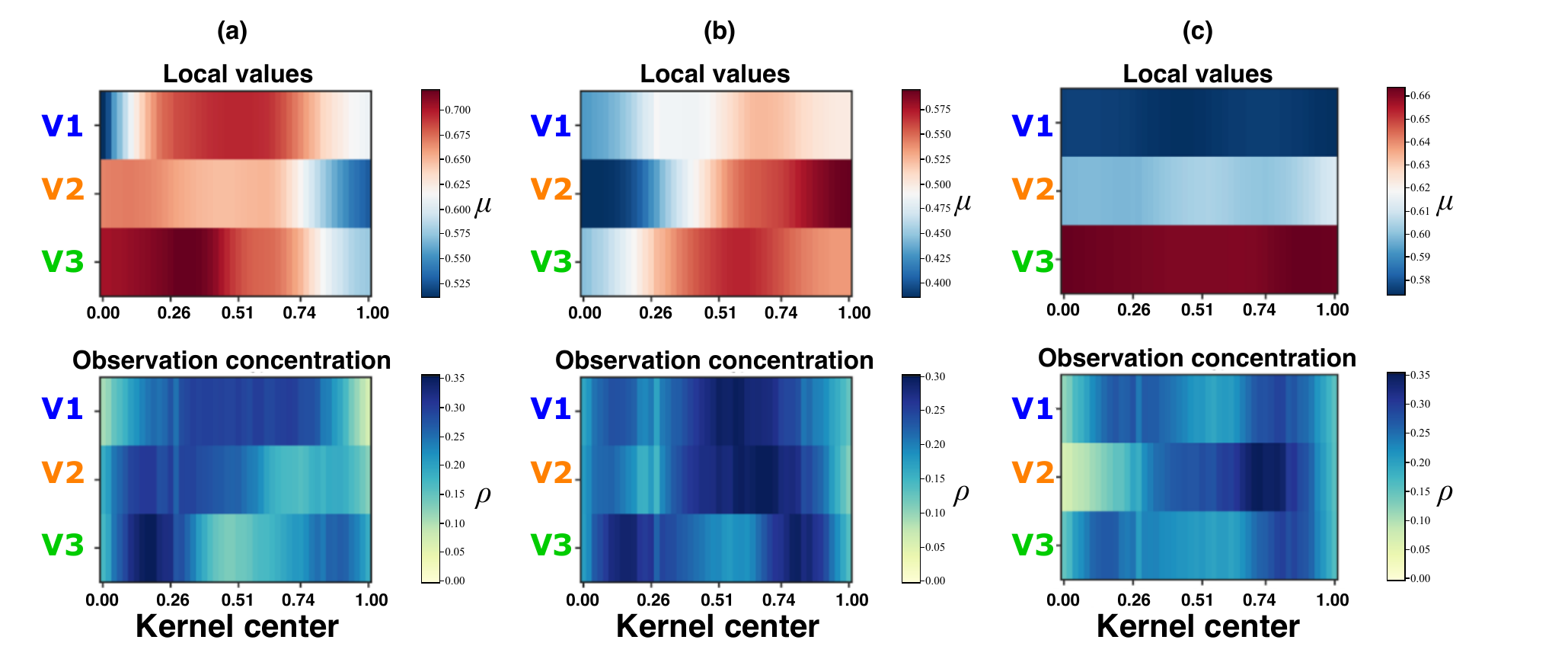}
    \caption{Temporal kernel summaries for three input examples.
    The top row shows kernel-weighted local values $\mu$.
    The bottom row shows observation concentration $\rho$,
    computed as the average kernel weight over observations of each variate.
    Columns correspond to kernel centers in normalized time.}
    \label{fig:kernel_summaries}
\end{figure}

Fig.~\ref{fig:kernel_summaries} visualizes the temporal kernel
summaries computed from all valid observations in three examples.
The local values $\mu$ summarize observed values around each
kernel center, while the observation concentration $\rho$ summarizes
the distribution of observation times through average kernel weights.
Together, they illustrate the local value and sampling information
provided by the full-input branch alongside the selected pattern tokens.

\subsection{Efficiency Analysis}
\label{app:efficiency}

\begin{figure*}[!t]
    \centering
    \begin{subfigure}[t]{0.49\textwidth}
        \centering
        \includegraphics[width=\linewidth]{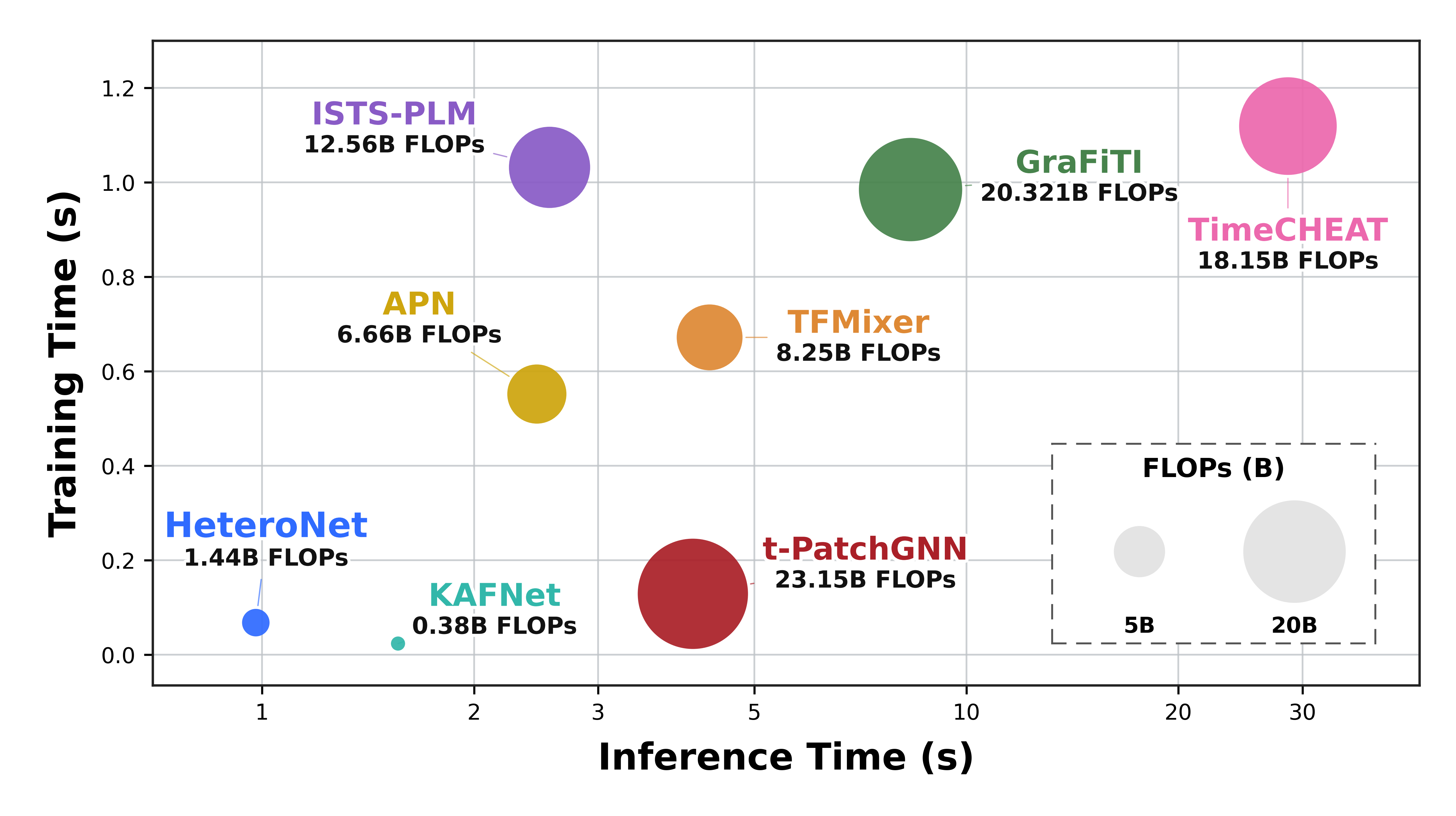}
        \vspace{-3mm}
        \caption{Computational cost measured by FLOPs.}
        \label{fig:efficiency_flops}
    \end{subfigure}
    \hfill
    \begin{subfigure}[t]{0.49\textwidth}
        \centering
        \includegraphics[width=\linewidth]{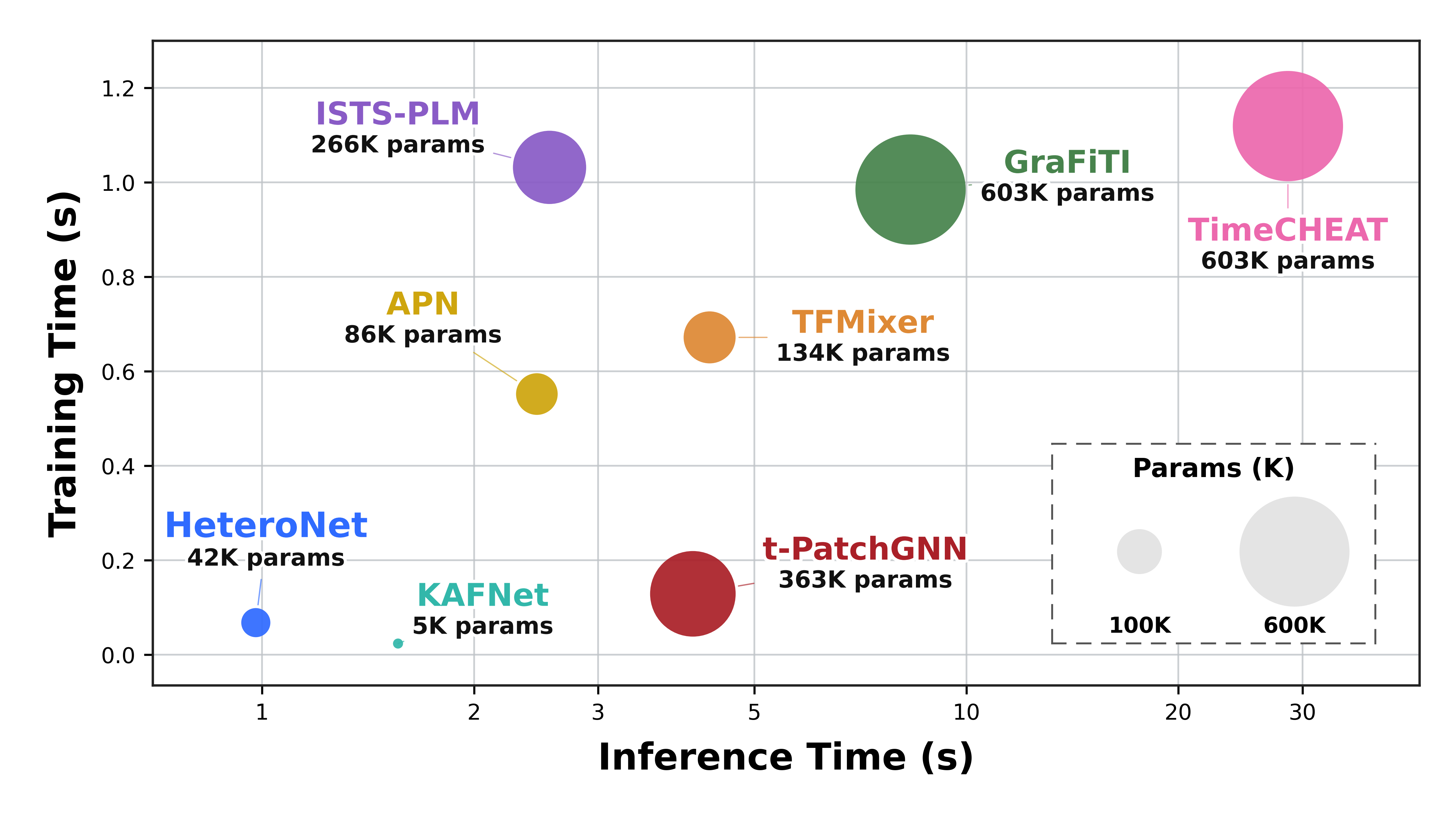}
        \vspace{-3mm}
        \caption{Model size measured by trainable parameters.}
        \label{fig:efficiency_params}
    \end{subfigure}
    \caption{Efficiency comparison on the MIMIC extrapolation task. All measurements use a batch size of 32.
    The horizontal and vertical axes show inference time per sample and training time per step, respectively. Bubble size represents FLOPs in (a) and the number of trainable parameters in (b).}
    \label{fig:efficiency_analysis}
\end{figure*}

As shown in Fig.~\ref{fig:efficiency_analysis}, HeteroNet records
the shortest inference time and the second-shortest training time
among the compared methods in the profiled setting. Its parameter
count and FLOPs are smaller than those of most competitors in this
comparison, although KAFNet has lower values on both measures.
Together with the corresponding predictive results, these measurements
indicate a favorable balance between effectiveness and efficiency
for this setting. Model size varies with the chosen architecture,
while FLOPs also depend on input size; the measurements in this
figure do not represent fixed values across all tasks and datasets.

\section{Complete Experimental Results}
\label{app:full_results}

\vspace{-2mm}
\providecommand{\valstd}[2]{$#1 {\scriptstyle \,\pm\, #2}$}
\providecommand{\valstdb}[2]{}
\providecommand{\valstdu}[2]{}
\renewcommand{\valstdb}[2]{{\color{red}$\textbf{#1} {\scriptstyle \,\pm\, #2}$}}
\renewcommand{\valstdu}[2]{{\color{blue}$\underline{#1} {\scriptstyle \,\pm\, #2}$}}
\providecommand{\boldres}[1]{{\textbf{\textcolor{red}{#1}}}}
\providecommand{\secondres}[1]{{\underline{\textcolor{blue}{#1}}}}

\makeatletter
\setlength{\@fptop}{0pt}
\setlength{\@dblfptop}{0pt}
\makeatother

Tab.~\ref{tab:appx_result_classify}, Tab.~\ref{tab:appx_result_interpolation}, Tab.~\ref{tab:appx_result_extrapolation}, and Tab.~\ref{tab:appx_result_tpp} extend the comparisons in Tab.~\ref{tab:main_classification}, Tab.~\ref{tab:main_interpolation}, Tab.~\ref{tab:main_extrapolation}, and Tab.~\ref{tab:main_tpp}, respectively, with additional baselines. Tab.~\ref{tab:appx_result_gen_12}, Tab.~\ref{tab:appx_result_gen_24}, and Tab.~\ref{tab:appx_result_gen_36} supplement the aggregate generation results in Tab.~\ref{tab:main_generation} with results for sequence lengths 12, 24, and 36, respectively, at each missing rate, including additional baselines.


\subsection{Classification}
\label{app:classification_results}

Tab.~\ref{tab:appx_result_classify} extends the classification comparison to additional baselines. HeteroNet has the highest AUROC and AUPRC on P19 and the highest accuracy, precision, recall, and F1 score on PAM. On P12, its
AUROC is second to ISTS-PLM, while its AUPRC is below ISTS-PLM~\citep{istsplm}, t-PatchGNN~\citep{tPatchGNN}, and TFMixer~\citep{tfmixer}. The P12
results therefore vary by metric, while the P19 and PAM gains hold across
all reported metrics for those datasets.

\begin{table*}[!ht]
\small
\centering
\caption{Complete classification results ($\operatorname{mean} \pm \operatorname{std}$). Best and second-best results over all methods are shown in \textcolor{red}{\textbf{red}} and \textcolor{blue}{\underline{blue}}, respectively. Higher values are better. We use results reported in~\citep{istsplm} where available and
reproduce the remaining baselines.}
\label{tab:appx_result_classify} 
\resizebox{\textwidth}{!}{%
\begin{tabular*}{1.3\textwidth}{@{\extracolsep{\fill}}c|cc|cc|cccc@{}}
\toprule
\multirow{2}{*}{Method} & \multicolumn{2}{c|}{P12} & \multicolumn{2}{c|}{P19} & \multicolumn{4}{c}{PAM} \\ \cmidrule(lr){2-3} \cmidrule(lr){4-5} \cmidrule(lr){6-9}
& AUROC & AUPRC & AUROC & AUPRC & Accuracy & Precision & Recall & F1 score \\ 
\midrule
 
Transformer & \valstd{83.3}{0.7} & \valstd{47.9}{3.6} & \valstd{80.7}{3.8} & \valstd{42.7}{7.7} & \valstd{83.5}{1.5} & \valstd{84.8}{1.5} & \valstd{86.0}{1.2} & \valstd{85.0}{1.3} \\
Trans-mean  & \valstd{82.6}{2.0} & \valstd{46.3}{4.0} & \valstd{83.7}{1.8} & \valstd{45.8}{3.2} & \valstd{83.7}{2.3} & \valstd{84.9}{2.6} & \valstd{86.4}{2.1} & \valstd{85.1}{2.4}\\
MTGNN       & \valstd{74.4}{6.7} & \valstd{35.5}{6.0} & \valstd{81.9}{6.2} & \valstd{39.9}{8.9} & \valstd{83.4}{1.9} & \valstd{85.2}{1.7} & \valstd{86.1}{1.9} & \valstd{85.9}{2.4}\\
DGM$^2$-O   & \valstd{84.4}{1.6} & \valstd{47.3}{3.6} & \valstd{86.7}{3.4} & \valstd{44.7}{11.7}& \valstd{82.4}{2.3} & \valstd{85.2}{1.2} & \valstd{83.9}{2.3} & \valstd{84.3}{1.8}\\
IP-Net      & \valstd{82.6}{1.4} & \valstd{47.6}{3.1} & \valstd{84.6}{1.3} & \valstd{38.1}{3.7} & \valstd{74.3}{3.8} & \valstd{75.6}{2.1} & \valstd{77.9}{2.2} & \valstd{76.6}{2.8}\\
FPT         & \valstd{84.8}{1.1} & \valstd{50.7}{3.0} & \valstd{87.3}{2.9} & \valstd{51.6}{3.6} & \valstd{94.0}{1.4} & \valstd{95.3}{0.9} & \valstd{94.7}{1.1} & \valstd{94.9}{1.1}\\
Time-LLM    & \valstd{84.4}{1.8} & \valstd{50.2}{1.6} & \valstd{85.1}{2.6} & \valstd{50.1}{3.4} & \valstd{93.4}{1.2} & \valstd{94.2}{1.3} & \valstd{94.7}{1.0} & \valstd{94.4}{1.1}\\
ViTST       & \valstd{85.1}{0.8} & \valstd{51.1}{4.1} & \valstd{89.2}{2.0}& \valstd{53.1}{3.4} & \valstd{95.8}{1.3}& \valstd{96.2}{1.3}& \valstd{96.1}{1.1}& \valstd{96.5}{1.2}\\
GRU-D       & \valstd{81.9}{2.1} & \valstd{46.1}{4.7} & \valstd{83.9}{1.7} & \valstd{46.9}{2.1} & \valstd{83.3}{1.6} & \valstd{84.6}{1.2} & \valstd{85.2}{1.6} & \valstd{84.8}{1.2}\\
SeFT        & \valstd{73.9}{2.5} & \valstd{31.1}{4.1} & \valstd{81.2}{2.3} & \valstd{41.9}{3.1} & \valstd{67.1}{2.2} & \valstd{70.0}{2.4} & \valstd{68.2}{1.5} & \valstd{68.5}{1.8}\\
mTAND       & \valstd{84.2}{0.8} & \valstd{48.2}{3.4} & \valstd{84.4}{1.3} & \valstd{50.6}{2.0} & \valstd{92.9}{0.8} & \valstd{93.8}{0.8} & \valstd{94.0}{0.9} & \valstd{93.8}{0.8}\\ 
Raindrop    & \valstd{82.8}{1.7} & \valstd{44.0}{3.0} & \valstd{87.0}{2.3} & \valstd{51.8}{5.5} & \valstd{88.5}{1.5} & \valstd{89.9}{1.5} & \valstd{89.9}{0.6} & \valstd{89.8}{1.0}\\
Warpformer  & \valstd{86.6}{0.8}& \valstd{55.5}{3.5}& \valstd{88.1}{2.5} & \valstd{56.1}{4.4}& \valstd{95.1}{0.8} & \valstd{95.7}{0.8} & \valstd{95.7}{0.9} & \valstd{95.7}{0.8}\\
Latent-ODE  & \valstd{86.9}{0.2} & \valstdu{56.7}{1.2} & \valstd{88.7}{0.4} & \valstd{56.3}{1.2} & \valstd{95.0}{0.5} & \valstd{95.2}{0.3} & \valstd{94.9}{1.3} & \valstd{95.6}{0.6} \\
t-PatchGNN  & \valstd{86.1}{1.1} & \valstd{56.4}{0.9} & \valstdu{90.6}{1.3} & \valstd{57.3}{2.9} & \valstd{96.1}{0.4} & \valstd{96.4}{0.7} & \valstdu{96.9}{0.3} & \valstd{96.4}{1.3} \\
ISTS-PLM    & \valstdb{87.6}{1.4} & \valstdb{57.6}{3.3} & \valstd{89.4}{2.2} & \valstd{56.9}{5.0} & \valstd{96.3}{0.5} & \valstd{96.9}{1.0} & \valstd{96.8}{0.4} & \valstd{96.8}{0.7} \\
TimeCHEAT   & \valstd{84.5}{0.7} & \valstd{48.2}{1.9} & \valstd{89.5}{1.9} & \valstd{56.1}{4.6} & \valstdu{96.5}{0.6} & \valstdu{97.1}{0.5} & \valstdu{96.9}{0.6} & \valstdu{97.0}{0.5} \\
GraFITi     & \valstd{83.2}{0.8} & \valstd{52.1}{1.1} & \valstd{88.2}{0.1} & \valstd{58.3}{0.5} & \valstd{95.2}{0.9} & \valstd{96.8}{0.7} & \valstd{94.6}{0.3} & \valstd{94.7}{0.6} \\
KAFNet      & \valstd{86.2}{0.4} & \valstd{52.1}{0.8} & \valstd{90.1}{0.3} & \valstdu{59.3}{0.6} & \valstd{95.5}{0.6} & \valstdu{97.1}{0.6} & \valstd{96.1}{0.4} & \valstd{95.5}{0.8} \\
APN         & \valstd{85.7}{0.5} & \valstd{53.3}{0.9} & \valstd{89.9}{0.2} & \valstd{58.9}{0.7} & \valstd{95.6}{0.5} & \valstd{96.8}{0.5} & \valstd{95.9}{0.4} & \valstd{95.3}{0.4} \\
TFMixer     & \valstd{86.3}{0.6} & \valstd{54.3}{0.7} & \valstd{89.6}{0.5} & \valstd{58.7}{0.8} & \valstd{95.8}{0.3} & \valstd{96.8}{0.6} & \valstd{96.1}{0.5} & \valstd{95.5}{0.5} \\
\midrule
\textbf{HeteroNet} & \valstdu{87.3}{0.3} & \valstd{54.1}{1.1} & \valstdb{91.8}{0.5} & \valstdb{62.2}{0.5} & \valstdb{97.0}{0.1} & \valstdb{97.8}{0.1} & \valstdb{97.3}{0.1} & \valstdb{97.5}{0.1} \\
\bottomrule
\end{tabular*}
}
\end{table*}

\subsection{Interpolation}
\label{app:interpolation_results}

Tab.~\ref{tab:appx_result_interpolation} shows that HeteroNet obtains the lowest MSE and MAE on all four datasets in the expanded comparison. On MIMIC, its MSE is 1.12, compared with 1.42 for the closest baseline, TimeCHEAT~\citep{TimeCHEAT}. Its leading MSE and MAE results on both Human Activity and USHCN extend this pattern beyond clinical data. The consistent gains in both error metrics support its effectiveness for within-window value reconstruction under the evaluated sampling conditions.

\begin{table*}[!ht]
\small
\centering
\caption{Complete interpolation results ($\operatorname{mean} \pm \operatorname{std}$). Best and second-best results over all methods are shown in \textcolor{red}{\textbf{red}} and \textcolor{blue}{\underline{blue}}, respectively. Lower values are better. We use results reported in~\citep{istsplm} where available and
reproduce the remaining baselines.}
\label{tab:appx_result_interpolation}
\resizebox{\textwidth}{!}{
\begin{tabular}{c|cc|cc|cc|cc}
\toprule
\multirow{2}{*}{Method} & \multicolumn{2}{c|}{PhysioNet} & \multicolumn{2}{c|}{MIMIC}  & \multicolumn{2}{c|}{Human Activity} & \multicolumn{2}{c}{USHCN}\\ 
\cmidrule(lr){2-3} \cmidrule(lr){4-5} \cmidrule(lr){6-7} \cmidrule(lr){8-9}
& MSE$\times10^{-3}$ & MAE$\times10^{-2}$ & MSE$\times10^{-2}$ & MAE$\times10^{-2}$ & MSE$\times10^{-3}$ & MAE$\times10^{-2}$ & MSE$\times10^{-1}$ & MAE$\times10^{-1}$\\ 
\midrule
Trans-mean  & \valstd{7.76}{0.18} & \valstd{4.92}{0.07} & \valstd{1.87}{0.06} & \valstd{7.63}{0.18} & \valstd{3.37}{0.19} & \valstd{3.89}{0.11} & \valstd{7.73}{0.12} & \valstd{4.85}{0.08} \\
Neural Flow & \valstd{6.77}{0.06} & \valstd{4.60}{0.07} & \valstd{2.18}{0.11} & \valstd{8.30}{0.28} & \valstd{3.73}{0.06} & \valstd{4.20}{0.05} & \valstd{7.41}{0.09} & \valstd{4.82}{0.06} \\
CRU         & \valstd{10.30}{0.10}& \valstd{5.47}{0.05} & \valstd{2.52}{0.04} & \valstd{8.87}{0.03} & \valstd{7.17}{0.32} & \valstd{6.35}{0.14} & \valstd{7.45}{0.11} & \valstd{4.82}{0.07} \\
GRU-D       & \valstd{6.18}{0.23} & \valstd{4.35}{0.06} & \valstd{2.06}{0.05} & \valstd{7.83}{0.14} & \valstd{2.74}{0.09} & \valstd{3.40}{0.08} & \valstd{7.20}{0.06} & \valstd{4.42}{0.05} \\
SeFT        & \valstd{9.46}{0.12} & \valstd{5.51}{0.12} & \valstd{2.12}{0.02} & \valstd{8.08}{0.11} & \valstd{14.95}{0.03}& \valstd{9.42}{0.02} & \valstd{6.77}{0.10} & \valstd{4.19}{0.06} \\
mTAND       & \valstd{5.65}{0.08} & \valstd{4.18}{0.07} & \valstd{1.93}{0.05} & \valstd{7.49}{0.08} & \valstd{2.07}{0.17} & \valstd{2.74}{0.23} & \valstd{6.42}{0.08} & \valstd{4.33}{0.12} \\
Raindrop    & \valstd{10.65}{0.12}& \valstd{5.80}{0.07} & \valstd{2.31}{0.04} & \valstd{8.62}{0.10} & \valstd{15.21}{0.12}& \valstd{9.51}{0.05} & \valstd{6.88}{0.08} & \valstd{3.65}{0.06} \\
Warpformer  & \valstd{6.37}{0.34} & \valstd{4.43}{0.20} & \valstd{1.93}{0.06} & \valstd{7.57}{0.12} & \valstd{2.59}{0.15} & \valstd{3.20}{0.11} & \valstd{6.12}{0.06} & \valstd{3.38}{0.05}\\
Latent-ODE  & \valstd{6.84}{0.34} & \valstd{4.67}{0.14} & \valstd{1.89}{0.08} & \valstd{7.67}{0.47} & \valstd{3.12}{0.22} & \valstd{3.76}{0.16} & \valstd{6.22}{0.04} & \valstd{3.51}{0.09} \\
t-PatchGNN  & \valstd{4.75}{0.03} & \valstd{3.59}{0.03} & \valstd{1.55}{0.08} & \valstd{6.25}{0.21} & \valstd{1.95}{0.12} & \valstd{2.54}{0.14} & \valstd{5.63}{0.04} & \valstd{3.25}{0.03} \\
ISTS-PLM    & \valstdu{4.55}{0.08} & \valstdu{3.37}{0.02} & \valstd{1.47}{0.01} & \valstd{5.94}{0.01} & \valstdu{1.93}{0.01} & \valstdu{2.52}{0.01} & \valstdu{5.45}{0.08} & \valstdu{2.92}{0.06} \\
TimeCHEAT   & \valstd{5.18}{0.08} & \valstd{3.55}{0.06} & \valstdu{1.42}{0.08} & \valstdu{5.91}{0.05} & \valstd{2.12}{0.11} & \valstd{2.89}{0.04} & \valstd{5.46}{0.07} & \valstd{2.95}{0.06} \\
GraFITi     & \valstd{5.11}{0.13} & \valstd{3.61}{0.07} & \valstd{1.44}{0.10} & \valstd{5.94}{0.06} & \valstd{2.43}{0.06} & \valstd{3.12}{0.05} & \valstd{6.55}{0.11} & \valstd{3.01}{0.09} \\
KAFNet      & \valstd{6.52}{0.03} & \valstd{4.26}{0.05} & \valstd{1.58}{0.08} & \valstd{6.12}{0.11} & \valstd{2.93}{0.03} & \valstd{3.37}{0.08} & \valstd{7.68}{0.06} & \valstd{3.05}{0.04} \\
APN         & \valstd{6.12}{0.04} & \valstd{4.04}{0.08} & \valstd{1.66}{0.05} & \valstd{6.02}{0.03} & \valstdu{1.93}{0.05} & \valstd{2.89}{0.06} & \valstd{7.78}{0.03} & \valstd{3.29}{0.02} \\
TFMixer     & \valstd{5.53}{0.04} & \valstd{4.04}{0.06} & \valstd{1.88}{0.07} & \valstd{5.92}{0.06} & \valstd{2.24}{0.05} & \valstd{3.05}{0.02} & \valstd{7.06}{0.08} & \valstd{3.49}{0.05} \\
\midrule
\textbf{HeteroNet} & \valstdb{4.31}{0.03} & \valstdb{3.13}{0.03} & \valstdb{1.12}{0.04} & \valstdb{5.38}{0.11} & \valstdb{1.76}{0.01} & \valstdb{2.28}{0.02} & \valstdb{5.06}{0.01} & \valstdb{2.77}{0.01} \\
\bottomrule
\end{tabular}
}
\end{table*}

\subsection{Extrapolation}
\label{app:extrapolation_results}

Tab.~\ref{tab:appx_result_extrapolation} shows that HeteroNet leads five of eight metrics: both MSE and MAE on PhysioNet and Human Activity, and MAE on USHCN. On MIMIC, KAFNet~\citep{kafnet} achieves lower MSE and MAE; on USHCN, TimeCHEAT~\citep{TimeCHEAT} achieves lower MSE. Compared with the interpolation results, these differences on MIMIC
and USHCN show that strong within-window reconstruction does not guarantee the lowest future-prediction error on every dataset.

\begin{table*}[!ht]
\small
\centering
\caption{Complete extrapolation results ($\operatorname{mean} \pm \operatorname{std}$). Best and second-best results over all methods are shown in \textcolor{red}{\textbf{red}} and \textcolor{blue}{\underline{blue}}, respectively. Lower values are better. For those baselines that already included in~\citep{istsplm}, we use the results, and reproduced others.}
\label{tab:appx_result_extrapolation}
\resizebox{\textwidth}{!}{
\begin{tabular}{c|cc|cc|cc|cc}
\toprule
\multirow{2}{*}{Method} & \multicolumn{2}{c|}{PhysioNet} & \multicolumn{2}{c|}{MIMIC}  & \multicolumn{2}{c|}{Human Activity} & \multicolumn{2}{c}{USHCN}\\ 
\cmidrule(lr){2-3} \cmidrule(lr){4-5} \cmidrule(lr){6-7} \cmidrule(lr){8-9}
& MSE$\times10^{-3}$ & MAE$\times10^{-2}$ & MSE$\times10^{-2}$ & MAE$\times10^{-2}$ & MSE$\times10^{-3}$ & MAE$\times10^{-2}$ & MSE$\times10^{-1}$ & MAE$\times10^{-1}$\\ 
\midrule
Trans-mean  & \valstd{7.45}{0.26} & \valstd{4.97}{0.16} & \valstd{1.76}{0.02} & \valstd{7.59}{0.10} & \valstd{3.65}{0.11} & \valstd{4.20}{0.11} & \valstd{6.11}{0.15} & \valstd{3.87}{0.05} \\
Neural Flow & \valstd{7.20}{0.07} & \valstd{4.67}{0.04} & \valstd{1.87}{0.05} & \valstd{8.03}{0.19} & \valstd{4.05}{0.13} & \valstd{4.46}{0.09} & \valstd{5.35}{0.04} & \valstd{3.24}{0.06} \\
CRU         & \valstd{8.56}{0.26} & \valstd{5.16}{0.09} & \valstd{1.97}{0.02} & \valstd{7.93}{0.19} & \valstd{6.97}{0.78} & \valstd{6.30}{0.47} & \valstd{6.07}{0.06} & \valstd{3.53}{0.13} \\
GRU-D       & \valstd{5.59}{0.09} & \valstd{4.08}{0.05} & \valstd{1.76}{0.03} & \valstd{7.53}{0.09} & \valstd{2.94}{0.05} & \valstd{3.53}{0.06} & \valstd{5.54}{0.13} & \valstd{3.42}{0.20} \\
SeFT        & \valstd{9.22}{0.18} & \valstd{5.40}{0.08} & \valstd{1.87}{0.01} & \valstd{7.84}{0.08} & \valstd{12.20}{0.17}& \valstd{8.43}{0.07} & \valstd{5.83}{0.10} & \valstd{3.71}{0.09} \\
mTAND       & \valstd{6.23}{0.24} & \valstd{4.51}{0.17} & \valstd{1.85}{0.06} & \valstd{7.73}{0.13} & \valstd{3.22}{0.07} & \valstd{3.81}{0.07} & \valstd{5.34}{0.04} & \valstd{3.26}{0.09} \\
Raindrop    & \valstd{9.82}{0.08} & \valstd{5.57}{0.06} & \valstd{1.99}{0.03} & \valstd{8.27}{0.07} & \valstd{14.92}{0.14}& \valstd{9.45}{0.05} & \valstd{5.79}{0.03} & \valstd{3.68}{0.12} \\
Warpformer  & \valstd{5.94}{0.35} & \valstd{4.21}{0.12} & \valstd{1.73}{0.04} & \valstd{7.58}{0.13} & \valstd{2.79}{0.04} & \valstd{3.39}{0.03} & \valstd{5.25}{0.04} & \valstd{3.23}{0.02} \\
Latent-ODE  & \valstd{6.05}{0.57} & \valstd{4.23}{0.17} & \valstd{1.89}{0.19} & \valstd{8.11}{0.52} & \valstd{3.34}{0.11} & \valstd{3.94}{0.12} & \valstd{5.62}{0.03} & \valstd{3.62}{0.10} \\
t-PatchGNN  & \valstd{4.98}{0.08} & \valstd{3.72}{0.03} & \valstd{1.69}{0.03} & \valstd{7.22}{0.09} & \valstd{2.66}{0.03} & \valstd{3.15}{0.02} & \valstdu{5.00}{0.04} & \valstd{3.10}{0.04} \\
ISTS-PLM    & \valstdu{4.92}{0.05} & \valstd{3.65}{0.04} & \valstdu{1.64}{0.02} & \valstd{7.02}{0.14} & \valstd{2.58}{0.03} & \valstd{3.12}{0.04} & \valstd{5.06}{0.03} & \valstdu{2.88}{0.02} \\
TimeCHEAT   & \valstd{5.07}{0.02} & \valstd{3.90}{0.01} & \valstd{1.70}{0.02} & \valstd{7.43}{0.06} & \valstd{4.05}{0.06} & \valstd{4.65}{0.03} & \valstdb{4.45}{0.03} & \valstd{3.12}{0.05} \\
GraFITi     & \valstd{6.01}{0.06} & \valstd{3.73}{0.03} & \valstd{1.72}{0.03} & \valstdu{6.95}{0.05} & \valstd{2.73}{0.03} & \valstd{3.15}{0.02} & \valstd{5.11}{0.02} & \valstd{3.09}{0.04} \\
KAFNet      & \valstd{5.90}{0.02} & \valstdu{3.54}{0.01} & \valstdb{1.59}{0.02} & \valstdb{6.84}{0.06} & \valstdu{2.55}{0.05} & \valstdu{3.07}{0.05} & \valstd{5.02}{0.04} & \valstd{2.98}{0.02} \\
APN         & \valstd{5.04}{0.02} & \valstd{3.63}{0.04} & \valstd{1.85}{0.02} & \valstd{7.01}{0.04} & \valstd{2.63}{0.06} & \valstd{3.15}{0.04} & \valstd{5.13}{0.03} & \valstd{3.04}{0.04} \\
TFMixer     & \valstd{5.01}{0.03} & \valstd{3.62}{0.05} & \valstd{1.88}{0.04} & \valstd{7.03}{0.06} & \valstd{2.60}{0.04} & \valstd{3.14}{0.02} & \valstd{5.11}{0.01} & \valstd{3.00}{0.06} \\
\midrule
\textbf{HeteroNet} & \valstdb{4.72}{0.02} & \valstdb{3.46}{0.02} & \valstd{1.68}{0.06} & \valstd{6.98}{0.08} & \valstdb{2.53}{0.01} & \valstdb{3.04}{0.01} & \valstd{5.04}{0.01} & \valstdb{2.83}{0.02} \\
\bottomrule
\end{tabular}
}
\end{table*}

\subsection{Temporal Point Process}
\label{app:tpp_results}

Tab.~\ref{tab:appx_result_tpp} shows that HeteroNet has the lowest event-time RMSE on Amazon, Retweet and Taxi. It also has the lowest event-type error on Taobao. The relative strengths differ between prediction targets: on Taxi, NHP~\citep{NHP} has lower type
error, while on Taobao, AttNHP and FullyNN~\citep{fullynn} have lower time RMSE. In this task, event values are fixed at one, and the TPP head uses the token representation without Kernel Fusion. The component ablation in Fig.~\ref{fig:ablation} evaluates this
configuration on Amazon event-time prediction.

\begin{table*}[!ht]
\small
\centering
\caption{Complete TPP event-prediction results
($\operatorname{mean} \pm \operatorname{std}$).
Best and second-best results over all methods are shown in
\textcolor{red}{\textbf{red}} and
\textcolor{blue}{\underline{blue}}, respectively.
Lower values are better; unavailable results are denoted by ``--''. Results for dedicated TPP baselines are taken from
EasyTPP~\citep{xue2024easytpp}; we reproduce the remaining baselines.}
\label{tab:appx_result_tpp}
\resizebox{\textwidth}{!}{
\begin{tabular}{ c | cc cc cc cc}
\toprule
\multirow{2}{*}{Method}
& \multicolumn{2}{c}{Amazon}
& \multicolumn{2}{c}{Retweet}
& \multicolumn{2}{c}{Taxi}
& \multicolumn{2}{c}{Taobao} \\
\cmidrule(lr){2-3}
\cmidrule(lr){4-5}
\cmidrule(lr){6-7}
\cmidrule(lr){8-9}
& RMSE & Err(\%)
& RMSE & Err(\%)
& RMSE & Err(\%)
& RMSE & Err(\%) \\
\midrule
MHP
& \valstd{0.635}{0.005}
& \valstd{75.9}{0.50}
& \valstd{22.92}{0.212}
& \valstd{55.7}{0.40}
& \valstd{0.382}{0.002}
& \valstd{9.5}{0.04}
& \valstd{0.539}{0.004}
& \valstd{68.1}{0.40} \\

RMTPP
& \valstd{0.620}{0.005}
& \valstd{68.1}{0.60}
& \valstd{22.31}{0.209}
& \valstd{44.1}{0.30}
& \valstd{0.371}{0.003}
& \valstd{9.5}{0.03}
& \valstdu{0.531}{0.005}
& \valstd{55.8}{0.40} \\

NHP
& \valstd{0.621}{0.005}
& \valstd{67.1}{0.60}
& \valstdu{21.90}{0.184}
& \valstdu{40.0}{0.20}
& \secondstd{0.369}{0.003}
& \valstdb{8.5}{0.05}
& \valstdu{0.531}{0.005}
& \valstd{54.2}{0.60} \\

SAHP
& \valstd{0.619}{0.005}
& \valstd{67.7}{0.60}
& \valstd{22.40}{0.301}
& \valstd{41.6}{0.20}
& \valstd{0.372}{0.003}
& \valstd{9.8}{0.08}
& \valstd{0.532}{0.004}
& \valstd{54.6}{0.20} \\

THP
& \valstd{0.621}{0.003}
& \valstd{66.1}{0.70}
& \valstd{22.01}{0.188}
& \valstd{41.5}{0.30}
& \valstd{0.370}{0.003}
& \valstd{8.7}{0.06}
& \valstdu{0.531}{0.003}
& \valstdu{53.6}{0.40} \\

AttNHP
& \valstd{0.621}{0.005}
& \valstdb{65.3}{0.60}
& \valstd{22.19}{0.180}
& \valstd{40.1}{0.30}
& \valstd{0.371}{0.003}
& \valstd{8.7}{0.04}
& \valstdb{0.529}{0.005}
& \valstd{53.7}{0.10} \\

ODETPP
& \valstd{0.620}{0.006}
& \valstdu{65.8}{0.80}
& \valstd{22.48}{0.175}
& \valstd{43.2}{0.40}
& \valstd{0.371}{0.003}
& \valstd{10.5}{0.08}
& \valstd{0.533}{0.005}
& \valstd{55.4}{0.70} \\

FullyNN
& \valstd{0.615}{0.005}
& --
& \valstd{21.92}{0.159}
& --
& \valstd{0.373}{0.003}
& --
& \valstdb{0.529}{0.005}
& -- \\

IFTPP
& \valstd{0.618}{0.005}
& \valstd{67.5}{0.70}
& \valstd{22.18}{0.204}
& \valstdb{39.7}{0.30}
& \valstd{0.377}{0.003}
& \valstdu{8.6}{0.60}
& \valstdu{0.531}{0.005}
& \valstd{55.4}{0.40} \\
\midrule
t-PatchGNN
& \valstd{0.638}{0.013}
& \valstd{74.5}{0.1}
& \valstd{24.1}{0.2}
& \valstd{43.3}{0.5}
& \valstd{0.382}{0.040}
& \valstd{12.1}{0.6}
& \valstd{0.562}{0.012}
& \valstd{72.4}{0.11} \\

ISTS-PLM
& \valstd{0.646}{0.012}
& \valstd{69.7}{0.1}
& \valstd{24.4}{0.2}
& \valstd{42.9}{0.6}
& \valstd{0.384}{0.043}
& \valstd{12.0}{0.7}
& \valstd{0.545}{0.007}
& \valstd{70.9}{0.08} \\

TimeCHEAT
& \valstd{0.641}{0.011}
& \valstd{70.9}{0.2}
& \valstd{24.0}{0.2}
& \valstd{45.6}{0.4}
& \valstd{0.380}{0.041}
& \valstd{12.2}{0.4}
& \valstd{0.555}{0.010}
& \valstd{69.3}{0.22} \\

GraFITi
& \valstd{0.639}{0.013}
& \valstd{69.6}{0.2}
& \valstd{24.4}{0.2}
& \valstd{42.5}{0.3}
& \valstd{0.386}{0.042}
& \valstd{11.8}{0.7}
& \valstd{0.561}{0.012}
& \valstd{70.2}{0.07} \\

KAFNet
& \valstdu{0.555}{0.022}
& \valstd{68.8}{0.1}
& \valstd{24.0}{0.2}
& \valstd{43.2}{0.4}
& \valstd{0.382}{0.041}
& \valstd{12.2}{0.6}
& \valstd{0.558}{0.005}
& \valstd{71.3}{0.33} \\

APN
& \valstd{0.655}{0.018}
& \valstd{71.8}{0.1}
& \valstd{23.9}{0.2}
& \valstd{42.8}{0.9}
& \valstd{0.388}{0.043}
& \valstd{11.9}{0.7}
& \valstd{0.556}{0.006}
& \valstd{73.3}{0.23} \\

TFMixer
& \valstd{0.619}{0.012}
& \valstd{67.9}{0.28}
& \valstd{22.4}{0.171}
& \valstd{41.7}{0.2}
& \valstd{0.373}{0.036}
& \valstd{9.8}{0.10}
& \valstd{0.565}{0.013}
& \valstd{56.1}{0.12} \\
\midrule
\textbf{HeteroNet}
& \valstdb{0.514}{0.004}
& \valstd{66.7}{0.26}
& \valstdb{21.65}{0.1}
& \valstd{40.6}{0.2}
& \valstdb{0.368}{0.002}
& \valstd{10.6}{0.4}
& \valstd{0.552}{0.008}
& \valstdb{41.9}{0.33} \\
\bottomrule
\end{tabular}
}
\end{table*}

\subsection{Generation}
\label{app:generation_results}

The three generation tables compare dedicated generative models and general-purpose IMTS baselines at missing rates of 30\%, 50\%, and 70\%. Results for the general-purpose IMTS baselines are obtained from our reproductions. Results for the dedicated generative models are taken from Diff-MN~\citep{diff-mn}, which does not report across-run standard deviations for these comparisons. To present all methods consistently, we therefore report point estimates for every method, including HeteroNet.

\begin{table*}[!ht]
\small
\centering
\setlength{\tabcolsep}{4pt}
\renewcommand{\arraystretch}{1.15} 
\caption{Complete generation results for sequence length 12. Best and second-best results are highlighted in \textcolor{red}{\textbf{red}} and \textcolor{blue}{\underline{blue}}, respectively. Lower values are better. Results for dedicated generation baselines are taken from
Diff-MN~\citep{diff-mn}; we reproduce the remaining baselines.}
\label{tab:appx_result_gen_12}
\resizebox{\textwidth}{!}{
\begin{tabular}{c c | cccc | cccc | cccc}
\toprule
\multirow{2}{*}{Metric} & \multirow{2}{*}{Method} & \multicolumn{4}{c|}{30\% Dropped} & \multicolumn{4}{c|}{50\% Dropped} & \multicolumn{4}{c}{70\% Dropped} \\
\cmidrule(lr){3-6} \cmidrule(lr){7-10} \cmidrule(lr){11-14}
& & Sines & Stocks & Energy & MuJoCo & Sines & Stocks & Energy & MuJoCo & Sines & Stocks & Energy & MuJoCo \\ 
\midrule
\multirow{16}{*}{\rotatebox{90}{DS \scriptsize{($\times10^{-2}$)}}} 
& KoVAE & 21.8 & \secondres{10.3} & 50.0 & 35.8 & 20.2 & \secondres{10.6} & 50.0 & 39.0 & 21.1 & 22.8 & 50.0 & 45.1 \\
& GT-GAN & 30.0 & 38.5 & 49.9 & 49.8 & 42.3 & 35.7 & 49.9 & 49.6 & 43.4 & 37.0 & 49.8 & 49.7 \\
& TimeGAN-NCDE & 46.8 & 36.9 & 49.8 & 48.7 & 42.2 & 47.2 & 49.9 & 49.9 & 42.9 & 47.9 & 50.0 & 49.8 \\
& TimeVAE-NCDE & 35.4 & 49.3 & 49.6 & 43.3 & 46.6 & 49.7 & 49.1 & 47.7 & 50.0 & 49.7 & 49.8 & 48.0 \\
& Diffusion-NCDE & 26.4 & 42.8 & 42.6 & 32.3 & 35.3 & 47.2 & 48.2 & 43.7 & 48.0 & 49.1 & 49.7 & 47.5 \\
& ProFITi & 29.0 & 44.0 & 49.2 & 49.0 & 33.9 & 47.8 & 49.8 & 49.6 & 41.0 & 48.6 & 50.0 & 49.7 \\
& HeTVAE & 50.0 & 36.8 & 49.3 & 49.9 & 50.0 & 47.8 & 49.9 & 50.0 & 50.0 & 49.3 & 50.0 & 50.0 \\
& Diff-MN & \secondres{7.7} & \boldres{8.4} & 38.6 & \secondres{26.8} & \secondres{13.0} & \boldres{4.2} & 47.2 & 41.7 & 22.2 & \secondres{5.4} & 49.4 & 45.0 \\
\cmidrule{2-14}
& t-PatchGNN & 32.2 & 16.9 & \secondres{21.4} & 46.8 & 19.5 & 15.6 & 32.5 & 28.5 & 19.2 & 21.1 & 46.2 & 45.2 \\
& ISTS-PLM & 28.4 & 18.7 & 33.9 & 45.2 & 22.1 & 17.5 & 31.8 & 26.9 & \secondres{8.2} & 23.7 & 48.3 & 46.6 \\
& TimeCHEAT & 34.1 & 15.8 & 25.6 & 47.9 & 18.3 & 20.5 & 35.2 & 29.1 & 21.8 & 24.4 & 44.7 & 9.3 \\
& GraFITi & 30.7 & 20.2 & 28.1 & 43.5 & 17.9 & 16.4 & 33.6 & 27.4 & 19.7 & 46.2 & 47.1 & 6.5 \\
& KAFNet & 29.5 & 17.3 & 24.2 & 49.1 & 20.6 & 14.8 & 32.1 & 25.8 & 18.9 & 25.3 & 48.8 & 7.1 \\
& APN & 31.8 & 19.4 & 26.7 & 44.6 & 21.3 & 15.2 & 34.9 & 28.7 & 22.4 & 27.8 & 46.5 & 8.8 \\
& TFMixer & 27.6 & 16.1 & 30.4 & 46.3 & 18.8 & 17.9 & \secondres{30.2} & \secondres{24.5} & 24.6 & 24.9 & \secondres{43.8} & \secondres{5.7} \\
& \textbf{HeteroNet} & \boldres{4.8} & 13.7 & \boldres{19.0} & \boldres{23.3} & \boldres{12.2} & 17.7 & \boldres{22.4} & \boldres{22.6} & \boldres{1.5} & \boldres{2.8} & \boldres{32.2} & \boldres{4.1} \\

\midrule
\multirow{16}{*}{\rotatebox{90}{MDD \scriptsize{($\times10^{-1}$)}}} 
& KoVAE & 101.4 & 2.9 & 3.4 & 3.3 & 101.2 & 2.9 & 3.8 & 3.7 & 101.3 & 3.1 & 4.0 & 6.4 \\
& GT-GAN & 35.7 & 7.5 & 6.0 & 5.4 & 39.0 & 6.0 & 4.1 & 5.7 & 33.8 & 7.3 & 5.6 & 5.9 \\
& TimeGAN-NCDE & 46.0 & 11.1 & 10.2 & 12.6 & 48.0 & 16.3 & 14.0 & 14.9 & 53.5 & 17.2 & 15.0 & 17.6 \\
& TimeVAE-NCDE & 86.6 & 7.1 & 4.5 & 4.6 & 60.5 & 8.6 & 5.9 & 5.9 & 51.8 & 10.5 & 6.5 & 7.1 \\
& Diffusion-NCDE & 21.5 & 3.3 & 3.1 & \secondres{2.8} & 21.3 & 5.4 & 3.7 & 4.3 & 29.0 & 8.5 & 5.1 & 5.1 \\
& ProFITi & 12.8 & 3.2 & \secondres{2.5} & 3.0 & \secondres{13.4} & 4.2 & 3.4 & 3.6 & \secondres{15.8} & 4.4 & 4.4 & 4.5 \\
& HeTVAE & 35.9 & 6.0 & 6.4 & 5.1 & 42.5 & 7.5 & 11.1 & 10.9 & 51.3 & 9.9 & 12.7 & 11.1 \\
& Diff-MN & \secondres{10.2} & \secondres{1.6} & 3.0 & 3.0 & \secondres{13.4} & \secondres{2.0} & \secondres{2.5} & \secondres{3.2} & 17.8 & \secondres{2.2} & \secondres{3.2} & \secondres{3.4} \\
\cmidrule{2-14}
& t-PatchGNN & 44.2 & 12.3 & 9.8 & 13.5 & 50.1 & 15.7 & 13.2 & 15.1 & 55.2 & 16.8 & 14.5 & 18.3 \\
& ISTS-PLM & 47.8 & 10.5 & 11.4 & 12.1 & 45.6 & 17.1 & 15.3 & 16.2 & 52.1 & 18.4 & 13.8 & 8.9 \\
& TimeCHEAT & 43.5 & 13.2 & 10.7 & 14.2 & 49.3 & 16.5 & 14.1 & 15.8 & 54.7 & 17.9 & 15.2 & 19.1 \\
& GraFITi & 48.9 & 11.8 & 9.5 & 13.1 & 46.4 & 15.2 & 13.6 & 16.5 & 51.8 & 18.7 & 14.3 & 7.2 \\
& KAFNet & 45.1 & 12.7 & 11.6 & 12.4 & 52.0 & 17.3 & 15.8 & 14.7 & 56.1 & 16.1 & 13.9 & 20.5 \\
& APN & 42.8 & 10.9 & 10.1 & 13.8 & 47.5 & 16.8 & 14.4 & 17.2 & 53.9 & 17.5 & 15.6 & 8.3 \\
& TFMixer & 49.6 & 13.1 & 12.3 & 11.9 & 44.7 & 15.9 & 13.7 & 15.3 & 50.2 & 18.2 & 14.8 & 21.2 \\
& \textbf{HeteroNet} & \boldres{8.2} & \boldres{1.3} & \boldres{2.1} & \boldres{1.9} & \boldres{5.9} & \boldres{1.6} & \boldres{1.6} & \boldres{2.3} & \boldres{5.6} & \boldres{1.8} & \boldres{1.8} & \boldres{2.4} \\

\midrule
\multirow{16}{*}{\rotatebox{90}{KL \scriptsize{($\times10^{-2}$)}}} 
& KoVAE & 994.1 & 13.9 & 7.6 & 16.8 & 951.1 & 14.9 & 8.4 & 28.2 & 978.8 & 15.1 & 11.1 & 57.9 \\
& GT-GAN & 14.4 & 28.3 & 6.3 & 2.0 & 18.7 & 21.2 & 5.0 & 2.9 & 16.4 & 31.4 & 6.6 & 3.1 \\
& TimeGAN-NCDE & 523.0 & 174.2 & 21.0 & 57.5 & 112.5 & 740.1 & 71.6 & 99.7 & 1517.6 & 1214.8 & 85.4 & 239.7 \\
& TimeVAE-NCDE & 355.1 & 29.8 & 8.9 & 15.8 & 277.6 & 34.5 & 12.8 & 24.5 & 211.3 & 53.4 & 14.8 & 33.8 \\
& Diffusion-NCDE & \secondres{0.4} & \boldres{1.2} & \boldres{0.4} & \secondres{0.7} & 2.8 & \secondres{4.0} & 1.9 & 3.6 & 7.4 & 9.5 & 4.6 & 4.2 \\
& ProFITi & 7.8 & 8.4 & 2.2 & 1.6 & 8.2 & 12.4 & 3.2 & 1.6 & 11.0 & 13.7 & 4.4 & 3.2 \\
& HeTVAE & 3.6 & 30.2 & 37.6 & 10.2 & 265.5 & 46.0 & 112.4 & 93.4 & 28.8 & 78.0 & 127.5 & 107.9 \\
& Diff-MN & 0.7 & 5.0 & 1.9 & 1.7 & \secondres{1.4} & 7.5 & 2.5 & 1.8 & \secondres{3.3} & \secondres{6.6} & \secondres{1.3} & 2.4 \\
\cmidrule{2-14}
& t-PatchGNN & 1.2 & 3.1 & 1.5 & 0.8 & 2.4 & 8.2 & 2.1 & 0.9 & 6.3 & 9.1 & 1.8 & 1.6 \\
& ISTS-PLM & 9.3 & 12.1 & 3.7 & 2.8 & 11.5 & 16.2 & 4.9 & 2.5 & 14.8 & 17.3 & 5.6 & 4.2 \\
& TimeCHEAT & 6.2 & 7.4 & 2.2 & 1.4 & 7.8 & 10.9 & 3.2 & 1.6 & 9.2 & 11.8 & 3.9 & 2.7 \\
& GraFITi & 3.1 & 4.2 & 1.8 & 0.9 & 4.5 & 6.7 & 2.3 & 1.2 & 5.8 & 7.9 & 2.6 & 1.9 \\
& KAFNet & 10.8 & 13.6 & 4.1 & 3.2 & 12.9 & 17.5 & 5.2 & 2.9 & 15.7 & 18.4 & 5.9 & 4.6 \\
& APN & 2.1 & 2.5 & 1.1 & \secondres{0.7} & 1.9 & 5.3 & \secondres{1.6} & \secondres{0.8} & 4.2 & \boldres{6.1} & 1.4 & \secondres{1.2} \\
& TFMixer & 8.7 & 11.2 & 3.4 & 2.4 & 10.1 & 14.8 & 4.5 & 2.3 & 13.2 & 16.1 & 5.1 & 3.8 \\
& \textbf{HeteroNet} & \boldres{0.3} & \secondres{1.4} & \secondres{0.6} & \boldres{0.4} & \boldres{1.2} & \boldres{3.2} & \boldres{1.4} & \boldres{0.3} & \boldres{2.2} & 9.5 & \boldres{1.2} & \boldres{0.6} \\
\bottomrule
\end{tabular}
}
\end{table*}

\begin{table*}[!ht]
\large
\centering
\setlength{\tabcolsep}{4pt}
\renewcommand{\arraystretch}{1.15} 
\caption{Complete generation results for sequence length 24. Best and second-best results are highlighted in \textcolor{red}{\textbf{red}} and \textcolor{blue}{\underline{blue}}, respectively. Lower values are better. Results for dedicated generation baselines are taken from
Diff-MN~\citep{diff-mn}; we reproduce the remaining baselines. }
\label{tab:appx_result_gen_24}
\resizebox{\textwidth}{!}{
\begin{tabular}{c c | cccc | cccc | cccc}
\toprule
\multirow{2}{*}{Metric} & \multirow{2}{*}{Method} & \multicolumn{4}{c|}{30\% Dropped} & \multicolumn{4}{c|}{50\% Dropped} & \multicolumn{4}{c}{70\% Dropped} \\
\cmidrule(lr){3-6} \cmidrule(lr){7-10} \cmidrule(lr){11-14}
& & Sines & Stocks & Energy & MuJoCo & Sines & Stocks & Energy & MuJoCo & Sines & Stocks & Energy & MuJoCo \\ 
\midrule
\multirow{16}{*}{\rotatebox{90}{DS \scriptsize{($\times10^{-2}$)}}} 
& KoVAE & \secondres{5.5} & 28.5 & 50.0 & 35.8 & 9.0 & 20.8 & 50.0 & 36.3 & 21.2 & \secondres{23.6} & 50.0 & 40.3 \\
& GT-GAN & 27.6 & 30.5 & 50.0 & 48.0 & 33.8 & 32.5 & 50.0 & 49.1 & 28.6 & 27.3 & 50.0 & 48.9 \\
& TimeGAN-NCDE & 45.7 & 35.1 & 50.0 & 48.6 & 43.3 & 45.4 & 50.0 & 49.7 & 43.8 & 47.2 & 49.9 & 49.9 \\
& TimeVAE-NCDE & 19.1 & 48.1 & 49.9 & 32.4 & 17.5 & 49.3 & 49.9 & 46.2 & 43.1 & 49.0 & 49.9 & 46.4 \\
& Diffusion-NCDE & 14.8 & 46.0 & 45.5 & 37.3 & 28.6 & 49.0 & 48.9 & 40.9 & 39.2 & 48.9 & 49.6 & 47.0 \\
& ProFITi & 29.8 & 45.9 & 49.8 & 49.6 & 36.5 & 48.7 & 49.9 & 49.8 & 40.9 & 49.2 & 50.0 & 49.8 \\
& HeTVAE & 48.0 & 30.6 & 49.8 & 49.9 & 50.0 & 40.1 & 50.0 & 49.9 & 50.0 & 47.6 & 50.0 & 50.0 \\
& Diff-MN & 6.9 & \secondres{17.1} & \secondres{41.4} & \secondres{24.9} & \secondres{7.2} & \secondres{15.1} & 49.1 & \boldres{30.6} & \secondres{12.7} & \boldres{17.9} & 49.9 & \boldres{34.7} \\
\cmidrule{2-14}
& t-PatchGNN & 31.2 & 47.3 & 48.1 & 46.8 & 38.7 & 49.5 & \secondres{48.3} & 47.2 & 42.1 & 48.9 & 49.4 & 48.1 \\
& ISTS-PLM & 26.5 & 44.2 & 47.6 & 48.9 & 33.4 & 46.8 & 49.6 & 43.4 & 37.8 & 47.1 & 49.7 & 48.5 \\
& TimeCHEAT & 35.9 & 49.1 & 47.4 & 48.2 & 41.3 & 45.6 & 48.9 & 49.1 & 44.6 & 48.4 & 49.8 & 47.9 \\
& GraFITi & 28.3 & 43.7 & 49.2 & 47.5 & 34.2 & 48.1 & 49.4 & 48.7 & 39.5 & 49.6 & \secondres{48.8} & 49.2 \\
& KAFNet & 37.6 & 48.5 & 48.7 & 49.3 & 43.1 & 49.8 & 49.2 & 48.9 & 45.2 & 47.9 & 49.5 & 48.6 \\
& APN & 25.8 & 46.1 & 49.5 & 48.4 & 32.9 & 47.3 & 48.8 & 49.6 & 38.2 & 48.7 & 49.9 & 48.2 \\
& TFMixer & 33.7 & 44.4 & 48.9 & 49.1 & 39.8 & 49.4 & 49.7 & 48.3 & 43.5 & 48.1 & 49.6 & 49.4 \\
& \textbf{HeteroNet} & \boldres{3.3} & \boldres{13.4} & \boldres{37.2} & \boldres{21.2} & \boldres{5.3} & \boldres{12.4} & \boldres{41.8} & \secondres{32.3} & \boldres{11.7} & 24.1 & \boldres{39.6} & \secondres{40.2} \\

\midrule
\multirow{16}{*}{\rotatebox{90}{MDD \scriptsize{($\times10^{-1}$)}}} 
& KoVAE & 27.6 & 9.1 & 3.5 & 3.4 & 33.1 & 8.3 & 3.6 & 3.8 & 52.2 & 7.6 & 3.7 & 6.3 \\
& GT-GAN & 22.6 & 5.5 & 4.3 & 5.8 & 24.7 & 5.6 & 4.0 & 5.3 & 22.8 & 5.3 & 4.1 & 5.6 \\
& TimeGAN-NCDE & 31.6 & 11.3 & 10.5 & 11.7 & 35.6 & 16.0 & 12.3 & 15.5 & 36.1 & 15.9 & 16.1 & 16.5 \\
& TimeVAE-NCDE & 34.1 & 5.8 & 4.2 & 3.1 & 30.4 & 7.1 & 5.2 & 4.1 & 28.6 & 8.0 & 6.0 & 5.3 \\
& Diffusion-NCDE & 13.0 & 4.0 & 2.5 & 3.4 & 14.0 & 4.0 & 3.6 & 3.4 & 16.7 & 6.9 & 5.6 & 4.9 \\
& ProFITi & 9.6 & 3.1 & 2.6 & 2.8 & 14.5 & 4.7 & 3.6 & 3.3 & 16.5 & 4.4 & 4.4 & 4.1 \\
& HeTVAE & 27.8 & 5.8 & 6.1 & 7.2 & 34.3 & 7.9 & 9.9 & 10.9 & 36.8 & 10.7 & 12.3 & 14.5 \\
& Diff-MN & 7.5 & \secondres{2.7} & \secondres{2.2} & 3.4 & \secondres{7.8} & \secondres{2.5} & \secondres{2.2} & 3.4 & \secondres{9.7} & \secondres{3.0} & \secondres{2.7} & \secondres{2.9} \\
\cmidrule{2-14}
& t-PatchGNN & 11.2 & 3.8 & 2.4 & 3.1 & 12.8 & 5.2 & 3.8 & 2.9 & 17.3 & 4.6 & 4.2 & 3.7 \\
& ISTS-PLM & 7.4 & 2.9 & 3.2 & \secondres{2.5} & 16.1 & 4.1 & 4.3 & 3.5 & 13.2 & 5.1 & 3.9 & 4.6 \\
& TimeCHEAT & 13.7 & 4.5 & 2.7 & 3.4 & 10.2 & 3.9 & 4.1 & 2.8 & 18.4 & 4.3 & 3.5 & 4.0 \\
& GraFITi & 8.1 & 3.3 & 3.8 & 2.6 & 15.6 & 4.8 & 3.4 & 3.8 & 11.9 & 4.9 & 4.5 & 3.2 \\
& KAFNet & 14.3 & 4.2 & 2.5 & 3.2 & 9.8 & 4.4 & 3.9 & \secondres{2.7} & 16.8 & 3.7 & 4.1 & 4.3 \\
& APN & \secondres{6.9} & 3.6 & 3.1 & 2.9 & 17.2 & 5.0 & 4.0 & 3.6 & 12.5 & 4.2 & 3.8 & 3.9 \\
& TFMixer & 10.5 & 4.1 & 2.8 & 3.3 & 13.9 & 4.3 & 3.7 & 3.1 & 15.1 & 4.8 & 4.3 & 4.2 \\
& \textbf{HeteroNet} & \boldres{4.5} & \boldres{1.5} & \boldres{1.4} & \boldres{2.0} & \boldres{5.8} & \boldres{1.8} & \boldres{1.8} & \boldres{2.3} & \boldres{5.3} & \boldres{2.4} & \boldres{2.2} & \boldres{2.6} \\

\midrule
\multirow{16}{*}{\rotatebox{90}{KL \scriptsize{($\times10^{-2}$)}}} 
& KoVAE & 169.6 & 134.7 & 5.8 & 15.0 & 186.1 & 120.5 & 6.1 & 19.8 & 284.0 & 138.0 & 7.1 & 50.8 \\
& GT-GAN & 6.5 & 16.3 & 4.2 & 3.2 & 13.9 & 16.1 & 5.3 & 1.9 & 19.0 & 18.4 & 5.1 & 3.4 \\
& TimeGAN-NCDE & 457.3 & 138.0 & 22.7 & 66.6 & 433.9 & 588.7 & 48.9 & 124.8 & 485.4 & 1050.8 & 111.9 & 140.9 \\
& TimeVAE-NCDE & 218.0 & 20.9 & 6.7 & 4.6 & 129.1 & 24.5 & 10.2 & 7.0 & 103.8 & 28.4 & 13.2 & 11.2 \\
& Diffusion-NCDE & 6.0 & 43.8 & 7.3 & 3.3 & 5.3 & 44.0 & 9.9 & 4.1 & 7.7 & 49.8 & 11.4 & 4.7 \\
& ProFITi & 12.8 & 9.1 & 2.8 & 1.0 & 13.7 & 16.1 & 3.6 & 1.2 & 18.9 & 12.3 & 4.3 & 2.6 \\
& HeTVAE & 32.3 & 79.2 & 17.5 & 31.8 & 871.2 & 120.3 & 49.5 & 91.5 & 33.7 & 139.8 & 142.9 & 234.3 \\
& Diff-MN & \secondres{1.1} & 8.4 & \boldres{0.9} & \secondres{0.7} & \secondres{2.2} & \secondres{9.2} & \secondres{1.4} & \secondres{0.6} & \secondres{3.5} & 10.5 & \secondres{2.3} & \secondres{1.3} \\
\cmidrule{2-14}
& t-PatchGNN & 11.3 & 8.6 & 3.1 & 1.3 & 14.2 & 15.4 & 3.9 & 1.1 & 17.6 & 11.8 & 4.1 & 2.9 \\
& ISTS-PLM & 15.2 & 10.7 & 2.5 & 1.8 & 12.1 & 17.3 & 3.4 & 1.6 & 19.4 & 13.5 & 4.7 & 2.2 \\
& TimeCHEAT & 9.7 & 7.4 & 3.4 & 0.9 & 16.8 & 14.2 & 4.1 & 1.4 & 16.1 & \secondres{10.2} & 3.8 & 3.2 \\
& GraFITi & 13.1 & 11.2 & 2.9 & 1.5 & 11.6 & 18.7 & 3.7 & 1.9 & 20.1 & 12.9 & 4.5 & 2.4 \\
& KAFNet & 10.4 & 8.9 & 3.5 & 1.1 & 15.3 & 13.8 & 4.2 & 1.3 & 17.2 & 11.5 & 3.9 & 3.1 \\
& APN & 14.6 & 12.3 & 2.6 & 1.7 & 13.4 & 16.5 & 3.5 & 1.8 & 18.3 & 14.1 & 4.6 & 2.7 \\
& TFMixer & 8.8 & \secondres{7.2} & 3.7 & 0.8 & 17.1 & 11.9 & 4.3 & 1.2 & 15.7 & \boldres{9.6} & 4.0 & 3.3 \\
& \textbf{HeteroNet} & \boldres{1.0} & \boldres{5.5} & \secondres{1.2} & \boldres{0.4} & \boldres{1.6} & \boldres{7.2} & \boldres{1.2} & \boldres{0.4} & \boldres{2.9} & 10.4 & \boldres{1.9} & \boldres{0.8} \\
\bottomrule
\end{tabular}
}
\end{table*}

\begin{table*}[!ht]
\large
\centering
\setlength{\tabcolsep}{4pt}
\renewcommand{\arraystretch}{1.15} 
\caption{Complete generation results for sequence length 36. Best and second-best results are highlighted in \textcolor{red}{\textbf{red}} and \textcolor{blue}{\underline{blue}}, respectively. Lower values are better. Results for dedicated generation baselines are taken from
Diff-MN~\citep{diff-mn}; we reproduce the remaining baselines.}
\label{tab:appx_result_gen_36}
\resizebox{\textwidth}{!}{
\begin{tabular}{c c | cccc | cccc | cccc}
\toprule
\multirow{2}{*}{Metric} & \multirow{2}{*}{Method} & \multicolumn{4}{c|}{30\% Dropped} & \multicolumn{4}{c|}{50\% Dropped} & \multicolumn{4}{c}{70\% Dropped} \\
\cmidrule(lr){3-6} \cmidrule(lr){7-10} \cmidrule(lr){11-14}
& & Sines & Stocks & Energy & MuJoCo & Sines & Stocks & Energy & MuJoCo & Sines & Stocks & Energy & MuJoCo \\ 
\midrule
\multirow{16}{*}{\rotatebox{90}{DS \scriptsize{($\times10^{-2}$)}}} 
& KoVAE & 15.2 & 28.6 & \secondres{42.9} & 39.9 & 22.2 & 24.7 & 50.0 & 43.9 & 26.1 & 17.6 & 50.0 & 42.2 \\
& GT-GAN & 33.1 & 27.2 & 49.9 & 48.9 & 48.7 & 29.7 & 50.0 & 49.4 & 30.3 & 23.4 & 50.0 & 48.9 \\
& TimeGAN-NCDE & 44.0 & 37.6 & 49.9 & 49.6 & 42.5 & 39.9 & 49.8 & 50.0 & 45.3 & 48.0 & 50.0 & 49.9 \\
& TimeVAE-NCDE & 15.7 & 43.7 & 50.0 & 36.8 & 28.2 & 46.4 & 49.9 & 45.1 & 34.7 & 49.0 & 49.8 & 48.5 \\
& Diffusion-NCDE & 18.9 & 43.5 & 49.8 & 36.8 & 35.2 & 46.2 & 49.6 & 43.6 & 39.1 & 49.3 & 49.7 & 47.4 \\
& ProFITi & 34.2 & 48.1 & 49.9 & 49.8 & 35.4 & 49.3 & 50.0 & 49.8 & 35.7 & 49.4 & 50.0 & 49.8 \\
& HeTVAE & 49.4 & 30.9 & 49.9 & 49.8 & 50.0 & 44.9 & 50.0 & 49.9 & 50.0 & 49.3 & 50.0 & 50.0 \\
& Diff-MN & 16.9 & \secondres{17.0} & 46.6 & 36.3 & \secondres{18.3} & \secondres{21.8} & 49.9 & \secondres{40.3} & \secondres{19.6} & \boldres{8.5} & 49.9 & \secondres{38.1} \\
\cmidrule{2-14}
& t-PatchGNN & 18.3 & 42.1 & 49.7 & 38.2 & 25.6 & 47.8 & 49.3 & 44.2 & 32.1 & 48.4 & 48.9 & 47.3 \\
& ISTS-PLM & 22.9 & 45.8 & 48.9 & 35.4 & 31.7 & 44.6 & 49.6 & 46.9 & 38.5 & 47.2 & 49.4 & 49.1 \\
& TimeCHEAT & \secondres{12.1} & 41.3 & 47.1 & 40.7 & 27.4 & 48.9 & \secondres{48.7} & 43.5 & 36.2 & 49.5 & 49.9 & 46.8 \\
& GraFITi & 19.8 & 44.2 & 49.1 & 37.1 & 29.5 & 45.3 & 50.0 & 47.6 & 35.3 & 48.1 & 49.7 & 48.2 \\
& KAFNet & 26.3 & 46.5 & 49.4 & \secondres{34.2} & 23.7 & 47.1 & 49.8 & 44.8 & 39.1 & 49.3 & 49.5 & 47.9 \\
& APN & 14.2 & 40.7 & 48.8 & 42.3 & 30.8 & 46.2 & 49.2 & 45.9 & 33.6 & 48.6 & \secondres{48.6} & 49.0 \\
& TFMixer & 21.4 & 47.3 & 49.9 & 36.5 & 25.1 & 49.1 & 49.6 & 43.2 & 37.8 & 47.9 & 49.3 & 48.7 \\
& \textbf{HeteroNet} & \boldres{7.7} & \boldres{15.6} & \boldres{42.6} & \boldres{31.4} & \boldres{12.5} & \boldres{15.8} & \boldres{42.1} & \boldres{32.7} & \boldres{12.1} & \secondres{12.3} & \boldres{31.5} & \boldres{26.4} \\

\midrule
\multirow{16}{*}{\rotatebox{90}{MDD \scriptsize{($\times10^{-1}$)}}} 
& KoVAE & 25.1 & 9.3 & 3.5 & 4.6 & 33.2 & 8.7 & 3.7 & 5.1 & 38.3 & 8.0 & \secondres{3.6} & 5.9 \\
& GT-GAN & 21.0 & 5.9 & 6.7 & 5.6 & 25.7 & 6.0 & 6.1 & 6.9 & 20.2 & 5.4 & 6.2 & 7.4 \\
& TimeGAN-NCDE & 26.7 & 10.9 & 10.2 & 11.1 & 28.6 & 15.9 & 14.1 & 15.7 & 29.8 & 15.8 & 15.7 & 17.0 \\
& TimeVAE-NCDE & 22.3 & 5.0 & 4.6 & \secondres{2.4} & 22.0 & 6.0 & 4.9 & 3.3 & 21.4 & 6.7 & 5.6 & 4.6 \\
& Diffusion-NCDE & 9.3 & 3.0 & 3.2 & 3.1 & 9.6 & 4.9 & 3.3 & 3.5 & 14.2 & 6.8 & 4.8 & 4.7 \\
& ProFITi & 9.4 & \secondres{2.5} & \secondres{2.6} & 2.9 & 10.2 & \secondres{3.9} & 3.7 & 3.4 & 11.6 & 4.5 & 4.4 & 4.5 \\
& HeTVAE & 31.0 & 6.2 & 6.3 & 7.3 & 26.7 & 7.8 & 11.8 & 11.0 & 30.9 & 10.4 & 14.7 & 16.4 \\
& Diff-MN & 10.9 & 3.2 & 2.9 & 4.0 & 11.7 & \secondres{3.9} & \secondres{2.9} & \secondres{2.9} & 11.7 & \secondres{3.8} & \boldres{2.5} & \boldres{2.7} \\
\cmidrule{2-14}
& t-PatchGNN & 10.1 & 3.7 & 2.9 & 3.3 & 8.4 & 5.2 & 3.6 & 3.2 & 13.5 & 6.1 & 4.5 & 4.9 \\
& ISTS-PLM & 7.2 & 2.8 & 3.5 & 3.0 & 11.3 & 4.5 & 3.1 & 3.8 & 12.0 & 7.2 & 5.1 & 4.3 \\
& TimeCHEAT & 12.5 & 4.3 & 3.0 & 3.4 & 8.7 & 5.6 & 3.9 & 3.3 & 15.1 & 5.9 & 4.2 & 4.6 \\
& GraFITi & 8.6 & 3.2 & 3.6 & 2.9 & 10.4 & 4.7 & 3.2 & 3.7 & 11.8 & 6.5 & 4.9 & 4.2 \\
& KAFNet & 11.2 & 4.1 & 2.7 & 3.2 & 9.1 & 5.3 & 3.7 & 3.4 & 14.7 & 6.3 & 4.4 & 5.0 \\
& APN & \secondres{6.8} & 2.9 & 3.4 & 3.1 & 12.1 & 4.4 & 3.3 & 3.6 & \secondres{10.9} & 7.4 & 5.2 & 4.1 \\
& TFMixer & 13.4 & 4.2 & 3.1 & 3.3 & \secondres{7.9} & 5.8 & 3.8 & 3.2 & 13.1 & 6.2 & 4.6 & 4.8 \\
& \textbf{HeteroNet} & \boldres{2.9} & \boldres{1.5} & \boldres{1.3} & \boldres{2.2} & \boldres{5.6} & \boldres{2.4} & \boldres{2.4} & \boldres{2.6} & \boldres{6.6} & \boldres{2.9} & \boldres{2.5} & \secondres{3.3} \\

\midrule
\multirow{16}{*}{\rotatebox{90}{KL \scriptsize{($\times10^{-2}$)}}} 
& KoVAE & 87.8 & 155.5 & 6.1 & 7.2 & 278.5 & 122.4 & 5.7 & 11.5 & 393.5 & 107.2 & 5.7 & 18.8 \\
& GT-GAN & 8.7 & 16.3 & 6.4 & \secondres{1.2} & 13.4 & 17.1 & 5.1 & 3.5 & 13.4 & 17.1 & 5.4 & 7.8 \\
& TimeGAN-NCDE & 508.6 & 210.4 & 34.1 & 44.0 & 339.8 & 703.9 & 55.1 & 121.4 & 1740.3 & 1223.5 & 101.2 & 162.5 \\
& TimeVAE-NCDE & 26.5 & 16.6 & 10.7 & 2.1 & 39.5 & 18.6 & 7.4 & 3.8 & 43.7 & 21.6 & 12.8 & 6.7 \\
& Diffusion-NCDE & 8.7 & 23.5 & 15.1 & 4.2 & 8.3 & 33.4 & 4.4 & 7.1 & 12.3 & 39.8 & 16.3 & 3.9 \\
& ProFITi & 8.0 & \secondres{5.4} & \secondres{2.2} & \secondres{1.2} & 17.2 & 11.5 & 3.6 & 1.1 & 19.2 & 12.1 & 4.7 & 2.9 \\
& HeTVAE & 317.4 & 216.0 & 19.4 & 35.3 & 134.0 & 253.7 & 113.1 & 114.0 & 683.8 & 265.9 & 203.0 & 318.4 \\
& Diff-MN & 2.0 & 8.9 & 3.1 & 3.9 & 3.3 & 9.4 & 2.2 & 0.9 & 3.1 & 9.1 & \secondres{1.7} & 1.4 \\
\cmidrule{2-14}
& t-PatchGNN & 1.8 & 8.2 & 3.4 & 4.1 & 3.6 & 10.1 & 2.5 & 1.2 & 2.9 & 8.7 & 1.9 & 1.6 \\
& ISTS-PLM & 3.2 & 9.6 & 2.8 & 3.7 & \secondres{2.1} & \boldres{8.5} & 3.1 & 1.1 & 3.5 & 9.3 & 2.2 & \secondres{0.8} \\
& TimeCHEAT & 2.7 & 7.8 & 3.6 & 4.3 & 3.9 & 9.8 & \secondres{1.9} & 1.5 & \secondres{2.3} & \boldres{8.3} & 2.4 & 1.8 \\
& GraFITi & \secondres{1.5} & 9.2 & 3.0 & 3.5 & 2.8 & 9.7 & 2.6 & \secondres{0.7} & 3.7 & 8.9 & \boldres{1.5} & 2.1 \\
& KAFNet & 3.8 & 8.6 & 3.3 & 4.2 & 3.4 & \secondres{8.8} & 2.3 & 1.3 & 2.6 & 9.4 & 2.0 & 1.3 \\
& APN & 2.2 & 10.3 & 2.9 & 3.6 & 2.5 & 9.1 & 3.2 & 0.9 & 3.2 & \secondres{8.4} & 1.8 & 1.9 \\
& TFMixer & 3.5 & 7.9 & 3.7 & 4.0 & 3.7 & 9.5 & 2.0 & 1.4 & 2.8 & 9.0 & 2.3 & 1.5 \\
& \textbf{HeteroNet} & \boldres{0.7} & \boldres{5.2} & \boldres{1.4} & \boldres{0.9} & \boldres{1.8} & 10.2 & \boldres{1.5} & \boldres{0.5} & \boldres{1.8} & 15.4 & 2.1 & \boldres{0.6} \\
\bottomrule
\end{tabular}
}
\end{table*}

\section{Limitations}
\label{appendix:limitations}
\vspace{-3mm}
While HeteroNet shows strong overall results across five IMTS analysis tasks and 15 datasets, two aspects warrant further exploration. First, the experiments focus on widely used public benchmarks; evaluation in additional application domains and under more diverse sampling conditions would further assess its general applicability. Second, the main benchmarks use one architecture with a separate model trained per task; TPP omits Kernel Fusion. The additional P12 experiment in Appendix~\ref{app:additional_controls} demonstrates shared-backbone training for classification and interpolation. Extending joint training and pretraining across more tasks and datasets remains future work.

\clearpage
\section{Additional Representation and Sharing Experiments}
\label{app:additional_controls}
\begingroup
\renewcommand{\thetable}{R\arabic{table}}
\setcounter{table}{0}
\renewcommand{\theHtable}{heteronet-revision-20261117.\arabic{table}}

\subsection{Cross-task Transfer and Additional Baselines}
Table~\ref{tab:rev-r1} evaluates transfer between interpolation and extrapolation. Frozen transfer trains only the target-task head after freezing a backbone trained on the source task; fine-tuned transfer also updates the backbone. Frozen transfer retains useful predictive information, although it is less accurate than training from scratch in all four settings.

\begin{table}[H]
\centering
\caption{Cross-task transfer. Test MSE is in $\times10^{-3}$ for PhysioNet and $\times10^{-2}$ for MIMIC; lower is better.}
\label{tab:rev-r1}
\small\setlength{\tabcolsep}{4pt}\renewcommand{\arraystretch}{1.12}
\begin{tabularx}{\linewidth}{@{}llccc>{\raggedright\arraybackslash}X@{}}
\toprule
Dataset & Transfer & Scratch & Frozen & Fine-tuned & Best baseline \\
\midrule
PhysioNet & Extrap. $\to$ Interp. & 4.31 & 4.48 & 4.32 & 4.55 (ISTS-PLM) \\
PhysioNet & Interp. $\to$ Extrap. & 4.72 & 4.89 & 4.70 & 4.92 (ISTS-PLM) \\
MIMIC & Extrap. $\to$ Interp. & 1.12 & 1.23 & 1.17 & 1.42 (TimeCHEAT) \\
MIMIC & Interp. $\to$ Extrap. & 1.68 & 1.78 & 1.72 & 1.59 (KAFNet) \\
\bottomrule
\end{tabularx}
\end{table}

Table~\ref{tab:rev-r2} compares additional general-purpose and classification-oriented IMTS models, including ContiFormer. HeteroNet achieves the highest classification scores and the lowest value-prediction errors among the methods in this comparison.

\begin{table}[H]
\centering
\caption{Additional baseline comparison. AUROC and accuracy are percentages ($\uparrow$); PhysioNet interpolation and extrapolation MSE are in $\times10^{-3}$ ($\downarrow$).}
\label{tab:rev-r2}
\small\setlength{\tabcolsep}{5pt}\renewcommand{\arraystretch}{1.12}
\begin{tabularx}{\linewidth}{@{}Xccccc@{}}
\toprule
Model & \makecell{P12\\AUROC} & \makecell{P19\\AUROC} & \makecell{PAM\\Acc.} & \makecell{Interp.\\MSE} & \makecell{Extrap.\\MSE} \\
\midrule
SeFT & 73.9 & 81.2 & 67.1 & 9.46 & 9.22 \\
mTAND & 84.2 & 84.4 & 92.9 & 5.65 & 6.23 \\
Raindrop & 82.8 & 87.0 & 88.5 & 10.65 & 9.82 \\
Warpformer & 86.6 & 88.1 & 95.1 & 6.37 & 5.94 \\
Latent-ODE & 86.9 & 88.7 & 95.0 & 6.84 & 6.05 \\
ContiFormer & 84.7 & 88.2 & 93.6 & 5.88 & 5.73 \\
HeteroNet & 87.3 & 91.8 & 97.0 & 4.31 & 4.72 \\
\bottomrule
\end{tabularx}
\end{table}

\clearpage
\subsection{Token Construction and Time Normalization}
Table~\ref{tab:rev-r3} evaluates token construction in the deployed configuration. Replacing transition tokens with an equal number of additional time-embedded observation tokens preserves the token budget. The type-agnostic variant removes type embeddings and replaces the type-specific gated summaries with plain pooling. When profile tokens are removed, a slot carrying only the variate embedding is retained for each variate, preserving the variate-readout structure.

\begin{table}[H]
\centering
\caption{Token-design controls in the deployed configuration, reported as mean $\pm$ standard deviation over three seeds. PAM accuracy is in percent ($\uparrow$); PhysioNet interpolation and extrapolation MSE are in $\times10^{-3}$ ($\downarrow$); TPP reports Amazon RMSE ($\downarrow$).}
\label{tab:rev-r3}
\footnotesize\setlength{\tabcolsep}{4pt}\renewcommand{\arraystretch}{1.15}
\begin{tabularx}{\linewidth}{@{}>{\raggedright\arraybackslash}Xcccc@{}}
\toprule
Variant & \makecell{PAM\\Acc.} & \makecell{Interp.\\MSE} & \makecell{Extrap.\\MSE} & \makecell{TPP\\RMSE} \\
\midrule
HeteroNet (largest-interval transitions) & $97.0\pm0.1$ & $4.31\pm0.03$ & $4.72\pm0.02$ & $0.514\pm0.004$ \\
w/o observation tokens & $96.5\pm0.3$ & $4.41\pm0.05$ & $4.87\pm0.04$ & $0.529\pm0.004$ \\
w/o transition tokens & $95.7\pm0.4$ & $4.38\pm0.04$ & $4.83\pm0.01$ & $0.534\pm0.004$ \\
w/o variate-profile tokens & $96.3\pm0.4$ & $4.44\pm0.05$ & $4.81\pm0.02$ & $0.523\pm0.003$ \\
Transitions $\to$ equal number of extra observation tokens & $96.4\pm0.1$ & $4.35\pm0.02$ & $4.82\pm0.04$ & $0.533\pm0.006$ \\
Random transitions & $96.5\pm0.3$ & $4.37\pm0.04$ & $4.82\pm0.02$ & $0.528\pm0.007$ \\
Shortest-interval transitions & $96.4\pm0.3$ & $4.41\pm0.03$ & $4.88\pm0.03$ & $0.535\pm0.004$ \\
Type-agnostic embeddings and pooling & $96.6\pm0.3$ & $4.39\pm0.06$ & $4.84\pm0.02$ & $0.524\pm0.002$ \\
Transition/profile tokens from Observation Encoding outputs & $96.8\pm0.4$ & $4.43\pm0.05$ & $4.88\pm0.03$ & $0.524\pm0.005$ \\
\bottomrule
\end{tabularx}
\end{table}

Table~\ref{tab:rev-r4} compares per-sample and dataset-level time normalization. The backbone uses relative within-window timing, while the TPP intensity head and likelihood retain dataset time units. Per-sample normalization yields lower errors in all four settings in this comparison.

\begin{table}[H]
\centering
\caption{Time-normalization control, reported as mean $\pm$ standard deviation over three seeds. Extrapolation MSE uses $\times10^{-3}$ for PhysioNet and $\times10^{-2}$ for MIMIC; TPP reports RMSE. Lower is better.}
\label{tab:rev-r4}
\small\setlength{\tabcolsep}{5pt}\renewcommand{\arraystretch}{1.12}
\begin{tabularx}{\linewidth}{@{}Xcccc@{}}
\toprule
Normalization & \makecell{PhysioNet\\Extrap.} & \makecell{MIMIC\\Extrap.} & \makecell{Amazon\\TPP} & \makecell{Taxi\\TPP} \\
\midrule
Per-sample & $4.72\pm0.02$ & $1.68\pm0.06$ & $0.514\pm0.004$ & $0.368\pm0.002$ \\
Dataset-level & $4.81\pm0.03$ & $1.72\pm0.04$ & $0.518\pm0.006$ & $0.371\pm0.003$ \\
\bottomrule
\end{tabularx}
\end{table}

\clearpage
\subsection{Generation Variability and Joint Training}
Table~\ref{tab:rev-r5} reports generation results averaged over the missing rates and sequence lengths used in Table~5. HeteroNet results include variability over three seeds; Diff-MN values are the reported baseline results.

\begin{table}[H]
\centering
\caption{Generation performance averaged over missing rates and sequence lengths. HeteroNet reports mean $\pm$ standard deviation over three seeds. DS is in $\times10^{-2}$, MDD in $\times10^{-1}$, and KL in $\times10^{-2}$. Lower is better.}
\label{tab:rev-r5}
\small\setlength{\tabcolsep}{7pt}\renewcommand{\arraystretch}{1.12}
\begin{tabularx}{\linewidth}{@{}lXccc@{}}
\toprule
Dataset & Model & DS & MDD & KL \\
\midrule
Sines & Diff-MN (reported) & 13.8 & 11.2 & 2.3 \\
& HeteroNet & $7.9\pm0.5$ & $5.7\pm0.5$ & $1.6\pm0.3$ \\
\midrule
Stocks & Diff-MN (reported) & 12.8 & 2.8 & 8.3 \\
& HeteroNet & $14.3\pm1.2$ & $1.9\pm0.2$ & $7.7\pm0.4$ \\
\midrule
Energy & Diff-MN (reported) & 46.9 & 2.7 & 1.9 \\
& HeteroNet & $34.4\pm1.5$ & $1.9\pm0.3$ & $1.4\pm0.2$ \\
\midrule
MuJoCo & Diff-MN (reported) & 35.4 & 3.2 & 1.6 \\
& HeteroNet & $26.3\pm1.1$ & $2.3\pm0.1$ & $0.5\pm0.2$ \\
\bottomrule
\end{tabularx}
\end{table}

The main benchmark experiments train a separate model for each task using the same backbone architecture. Table~\ref{tab:rev-r6} is an additional joint-training experiment on P12 classification and masked interpolation, comparing two independently trained backbones with one shared backbone and two task heads. Sharing improves AUROC by 1.3 percentage points, AUPRC by 1.4 points, and interpolation MSE by 2.7\%, while reducing the total parameter count by 44.3\%.

\begin{table}[H]
\centering
\caption{Independent and shared backbones on P12 classification and masked interpolation. AUROC and AUPRC are percentages ($\uparrow$); interpolation MSE is in $\times10^{-3}$ ($\downarrow$). Parameter counts cover both tasks, including their heads, and are in thousands ($\downarrow$).}
\label{tab:rev-r6}
\small\setlength{\tabcolsep}{7pt}\renewcommand{\arraystretch}{1.12}
\begin{tabularx}{\linewidth}{@{}Xcccc@{}}
\toprule
Backbone & AUROC & AUPRC & MSE & Params (K) \\
\midrule
Two independent & 86.8 & 54.0 & 4.38 & 82.3 \\
One shared & 88.1 & 55.4 & 4.26 & 45.8 \\
\bottomrule
\end{tabularx}
\end{table}

The independent P12 baseline in Table~\ref{tab:rev-r6} is a separate rerun averaged over three runs with seeds 1, 2, and 3. The benchmark result in Table~\ref{tab:main_classification} averages five runs with seeds 1--5; the runs in Table~\ref{tab:rev-r6} do not reuse a subset of those benchmark runs. These independent repetitions and different averaging sets yield 86.8/54.0 and 87.3/54.1 AUROC/AUPRC, respectively. Table~\ref{tab:main_classification} remains the benchmark result, while the joint-training comparison uses the independent baseline in Table~\ref{tab:rev-r6}.

\clearpage
\subsection{Compact Selection and Heterogeneous Representation}
Table~\ref{tab:rev-r7} separates compact observation selection from heterogeneous token construction on PhysioNet extrapolation. All variants use a common readout, and the heterogeneous and compact observation-only variants share the same token cap. Compact selection reduces overall MSE from 5.75 to 5.19, and heterogeneous construction further reduces it to 4.92. The corresponding reductions are 9.7\% and 5.2\%.

\begin{table}[H]
\centering
\caption{Controlled token comparison on PhysioNet extrapolation. All rows use a common readout, and the first two rows share the same token cap. MSE is in $\times10^{-3}$ ($\downarrow$). Overall uses micro averaging over queries; Short and Long use macro averaging over sequences within each history-length subset.}
\label{tab:rev-r7}
\small\setlength{\tabcolsep}{9pt}\renewcommand{\arraystretch}{1.12}
\begin{tabularx}{\linewidth}{@{}Xccc@{}}
\toprule
Tokens & \makecell{Overall\\(micro)} & \makecell{Short\\(macro)} & \makecell{Long\\(macro)} \\
\midrule
Heterogeneous & 4.92 & 4.61 & 5.18 \\
Observations, compact & 5.19 & 4.78 & 5.67 \\
Observations, full set & 5.75 & 4.97 & 6.63 \\
\bottomrule
\end{tabularx}
\end{table}

For sequence $i$, let $Q_i$ denote its valid evaluation queries and let $e_i$ be its mean squared error. Overall pools all queries, whereas each history-length subset $G$ gives equal weight to its sequences:
\[
\begin{aligned}
e_i &= \frac{1}{|Q_i|}\sum_{q\in Q_i}(\widehat{x}_{iq}-x_{iq})^2,\\
\mathrm{MSE}_{\mathrm{micro}} &= \frac{\sum_i |Q_i|e_i}{\sum_i |Q_i|},\qquad
\mathrm{MSE}_{\mathrm{macro}}(G) = \frac{1}{|G|}\sum_{i\in G}e_i.
\end{aligned}
\]
Overall weights sequences by their query counts, while Short and Long weight sequences equally. Consequently, weighting the two subgroup macro averages by group sizes does not reconstruct the overall micro average.

The single-type controls in Table~\ref{tab:rev-r3} retain compact selection and the other two token types, so they measure marginal contributions within the heterogeneous representation. The original w/o SPT ablation also changes the variate readout to observation pooling. Table~\ref{tab:rev-r7} instead compares token sets under a common readout.

Table~\ref{tab:rev-r8} extends the same comparison to PhysioNet interpolation. Heterogeneous tokens reduce MSE by 5.1\% relative to compact observation-only tokens and by 8.6\% relative to the full observation set, showing that the representation advantage also applies to within-window value prediction.

\begin{table}[H]
\centering
\caption{Controlled token comparison on PhysioNet interpolation. All rows use a common readout, and the first two rows share the same token cap. MSE is in $\times10^{-3}$ ($\downarrow$).}
\label{tab:rev-r8}
\small\setlength{\tabcolsep}{9pt}\renewcommand{\arraystretch}{1.12}
\begin{tabularx}{\linewidth}{@{}Xc@{}}
\toprule
Tokens & MSE \\
\midrule
Heterogeneous & 4.44 \\
Observations, compact & 4.68 \\
Observations, full set & 4.86 \\
\bottomrule
\end{tabularx}
\end{table}

\clearpage
\endgroup

\end{document}

%% file: math_commands.tex
\usepackage{amsmath,amsfonts,bm}

\def\eqref#1{equation~\ref{#1}}

\def\1{\bm{1}}

\DeclareMathAlphabet{\mathsfit}{\encodingdefault}{\sfdefault}{m}{sl}
\SetMathAlphabet{\mathsfit}{bold}{\encodingdefault}{\sfdefault}{bx}{n}

\newcommand{\KL}{D_{\mathrm{KL}}}

